\documentclass[letterpaper]{article}

\usepackage[ccby]{aaai2027}
\usepackage[hyphens]{url}
\usepackage{graphicx}
\usepackage{natbib}
\usepackage{caption}
\usepackage{booktabs}
\usepackage{amsmath}
\usepackage{amssymb}
\usepackage{mathtools}
\usepackage{array}
\usepackage{siunitx}
\usepackage{algorithm}
\usepackage{newfloat}
\usepackage{listings}
\DeclareCaptionStyle{ruled}{labelfont=normalfont,labelsep=colon,strut=off}
\floatstyle{ruled}
\newfloat{listing}{tb}{lst}{}
\floatname{listing}{Listing}
\newcolumntype{L}[1]{>{\raggedright\arraybackslash}p{#1}}
\graphicspath{{figures/}}

\newcommand{\benchmarkname}{DraftCAD-Bench}

\newcommand{\papertitle}{\benchmarkname{}: Every Drawing Counts in Parametric CAD Generation}

\newcommand{\codeq}{CodeQ}

\newcommand{\rawmodelcount}{114,049}
\newcommand{\candidateset}{10,000}
\newcommand{\filteredset}{488}
\newcommand{\expertset}{9,512}
\newcommand{\trainset}{8,012}
\newcommand{\devset}{500}
\newcommand{\heldoutset}{1,000}
\newcommand{\leveleval}{900}
\newcommand{\stresstest}{100}
\newcommand{\perlevel}{300}

\newcommand{\sftimagerefs}{8,056}
\newcommand{\annotatorcount}{25}
\newcommand{\seniorcount}{3}
\newcommand{\difficultycandidate}{3,000}
\newcommand{\irrauditset}{300}
\newcommand{\productionlabelset}{2,700}
\newcommand{\kappad}{0.780}
\newcommand{\kappac}{0.830}
\newcommand{\kappathreshold}{0.700}

\newcommand{\mainvlm}{Qwen/Qwen3.5-27B}

\newcommand{\hfmainvlm}{Qwen3.5-27B (HF)}
\newcommand{\sftmainvlm}{Qwen3.5-27B + SFT}

\newcommand{\cadcoderbaseline}{CAD-Coder}
\newcommand{\cadcodercot}{CAD-Coder-CoT (Guan et al., 2025)}
\newcommand{\cadcoderscalemark}{\textsuperscript{\(\dagger\)}}

\newcommand{\openecadbaseline}{OpenECAD}

\newcommand{\qwenclosed}{Qwen3.7-Plus}
\newcommand{\gptclosed}{GPT-5.5}
\newcommand{\kimiclosed}{Kimi K2.6}
\newcommand{\geminiclosed}{Gemini 3.5 Flash}
\newcommand{\glmclosed}{GLM-5V-Turbo}
\newcommand{\claudeclosed}{Claude Opus 4.8}
\newcommand{\closedvlms}{\qwenclosed{}, \gptclosed{}, \kimiclosed{}, \geminiclosed{}, \glmclosed{}, and \claudeclosed{}}

\newcommand{\claude}{Claude}

\title{\papertitle}
\author{
  Heng Meng\textsuperscript{\normalfont 1,2$\ast\ddagger$},
  Zhaoyang Xi\textsuperscript{\normalfont 1,2$\ast\ddagger$},
  Liang Wang\textsuperscript{\normalfont 1,2$\ast$},
  Qishan Zhang\textsuperscript{\normalfont 1,2$\ast$},
  Zekai Xiang\textsuperscript{\normalfont 2,3$\ast$},\\
  Jin Liu\textsuperscript{\normalfont 1$\dagger$},
  Pingyi Zhou\textsuperscript{\normalfont 2$\dagger$},
  Litao Chen\textsuperscript{\normalfont 2},
  Yongqiang Tang\textsuperscript{\normalfont 4}
}
\affiliations{
  \textsuperscript{1}School of Computer Science, Wuhan University, Wuhan, Hubei 430000, China\\
  \textsuperscript{2}Spatial Design Intelligence Lab, BitInf Ltd., Shanghai 200003, China\\
  \textsuperscript{3}College of Computer and Information Engineering, Nanjing Tech University, Nanjing, Jiangsu 211800, China\\
  \textsuperscript{4}State Key Laboratory of Multimodal Artificial Intelligence Systems, Institute of Automation,\\
  Chinese Academy of Sciences, Beijing 100190, China\\
  jinliu@whu.edu.cn, zhoupingyi@bitinf.ai
}

\begin{document}

\maketitle
\begingroup
\renewcommand{\thefootnote}{\fnsymbol{footnote}}
\footnotetext[1]{Work done during internship at Spatial Design Intelligence Lab, BitInf Ltd.}
\footnotetext[2]{Corresponding authors.}
\footnotetext[3]{These authors contributed equally to this work.}
\endgroup

\begin{abstract}

Turning a multi-view, dimensioned engineering drawing into a parametric computer-aided design (CAD) program whose execution builds the 3-D part would make industrial design archives executable and editable.
We introduce \benchmarkname{}, screening \candidateset{} candidates from \rawmodelcount{} authorized industrial source files into \expertset{} validated triples that pair each drawing with an expert-written program for build123d, an open-source Python CAD library, and pre-existing reference STEP geometry in a vendor-neutral 3-D exchange format; every reference program executes.
Under our evaluation protocol, a case counts as solved only if the predicted program runs, exports valid geometry, and clears a threshold on volumetric overlap between predicted and reference solids (intersection over union, IoU); drawings that fail any stage stay in the denominator.
At one attempt, valid-geometry coverage and mean IoU on valid outputs rank 21 of 36 comparable system pairs in opposite orders.
Before execution, DimF1 measures numeric agreement between expert and generated programs, and a plan score fitted on 2,000 separate expert programs and frozen before evaluation tracks construction structure. Execution records identify where programs stop.
Of the 647 first-attempt build123d outputs that pass both code-level checks, 243 (37.6\%) fail to execute; across up to three attempts, 18.0\% of drawings defeat all ten evaluated systems.
\benchmarkname{} measures how often a system turns an industrial drawing into valid CAD and where losses occur across dimension values, construction structure, and runtime execution.
\end{abstract}

\begin{links}
  \link{Datasets}{https://huggingface.co/datasets/AICAD/Draft2CAD-Bench}
\end{links}

\section{Introduction}

Engineering drawings specify parts through dimensions, annotations, and coordinated orthographic, section, and detail views. Parametric computer-aided design (CAD) programs would make this information executable, editable, and reusable. Whether a model can compile a dense technical document into a program whose execution can be checked is a recurring question in AI evaluation, and drawings are a demanding instance because their specification is distributed across views. Factories retain decades of such archives, where automation still begins with manual CAD reconstruction. Our task asks a vision-language model (VLM) to write build123d Python code from a normalized drawing PNG; the program must execute, construct a valid solid, and export STEP geometry for 3-D comparison \citep{build123ddocs,cadquerydocs}.

\begin{figure*}[!t]
\centering
\includegraphics[width=\textwidth]{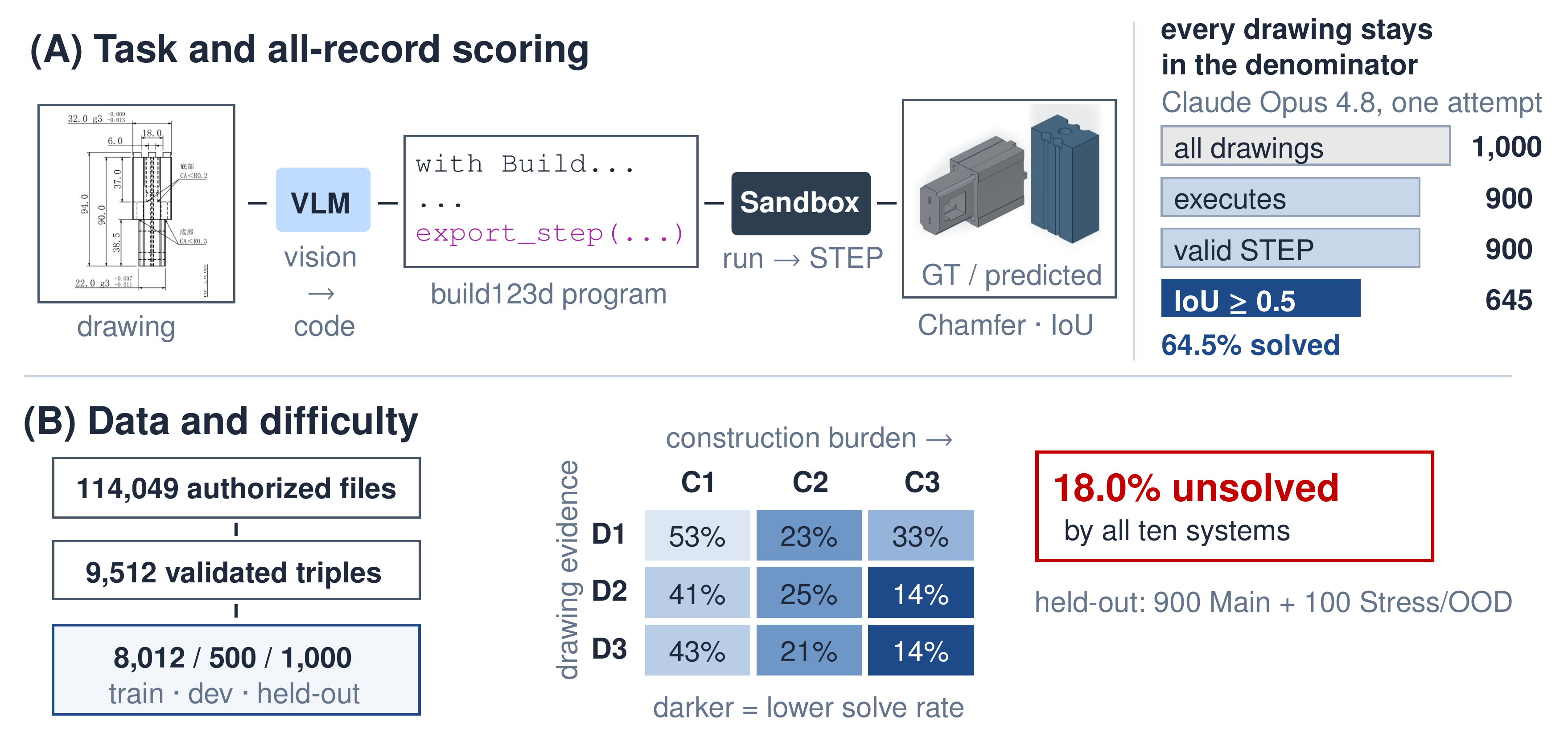}
\caption{\benchmarkname{} overview. (A) Task and all-record scoring. A VLM converts a normalized industrial drawing PNG into build123d code executed in a sandbox to export STEP for Chamfer and IoU comparison, keeping all 1{,}000 held-out drawings in the denominator. Under one direct attempt (P1), \claudeclosed{} exports valid geometry on 900 drawings and reaches IoU~$\geq$~0.5 on 645 ($Q_{0.5}=64.5\%$); valid-geometry coverage (MetricCov) and conditional mean IoU reverse 21/36 comparable P1 system pairs, as the top conditional-IoU system (0.886) covers 27.4\% and solves 25.2\%. (B) Data and difficulty. Screening 10{,}000 candidates from 114{,}049 authorized source files yields 9{,}512 validated $\langle\text{drawing, program, STEP}\rangle$ triples split 8{,}012/500/1{,}000 (train/dev/held-out: 900 level-balanced Main and 100 Stress/OOD). All 1{,}000 held-out drawings carry D/C labels for drawing evidence (D1--D3) and construction burden (C1--C3). Grid cells show equal-system strict-P3 $Q_{0.5}$ on Main-900 (darker means lower); across up to three attempts (P3), 18.0\% of drawings defeat all ten systems, concentrated at C3.}
\label{fig:pipeline}
\end{figure*}

Two measurement gaps in current benchmarks limit what they establish about end-to-end reliability. First, averaging geometric similarity only over successful exports excludes every program that fails to run, construct a solid, or export STEP. Full-denominator scoring is standard in execution-based code benchmarks such as HumanEval \citep{chen2021codex}, yet conditional geometry remains common in CAD generation \citep{yuan2024openecad,doriscadcoder2025,zhang2026benchcad}. At one direct attempt on our benchmark, the system with the highest mean volumetric overlap on its valid outputs (IoU 0.886) produces valid geometry on only 27.4\% of drawings and solves 25.2\% overall at IoU $\geq 0.5$, whereas the highest-coverage system produces valid geometry on 90.0\% and solves 64.5\% (Figure~\ref{fig:pipeline}A). Second, visual CAD benchmarks commonly use rendered views or pair drawings directly with 3-D models, leaving drawing-conditioned code supervision and stage-level failure accounting underexplored. High similarity on a small valid subset does not establish end-to-end reliability.

We treat drawing-to-CAD as an execution-based program-synthesis task: retain every drawing in the denominator, then inspect generated code and execution records to locate where losses occur. Screening \candidateset{} candidates from \rawmodelcount{} authorized industrial source files yields \expertset{} execution-validated drawing--program--STEP triples in \benchmarkname{} (Figure~\ref{fig:pipeline}B). Our contributions are:
\begin{itemize}
  \item \textbf{Industrial drawing-to-CAD data.} From authorized industrial assets, annotators write \expertset{} execution-validated build123d programs from drawings alone before validation against independent reference STEP solids; held-out cases carry separate drawing-evidence (D) and construction-burden (C) labels.
  \item \textbf{All-record evaluation protocol.} Every drawing stays in the denominator through generation, execution, STEP export, and geometry comparison; fixed attempt budgets separate one-attempt direct generation (P1) from system-specific recovery (P3).
  \item \textbf{Frozen diagnostic layer.} DimF1 measures numeric agreement between expert and generated programs, a plan score frozen on 2,000 separate expert programs checks construction-difficulty structure, and terminal logs classify where failed runs stop.
\end{itemize}

\section{Related Work}

Research on engineering drawings and programmatic CAD spans geometric corpora, drawing parsers, and code synthesis (Table~\ref{tab:related}). Foundational CAD datasets provide B-reps, sketches, and modeling sequences \citep{koch2019abc,seff2020sketchgraphs,willis2021fusion360,wu2021deepcad}, while vector and raster parsers recover 2-D primitives, dimensions, or operation sequences \citep{qin2025drawing2cad,niu2025phtcad}. Programmatic methods generate CAD scripts from text, point clouds, or renders \citep{khan2024text2cad,xie2025textcadquery,alrashedy2025cadcodeverify,ruckhovich2024cadrecode}, including \cadcodercot{}\footnote{Two 2025 works share ``CAD-Coder'': we write CAD-Coder-CoT for \citet{guan2025cadcodertext} and CAD-Coder for \citet{doriscadcoder2025}.}, OpenECAD, \cadcoderbaseline{}, Img2CAD, and CADDreamer \citep{yuan2024openecad,you2024img2cad,li2025caddreamer}.

Closest to our task are datasets linking technical views to parametric structures. PlankAssembly reconstructs cabinet plank programs in an axis-aligned cuboid DSL from synthetic dimensionless orthographic views \citep{hu2023plankassembly}. CAD2Program maps production cabinet drawings to Python proxy lists of predefined library parts and parameters, evaluated by primitive matching and parameter accuracy \citep{wang2025cad2program}. BenchCAD evaluates executable CadQuery across capability tiers from four canonical views rendered from procedural part-family builders \citep{zhang2026benchcad}. OmniMech pairs SolidWorks drawings with native 3-D models and scores generated programs by execution pass rate and conditional geometry on valid outputs \citep{lu2026omnimech}. \benchmarkname{} pairs dimensioned industrial drawings with per-drawing human-written build123d programs validated against pre-existing STEP solids, and scores geometry across all drawings.

Execution-grounded code and visual-to-code benchmarks evaluate what a program produces \citep{chen2021codex,si2024design2code}, and CAD generation similarly uses kernel execution, geometric comparison, and repair feedback \citep{alrashedy2025cadcodeverify,niu2026cadrl,cadsmith2026}. Adopting full-denominator scoring for drawing-to-CAD, we pair fixed attempt budgets with pre-execution code proxies (DimF1 and a frozen plan score) and runtime terminal states.

\section{Benchmark Design}

\subsection{Task and Benchmark Construction}

Given an engineering drawing PDF $P$, we deterministically render normalized PNG pages $I$ (300\,dpi, white-margin cropped, longest side 1536\,px), which form the model's only visual input. A predicted build123d program $C_p$ executes in an isolated 60-second sandbox to construct a solid $S_p$ and export it as STEP. Each held-out drawing carries a drawing-evidence label D, describing how much reading and view-integration burden the page imposes, and an expert-construction label C, describing the burden of one valid canonical construction. This task protocol requires executable parametric code and scores execution and exported 3-D geometry; downstream interactive editing is outside our scope.

\benchmarkname{} begins with \rawmodelcount{} pre-existing industrial source files authorized for research, public release, and internal access. Drawing PDFs and reference STEP models are paired by filename within batches after removing duplicate or anomalous pairs; weapons, aerospace, energy-infrastructure, and other sensitive designs are excluded before criteria-guided selection identifies \candidateset{} candidates spanning dimensions, operations, annotation clutter, and D/C-decoupled layouts. Over three months, \annotatorcount{} graduate annotators wrote single-file build123d programs using only normalized PNG pages; reference STEP geometry was withheld during coding and introduced after submission for validation. Automated execution, solid-validity, STEP-export, geometry, and code-quality gates plus senior review reject \filteredset{} cases and retain \expertset{} validated triples, split into \trainset{} training, \devset{} development, and \heldoutset{} held-out cases (Appendix~\ref{app:annotation-protocol}).

\subsection{Drawing and Construction Difficulty}

The D and C labels separate drawing evidence from expert construction burden. D1--D3 progress from sparse drawings to dense multi-view inputs with hidden, section, detail, or implicit constraints. C1 is typically one planar profile extruded along one axis. C2 combines axis-aligned features such as holes, slots, and pockets through Boolean add/cut operations. It may use secondary workplanes or selectors, code that chooses faces or edges by geometric rules. C3 covers non-orthogonal operations such as revolve, sweep, or loft, and regular structures built with parameterized repetition. Incidental coding loops do not raise C.

The coarse level is $\mathrm{Level}(x)=\max(\mathrm{D}\text{-level}(x),\mathrm{C}\text{-level}(x))$, while D/C cells retain the source of burden. Only the \difficultycandidate{}-case pool receives formal D/C labels from drawing semantics and reference STEP: \heldoutset{} form the held-out benchmark, and the disjoint 2,000 expert programs form the plan-scorer development set. All \seniorcount{} senior annotators independently label \irrauditset{} random cases before adjudication; Fleiss' $\kappa_D=\kappad{}$ and $\kappa_C=\kappac{}$ exceed \kappathreshold{} (Appendices~\ref{app:label-agreement}--\ref{app:level-rules}).

\subsection{All-Record Evaluation}

Attempt budgets distinguish first-attempt reliability from system-specific recoverability. P1 retains \texttt{attempt\_00}; P3 retains \texttt{attempt\_00--02}, one direct attempt plus at most two protocol-specific additions. P1 is the primary comparison, whereas P3 measures recoverability under each system's own repair or retry policy. Artifact resolution, execution, and metric validity are recomputed per budget (Appendix~\ref{app:metric-protocol}).

Across all $N$ held-out drawings, Pass measures the fraction with at least one successful execution within the budget, separating code execution from export and geometry checks. MetricCov measures the fraction of all $N$ drawings yielding a valid STEP solid with defined Chamfer distance (CD) and volumetric intersection over union (IoU). Both STEP solids are tessellated, centered independently, scaled by the shared reference bounding-box extent $s_g$ to preserve prediction-to-reference size differences, and rotated independently into deterministic principal-axis (\texttt{canonical}) poses. CD sums the two directional mean-squared nearest-neighbor distances over 8,192 uniformly sampled surface points per mesh (reported as $\mathrm{CD}\times 10^3$), and IoU computes volumetric overlap of filled meshes voxelized at pitch $1/64$ on the shared reference-scale lattice (Appendix~\ref{app:metric-protocol}). We average CD and IoU over the $n_{\mathrm{metric}}$ valid outputs; MetricCov reports what fraction of all drawings those outputs represent.

All-record success retains all $N$ drawings:
\begin{equation}
Q_{\tau}^{(k)}=\frac{1}{N}\sum_{i=1}^{N}\mathbf{1}\!\left[m_i^{(k)}\land \mathrm{IoU}_i^{(k)}\geq\tau\right]
\end{equation}
where $m_i^{(k)}$ denotes metric validity, so failed execution or export counts as unsuccessful; when $n_{\mathrm{metric}}>0$, $Q_{\tau}^{(k)}=\mathrm{MetricCov}^{(k)}\Pr(\mathrm{IoU}_i^{(k)}\geq\tau\mid m_i^{(k)}=1)$ (Figure~\ref{fig:pipeline}A). We use $\tau=0.5$ to measure coarse volumetric agreement (local dimension errors can persist at high IoU; Figure~\ref{fig:failure-modes}). Geometry scores depend only on the exported STEP solid, treating distinct construction histories that build the same shape equally. Program structure and execution logs are analyzed separately as diagnostics, and \codeq{} evaluates coding conventions on build123d outputs.

\subsection{Code-Level Diagnostics}

\begin{figure*}[!t]
\centering
\includegraphics[width=\textwidth]{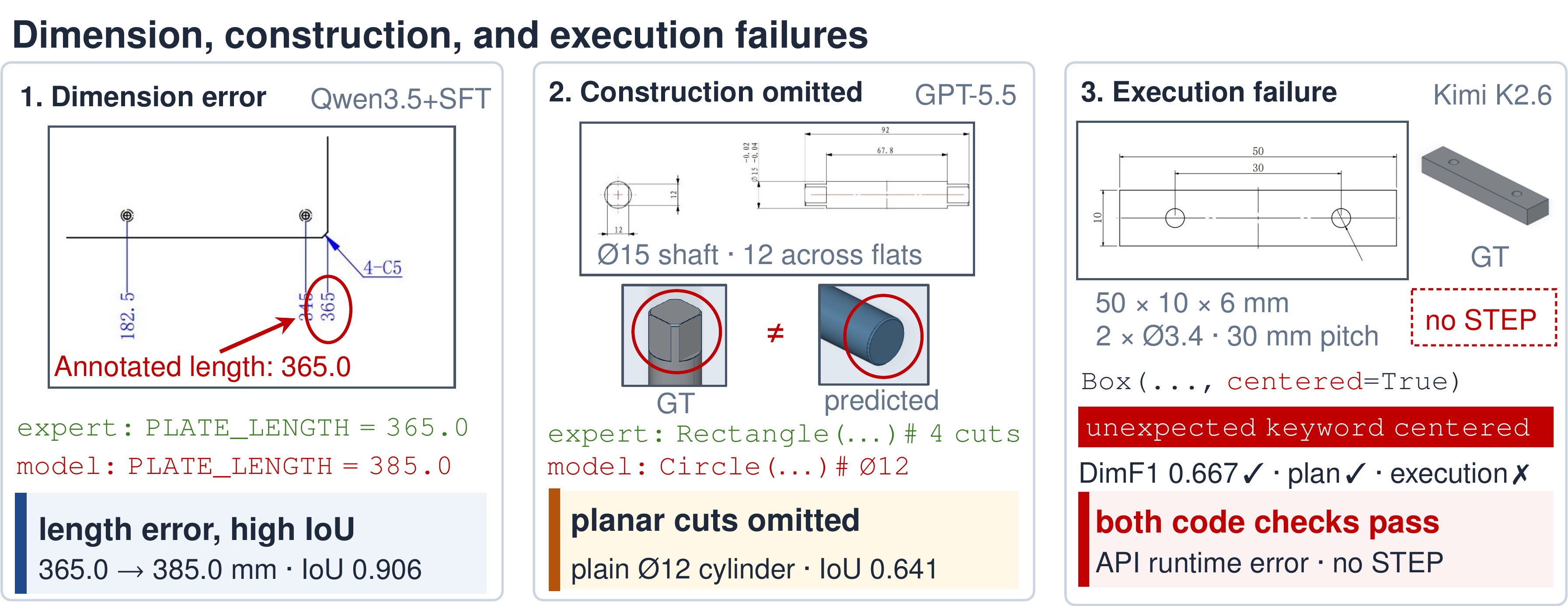}
\caption{Three failure modes on frozen P1 outputs, examined through two code proxies and execution. (1) Dimension error (\sftmainvlm{}, L1\_D1\_C1\_000162): annotated length 365.0~mm (circled) becomes 385.0 in code while reaching IoU~0.906. (2) Omitted construction (\gptclosed{}, L3\_D1\_C3\_000045, IoU~0.641): a $\varnothing 15$~mm shaft with 12~mm across flats becomes a plain $\varnothing 12$~mm cylinder without planar cuts. (3) Execution failure (\kimiclosed{}, L1\_D1\_C1\_000092): a 50$\times$10$\times$6~mm two-hole plate calls \texttt{Box(..., centered=True)}, raising an unexpected-keyword error and producing no STEP despite passing both code proxies.}
\label{fig:failure-modes}
\end{figure*}

Figure~\ref{fig:failure-modes} illustrates the three loss modes tracked on frozen P1 outputs: dimension values in code, construction structure in code, and runtime solid generation.

DimF1 is a code-level proxy for dimension recovery. The same extractor applies safe scalar evaluation, bounded mock traces, assignment fallback, and AST traversal to expert and generated programs, producing signed multisets $P_r$ and $P_g$. Under reference-relative matching, a generated value $a\in P_g$ matches a reference value $b\in P_r$ within a 0.5\% code-number tolerance ($\epsilon=10^{-9}$):
\begin{equation}
\frac{|a-b|}{\max(|b|,\epsilon)}\leq 0.005.
\end{equation}
Maximum-cardinality matching gives precision $M/|P_g|$ and recall $M/|P_r|$; DimF1 is their harmonic mean, and missing code scores zero. Alternative parameterizations of the same shape can yield different DimF1 values. We calibrate the proxy by removing common template constants, comparing with 1,000 within-system derangements, and testing record-level associations with execution and IoU (Appendix~\ref{app:validity-rescue}).

The plan score is a code-level proxy for construction-structure recovery, fit on 2,000 disjoint expert programs and frozen and hashed before evaluation. A generic extractor records AST calls, adjacent call pairs, active context managers, calls inside loops or reachable helpers, and program-structure counts.

For $b\in\{\mathrm{C2+},\mathrm{C3}\}$, the continuous score is
\begin{equation}
\begin{aligned}
u_j(x)&=\log\!\left(1+\operatorname{clip}(x_j,0,100)\right),\\
\widetilde{u}_{jb}
  &=\frac{u_j(x)-\mu_{jb}}{\nu_{jb}},\\
s_b(x)
  &=\operatorname{logit}^{-1}\!\left(
    \beta_{0b}+\sum_j\beta_{jb}\widetilde{u}_{jb}
  \right),\quad \beta_{jb}\geq 0.
\end{aligned}
\end{equation}
Here, $x_j$ is the count of feature $j$, and $\mu_{jb}$ and $\nu_{jb}$ are the training-fold mean and scale of $u_j(x)$ for model $b$. Five-fold development selects features, the feature count, and the L2 penalty by pooled out-of-fold AUC, with decision thresholds maximizing out-of-fold balanced accuracy. Both frozen models use 64 features and L2=10, with thresholds 0.4430 for C2+ and 0.4215 for C3.

For C1, the label-facing value is one when parsing succeeds and an active call belongs to the 88-name vocabulary observed in at least 10 scorer-development programs, and zero otherwise. C2 and C3 use their corresponding continuous scores. The plan criterion is the C1 indicator or the thresholded C2+/C3 score. This level-matched definition reflects structures associated with the assigned C burden while allowing valid CAD histories to differ. Appendix~\ref{app:validity-rescue} reports frozen validation and feature coefficients.

The third diagnostic measures executable realization after both code-level checks pass:
\begin{equation}
E_{\mathrm{fail}}^{(k)}(t)=\Pr\!\left[e^{(k)}=0\mid \mathrm{DimF1}^{(k)}\geq t,\ z_C^{(k)}=1\right],
\end{equation}
where $e^{(k)}=1$ if at least one attempt executes within budget $k$ ($0$ otherwise), and $z_C^{(k)}=1$ if the plan criterion for the assigned C label is met. P1 is primary; the post hoc $t=.60$ is the highest tested threshold retaining at least 20 eligible records per build123d system. We report pooled and equal-system means plus threshold sensitivity.

\subsection{Reliability Audits}

\begin{table*}[!t]
\centering
\small
\setlength{\tabcolsep}{4.2pt}
\begin{tabular}{@{}L{0.24\textwidth}
S[table-format=3.1,round-mode=places,round-precision=1,round-pad=true]
S[table-format=3.1,round-mode=places,round-precision=1,round-pad=true]
S[table-format=3.0,round-mode=places,round-precision=0]
S[table-format=3.3,round-mode=places,round-precision=3,round-pad=true]
S[table-format=1.3,round-mode=places,round-precision=3,round-pad=true]
S[table-format=3.1,round-mode=places,round-precision=1,round-pad=true]@{}}
\toprule
System & {Pass1 (\%) $\uparrow$} & \multicolumn{2}{c}{MetricCov@1 $\uparrow$} & {CD $\times 10^3$ $\downarrow$} & {IoU $\uparrow$} & {$Q_{0.5}$ (\%) $\uparrow$} \\
\cmidrule(lr){3-4}
 &  & {(\%)} & {$n_{\rm metric}$} &  &  &  \\
\midrule
\qwenclosed{} & 20.4 & 20.4 & 204 & 10.115 & 0.630 & 12.8 \\
\gptclosed{} & 55.3 & 55.1 & 551 & 6.649 & 0.662 & 37.6 \\
\kimiclosed{} & 12.1 & 12.1 & 121 & \multicolumn{1}{c}{\underline{\tablenum[table-format=3.3]{2.601}}} & \multicolumn{1}{c}{\underline{\tablenum[table-format=1.3]{0.858}}} & 10.9 \\
\geminiclosed{} & 27.4 & 27.4 & 274 & \bfseries 2.156 & \bfseries 0.886 & 25.2 \\
\glmclosed{} & 10.4 & 10.4 & 104 & 5.720 & 0.826 & 9.2 \\
\claudeclosed{} & \bfseries 90.0 & \bfseries 90.0 & \bfseries 900 & 9.352 & 0.686 & \bfseries 64.5 \\
\midrule
\hfmainvlm{} & 0.0 & 0.0 & 0 & \multicolumn{1}{c}{--} & \multicolumn{1}{c}{--} & 0.0 \\
\sftmainvlm{} & 55.9 & 55.7 & 557 & 5.622 & 0.719 & \multicolumn{1}{c}{\underline{\tablenum[table-format=3.1]{40.7}}} \\
\midrule
\cadcoderbaseline{}\cadcoderscalemark{} & 25.9 & 25.9 & 259 & 151.723 & \multicolumn{1}{c}{$<0.001$} & 0.0 \\
\openecadbaseline{}\cadcoderscalemark{} & \multicolumn{1}{c}{\underline{\tablenum[table-format=3.1]{63.8}}} & \multicolumn{1}{c}{\underline{\tablenum[table-format=3.1]{62.9}}} & \multicolumn{1}{c}{\underline{\tablenum[table-format=3.0]{629}}} & 82.993 & 0.135 & 3.9 \\
\bottomrule
\end{tabular}
\caption{Strict-P1 direct generation on 1,000 held-out cases. Pass1 is execution success; MetricCov@1 is valid-STEP geometry coverage; $Q_{0.5}$ is all-record success at IoU $\geq0.5$. Chamfer distance (CD) and IoU condition on the $n_{\rm metric}$ valid outputs. Bold and underline mark the top two unrounded values; $<0.001$ denotes positive IoU. \cadcoderscalemark{} marks specialists in the scale-normalized audit (Appendix~\ref{app:scale-normalized}); displayed values retain scale.}
\label{tab:overall-strict-p1}
\end{table*}

Main-900 association models use categorical D/C terms with system fixed effects, measuring each axis by partial $R^2$ against a reduced model omitting that axis, with case-joint bootstrap intervals for held-out composition uncertainty. Supplementary checks apply part-family stratification, inverse-probability weighting, and worst-case missing-IoU bounds (Appendix~\ref{app:dc-sensitivity}), a ten-system per-case Oracle over frozen outputs, and a scale-normalized audit replacing reference divisor $s_g$ with prediction extent $s_p$ on common valid pairs (Appendix~\ref{app:scale-normalized}).

\section{Experiments}

\subsection{Protocol and Research Questions}

The \heldoutset{} held-out cases comprise \leveleval{} level-balanced Main cases (Main-900, \perlevel{} per level) and \stresstest{} Stress/OOD cases spanning axis-decoupled, single-hard-axis, and dual-hard-axis cells; all come from the \difficultycandidate{}-case D/C pool. Splits exclude duplicates and near-identical drawings, holding out variant groups for Stress/OOD where reliable metadata exist (Appendix~\ref{app:split-policy}).

An evaluated system is a model plus its prompt template, output language, and repair or retry policy. We ask four questions. RQ1: How do all-record success, metric coverage, and conditional geometry rank systems? RQ2: Do DimF1 and the frozen plan score capture dimension and construction-structure signals before execution? RQ3: How often does execution fail after both diagnostic criteria pass? RQ4: Which terminal states dominate artifact-invalid records under P3?

P1 is primary because every system receives one direct generation attempt. Under P3 (one direct attempt plus at most two protocol-specific additions), available recovery differs by system: error-conditioned repair where supported, native \openecadbaseline{} retry, and no additional \cadcoderbaseline{} attempt.

Code-level diagnostics cover all 1,000 P1 outputs per system across the eight build123d-native systems (8,000 records); specialists emit non-build123d representations and are excluded. RQ2 uses Main-900 for adjusted D/C associations and the full set for sensitivity. RQ3 also reports the Base--SFT and P1-to-P3 budget contrasts. All contrasts remain within system (Appendix~\ref{app:dc-sensitivity}).

\subsection{Models and Comparison Boundary}

General VLMs comprise \closedvlms{}, \hfmainvlm{}, and \sftmainvlm{}. The \cadcoderbaseline{}~\citep{doriscadcoder2025} and \openecadbaseline{}~\citep{yuan2024openecad} specialists retain released native inference pipelines trained on CAD renders. Their results test transfer to industrial drawings, including the native unit convention. The primary evaluation retains scale; the paired scale-normalized analysis appears in Appendix~\ref{app:scale-normalized}, and deployment details appear in Appendix~\ref{app:cadcoder-scale-audit}.

The adapted Qwen checkpoint applies low-rank adaptation (LoRA)~\citep{hu2022lora} supervised fine-tuning (SFT) on \trainset{} expert programs. Prompt Template A defines single-turn direct generation for all general VLMs; Template B supplies execution-error feedback for attempts 01--02 where supported. Appendix~\ref{app:prompt-protocol} gives the prompts, and Appendix~\ref{app:closed-api-provenance} records closed-model IDs and uniform decoding settings.

\section{Results and Analysis}

\subsection{All-Record Scoring Changes System Ordering (RQ1)}

\begin{figure*}[!t]
\centering
\includegraphics[width=\textwidth]{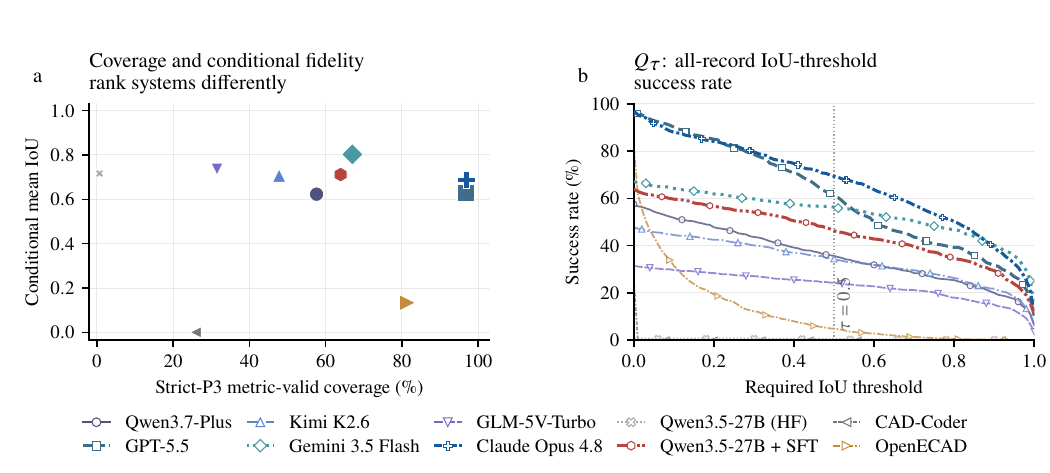}
\caption{Strict-P3 coverage and fidelity on all 1,000 cases. (a) MetricCov versus conditional IoU; area encodes $n_{\rm metric}$. (b) All-record $Q_{\tau}$ curves. P3 fixes the attempt cap, not repair or retry semantics.}
\label{fig:coverage-fidelity}
\end{figure*}

All-record success and conditional geometry favor different systems. At P1, \claudeclosed{} attains 90.0\% MetricCov and the highest $Q_{0.5}$, 64.5\% (Table~\ref{tab:overall-strict-p1}). \geminiclosed{} attains the highest conditional IoU, 0.886, but produces metric-valid geometry on 27.4\% of cases and reaches $Q_{0.5}=25.2\%$. MetricCov and conditional IoU reverse 21 of 36 comparable P1 system pairs. Among the seven build123d systems with defined conditional IoU, the two rankings also disagree for 12 of 21 pairs. At P3, 24 of 45 pairs reverse, showing that similarity averaged over valid outputs does not preserve the coverage ordering (Figure~\ref{fig:coverage-fidelity}; Appendix~\ref{app:stage-alignment}).

A per-case Oracle audit quantifies complementarity among the ten frozen output sets; cases that no output solves form the shared unsolved set. At P3, 18.0\% of drawings remain unsolved, rising from 0.3\% on L1 to 42.0\% on Stress/OOD and above 50\% in D2/C3 and D3/C3 (Appendix~\ref{app:oracle-union}).

\subsection{Code-Level Diagnostics Track Dimension and Construction Signals (RQ2)}

\begin{figure*}[!t]
\centering
\includegraphics[width=\textwidth]{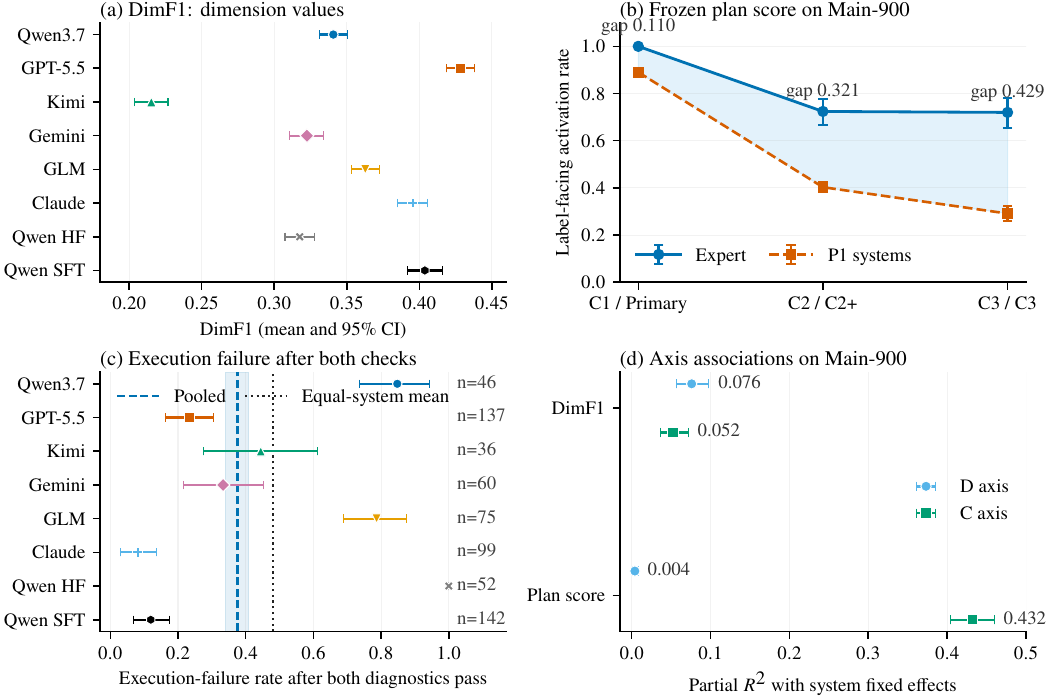}
\caption{Calibrated code-level diagnostics. (a) P1 DimF1. (b) Same-case expert and model plan-criterion activation on Main-900; shading gives paired gaps. (c) P1 execution failure after DimF1 $\geq .60$ and the plan criterion pass; dashed and dotted lines give pooled and equal-system means, with denominators at right. (d) D/C partial $R^2$ for DimF1 and the level-matched plan score with system fixed effects on Main-900. Points, bars, and bands give 95\% case-resampling intervals. CAD-Coder and OpenECAD are excluded because their native output languages do not expose comparable build123d programs.}
\label{fig:tier0-proxies}
\end{figure*}

DimF1 captures case-specific dimension values before execution: every build123d system exceeds its 1,000-derangement null by 0.133--0.266, while removing template constants shifts any mean by at most 0.016 (Figure~\ref{fig:tier0-proxies}a; Appendix~\ref{app:validity-rescue}). Despite 0\% Execute@1, unadapted \hfmainvlm{} scores 0.318 against its 0.126 derangement baseline. All seven estimable within-system DimF1--IoU correlations are positive (0.173--0.444), and in 7,000 records with system fixed effects, execution odds rise by $1.308\times$ per 0.1 DimF1 and by $2.344\times$ when the plan criterion passes.

On Main-900 expert programs, the frozen plan score reaches balanced accuracy 0.756 (AUC 0.841) for C2+ and 0.721 (AUC 0.803) for C3. On Stress/OOD, AUC remains 0.752 and 0.706, whereas balanced accuracy under the frozen development thresholds drops to 0.550 and 0.636, showing that score ordering transfers better than fixed threshold calibration (Appendix~\ref{app:validity-rescue}). The expert--model plan-criterion gap widens from 0.110 at C1 to 0.321 at C2 and 0.429 at C3 (Figure~\ref{fig:tier0-proxies}b); DimF1 associates modestly with both axes (partial $R^2$ 0.076 for D, 0.052 for C), while the level-matched plan score tracks C strongly (0.432) and D weakly (0.004; Figure~\ref{fig:tier0-proxies}d).

Reliability audits test scale, orientation, and case-composition sensitivity. Per-shape scale normalization alters general-system conditional IoU by at most 0.006, but raises \openecadbaseline{} from 0.135 to 0.407 and \cadcoderbaseline{} from $<0.001$ to 0.197 on common valid P1 outputs; a 24-axis rotation search shifts specialist IoU by at most 0.007. Within L2, all seven general or adapted systems with metric-valid P1 outputs attain lower $Q_{0.5}$ on the 100 construction-heavy D1/C2 drawings than on the 100 drawing-heavy D2/C1 drawings; part-family stratification and inverse-probability weighting give negative point estimates for all seven (four intervals below zero each). For the two high-coverage systems, the P3 mean IoU difference (D1/C2 minus D2/C1) remains negative under worst-case 0/1 bounds for missing IoUs (Appendices~\ref{app:dc-sensitivity} and~\ref{app:scale-normalized}).

\subsection{Executable Realization Still Fails after Both Diagnostics Pass (RQ3)}

At P1, 243 of 647 predictions passing both diagnostic criteria still fail to execute: 37.6\% [34.0, 40.9] pooled and 48.1\% [44.4, 51.7] with equal system weight. Executable CAD still requires valid API calls, exposed result solids, and satisfied geometry-kernel preconditions (Figure~\ref{fig:tier0-proxies}c; Appendix~\ref{app:validity-rescue}).

The Base--SFT pair probes whether the training split supports adaptation: Parse@1 changes from 91.8\% to 95.6\%, Execute@1 and STEP@1 rise from 0\% to 55.9\%, and $Q_{0.5}$ rises from 0\% to 40.7\% (Table~\ref{tab:overall-strict-p1}; Appendix~\ref{app:evaluation-audits}).

P1-to-P3 gains reflect each system's recovery policy under the three-attempt cap (Supplementary Figure~\ref{fig:repair-failure}a).

\subsection{Invalid Outputs Concentrate in Python and CAD-API States (RQ4)}

Python and build123d/API states account for 74.9\% of the P3 artifact-invalid scope. Among 4,256 artifact-invalid system--case records, build123d/API runtime errors contribute 1,776 (41.7\%) and Python syntax, name, or import errors contribute 1,412 (33.2\%) (Supplementary Figure~\ref{fig:repair-failure}b; Table~\ref{tab:failure-taxonomy-app}). Within those 3,188 Python/API records, 1,430 are symbol or call-signature errors and 7 are library-version mismatches (1,437 total, or 33.8\% of all artifact-invalid outputs).

Adaptation also shifts the composition of remaining failures: Python/API states drop from 778 of 993 unadapted failures to 96 of 361 adapted failures, whereas missing-result and kernel/construction states rise from 212 of 993 to 259 of 361, shifting the bottleneck toward valid 3-D object construction.

\section{Limitations}

Our diagnostics track code- and runtime-level signals: DimF1 matches numeric values extracted from code without checking feature, unit, or view binding; the plan score predicts corpus C labels from AST structure without verifying part-specific feature checklists, and its fixed thresholds transfer imperfectly to Stress/OOD. D/C comparisons across disjoint parts are observational, post-filter execution rates depend on the DimF1 cutoff, and terminal records identify where a run stops rather than underlying visual errors. Downstream interactive editing is not tested.

The dataset draws from one industrial archive under a build123d-centered protocol. The Base--SFT probe uses one training run (seed 42), and case-bootstrap intervals reflect test-set composition rather than retraining or decoding variance. Closed APIs do not expose fixed weight snapshots, specialists run render-trained native pipelines, and the ten-system Oracle summarizes complementarity across frozen outputs.

\FloatBarrier
\section{Conclusion}

\benchmarkname{} tests whether systems can compile real industrial drawings into parametric CAD programs that execute and build the specified 3-D parts. Keeping every drawing in the denominator changes rankings: systems with the highest similarity on valid outputs are often not those that most reliably deliver valid geometry. Pre-execution proxies and terminal logs separate losses across dimension values, construction structure, and runtime execution, showing that numerical and structural code signals do not guarantee kernel-valid solids. Reporting all-record success alongside coverage and stage diagnostics makes progress on both geometric fidelity and end-to-end execution directly measurable.

\appendix
\setcounter{figure}{0}
\setcounter{table}{0}
\setcounter{listing}{0}
\setcounter{equation}{0}
\renewcommand{\thefigure}{S\arabic{figure}}
\renewcommand{\thetable}{S\arabic{table}}
\renewcommand{\thelisting}{S\arabic{listing}}
\renewcommand{\theequation}{S\arabic{equation}}
\setcounter{secnumdepth}{2}
\section{Benchmark Construction, Annotation, and Splits}

This technical appendix follows the terminology, notation, and attempt-budget definitions of the main paper. Appendix A documents the benchmark records, annotation process, labels, splits, and released assets.

\begin{table*}[t]
\centering
\small
\setlength{\tabcolsep}{3pt}
\begin{tabular}{@{}L{0.115\textwidth}L{0.145\textwidth}L{0.175\textwidth}L{0.12\textwidth}cL{0.14\textwidth}L{0.145\textwidth}@{}}
\toprule
Work & Visual input & Representation/target & Geometry reference & Exec. & Reported size & Difficulty axes \\
\midrule
\multicolumn{7}{@{}l}{\emph{CAD resources}}\\
ABC \citep{koch2019abc} & --- & B-rep models & B-rep/STEP & --- & $>1$M models & --- \\
DeepCAD \citep{wu2021deepcad} & --- & CAD command sequence & CAD solid & \checkmark & 178,238 models & --- \\
\midrule
\multicolumn{7}{@{}l}{\emph{Engineering-drawing input}}\\
PlankAssembly \citep{hu2023plankassembly} & Synthetic 3-view HLR lines (no dim.) & Cabinet plank cuboid DSL & Per-plank bbox / mesh & --- & 26,707 cabinet models & --- \\
Drawing2CAD \citep{qin2025drawing2cad} & SVG, 1/3/4 views & CAD operation sequence & CAD-kernel solid & \checkmark & 157,591 pairs & --- \\
PHT-CAD \citep{niu2025phtcad} & Raster drawing & 2D primitives, dimensions, constraints & 2D annotations & --- & 10.26M train / 3k test & --- \\
CAD2Program \citep{wang2025cad2program} & Raster cabinet drawing & Python proxy list of predefined parts & Matched 3D primitive bboxes & --- & 368K cabinet pairs & --- \\
OmniMech \citep{lu2026omnimech} & SolidWorks drawing (views/dim.) & Native model (no per-case expert Python reported) & Native SolidWorks / STEP & \checkmark & 251K pairs (5k/2k eval) & --- \\
\midrule
\multicolumn{7}{@{}l}{\emph{Image- or point-conditioned program generation}}\\
OpenECAD \citep{yuan2024openecad} & CAD render, 1/few views & CAD command language & CAD-API solid & \checkmark & 0.55--3.1B parameters & --- \\
CAD-Coder \citep{doriscadcoder2025} & CAD render & CadQuery Python & CAD solid & \checkmark & 163,671 image--code pairs & --- \\
CAD-Recode \citep{ruckhovich2024cadrecode} & Point cloud & CadQuery Python & B-rep/point cloud & \checkmark & 1M procedural & --- \\
\midrule
\multicolumn{7}{@{}l}{\emph{Executable benchmarks}}\\
CADSmith \citep{cadsmith2026} & --- (text) & CadQuery Python & OCC measurements & \checkmark & 100 prompts & Prompt tiers T1--T3 \\
BenchCAD \citep{zhang2026benchcad} & 4 orthographic renders & CadQuery Python & Voxel occupancy & \checkmark & 17,900 / 106 families & 3 tiers; QA L1--L4 \\
\textbf{Ours} & \textbf{Raster industrial drawing} & \textbf{build123d Python} & \textbf{STEP} & \checkmark & \textbf{9,512 / 1,000 held-out} & \textbf{D/C on all 1,000 held-out cases} \\
\bottomrule
\end{tabular}
\caption{Representative design-space comparison of CAD resources, visual program-generation methods, and executable benchmarks cited in this paper. ``Exec.'' indicates geometry-kernel execution during evaluation. Reported size retains each source's native unit and is not a performance comparison; our 9,512 cases are individually hand-authored and gated at voxel IoU $\geq0.99$, and D/C labels cover all 1,000 held-out cases.}
\label{tab:related}
\end{table*}

\subsection{Benchmark Record Schema and Release Scope}

All \expertset{} validated records are drawing--code--STEP triples and share a core record schema containing a sample identifier, source-PDF identifier, one or more normalized PNG page references, reference STEP, available metadata, preprocessing log, split assignment, validation status, operation tags, feature tags, candidate-selection fields, evaluation eligibility flags, and an artifact-access field. Validation does not imply formal difficulty annotation: D-level, C-level, final-level, and difficulty-evidence fields are populated only for the \difficultycandidate{} records in the D/C annotation pool. Every held-out benchmark record is selected from this pool. Train and Dev records do not receive formal D/C labels by default; such fields are present only when a record was separately included in the annotation pool. Candidate-selection fields record the part-family identifier, variant-group identifier when available, dimension profile, drawing-layout profile, annotation-density profile, operation-coverage tags, ambiguity flag, and inferred-dimension notes. Optional automatic cues may include view count, section/detail indicators, hidden-line indicators, dense-annotation indicators, visible pattern cues, and estimated operation count. These cues are not hard label rules because PNG drawings may contain title blocks, tables, manufacturing notes, and other non-geometric clutter. Internal annotation records additionally contain expert build123d code, execution logs, exported expert STEP, extracted parameter tables, annotator/reviewer identifiers, documented-exception fields, reference-style flags, and review notes. We release on Hugging Face (\url{https://huggingface.co/datasets/AICAD/Draft2CAD-Bench}): (i) the complete \trainset{}-case training corpus---source drawings, normalized PNG pages, and expert build123d programs; (ii) the evaluation harness, prompt templates, frozen plan scorer, and all analysis and plotting scripts; (iii) frozen split, label, and manifest metadata; and (iv) a stratified 10\% public sample of each held-out level, including Stress/OOD, with drawings and reference STEP for local validation. The remaining held-out references are withheld behind a submission-based evaluation service to preserve test integrity, not because of licensing restrictions. Their SHA-256 digests are published at release time as a commitment against post hoc reference changes.

\subsection{Industrial Source and Expert Annotation Protocol}
\label{app:annotation-protocol}

The dataset is designed around real industrial drawings, not synthetic CAD renderings or procedurally generated toy parts. The source archive contains \rawmodelcount{} pre-existing, fully authorized industrial source files; drawing PDFs and reference STEP models are paired by filename within batches, with duplicate or anomalous pairs removed before screening. Selected benchmark records associate drawings with these pre-existing STEP references. Research use, public release, and internal access are permitted. Source metadata may contain a company name, part number, material, supplier, and revision history, but no customer information. Weapons, aerospace, energy-infrastructure, and other sensitive designs are completely filtered before candidate selection. All selected drawings contain multiple engineering views. Some also contain isometric views, section views, hidden lines, local details, title blocks, revision tables, tolerance notes, manufacturing symbols, projection conventions, and crowded dimensions. The held-out part-family, construction-feature, and D/C compositions are reported below.

Candidate selection covers repeated part families, size variants, drawing layouts, dimensioning conventions, and CAD operations. Size variants include normal cases and stress cases such as extreme aspect ratios, thin walls, small holes, large chamfers, and dense hole spacing. Drawing variants include different view layouts, section/detail views, hidden-line usage, and dimensioning conventions. The selection process also balances annotation density, crossed leader lines, title-block or table interference, and CAD-operation coverage. Drawings with missing essential dimensions or incompatible interpretations are excluded before annotation. Cases with lightly inferable dimensions can be retained only if the inferred values are explicitly marked in the annotation record.

Annotation was completed over three months by \annotatorcount{} graduate annotators with CAD and computer-science backgrounds after common protocol training. Annotators used only the normalized PNG page(s) as modeling references; paired STEP geometry was withheld until program submission and then introduced for acceptance. Accepted STEP references later support construction labeling and benchmark geometry evaluation. AI-assisted tools were permitted, but annotators remained responsible for checking and submitting the final single-file build123d Python program. Expert annotations follow a fixed CAD-as-code delivery standard. The goal is not to write the shortest script or to match only the visual silhouette, but to create a reproducible parametric construction program that can be executed, inspected, exported, and used as supervision. Directly importing the target STL, OBJ, or STEP geometry, or wrapping an existing mesh as the delivered build123d solution, is forbidden.

The required program structure is: imports, parameter definitions, optional helper functions, modeling, geometry validation, STEP export, and visualization. Each file must be single-file runnable with fixed imports including build123d and the visualization backend. The default unit is millimeters. A global Boolean tolerance such as \texttt{BOOLEAN\_EPS} is defined to avoid coplanar cuts, zero-overlap fuses, and other kernel-instability cases. The coordinate convention must be stated, preferably using the main body center as the origin and X/Y/Z as length/width/height directions unless the drawing has a clearer engineering datum.

All dimensional values must be centralized as semantic parameters. Variable names should reflect physical or topological meaning, such as \texttt{base\_length}, \texttt{hole\_dia}, \texttt{slot\_width}, \texttt{fillet\_radius}, \texttt{hole\_spacing\_x}, or \texttt{boss\_height}. Raw dimensions must have comments describing their meaning, and derived dimensions should encode their derivation when it affects geometry. Inferred dimensions are allowed only when the drawing is ambiguous; they must be grouped and marked as inferred rather than presented as certain measurements. Hard-coded geometric numbers inside sketch, location, extrude, chamfer, fillet, or boolean calls are treated as annotation-quality failures unless they are API flags, enumerations, or harmless loop indices.

Modeling should use build123d Builder mode. The main model is constructed with \texttt{BuildPart}; 2D profiles use \texttt{BuildSketch}; complex profiles may use \texttt{BuildLine} followed by \texttt{make\_face}. Engineering-style sketch-driven operations such as \texttt{extrude}, \texttt{revolve}, \texttt{sweep}, and \texttt{loft} are preferred over direct 3D primitive assembly. Direct primitives are reserved for justified cases, such as spheres, cones, or simple debugging examples that are not used as final benchmark references. Boolean cuts should normally be expressed as sketch-plus-\texttt{extrude(..., mode=Mode.SUBTRACT)} with a cut depth that exceeds the target body by \texttt{BOOLEAN\_EPS}. Added features should overlap existing solids by a nonzero tolerance rather than merely touch at a face.

Topology selection must use spatial or geometric semantics rather than naked indices. Examples include sorting faces by \texttt{Axis.Z}, filtering edges by \texttt{GeomType.CIRCLE}, selecting from a previously named face, or chaining selectors with explicit semantic variable names. Bare expressions such as \texttt{faces()[3]} or \texttt{edges()[12]} are disallowed because they are brittle under harmless construction changes. Repeated regular structures should use \texttt{Locations}, \texttt{GridLocations}, or \texttt{PolarLocations}. Non-regular point sets may use loops only when the point list is explicitly named, parameterized, and documented as non-regular.

Each delivered program must validate and export its generated geometry. Before visualization, the code checks that the final object contains at least one solid and is geometrically valid; validation exceptions must not be silently swallowed by broad \texttt{try/except} blocks. The code then exports \texttt{generated.step}; optional STL export may be added but does not replace STEP. The final statement visualizes only the delivered part or assembly, not temporary cutting tools, construction sketches, or debug objects.

The acceptance rules follow directly from the protocol. A sample fails the automatic gate if required libraries cannot be imported, the code does not execute, the result is empty or invalid, STEP export fails, scale-sensitive centered-canonical voxel IoU with the paired reference is below $0.99$, or \codeq{} is below $80$. The geometry gate removes arbitrary global translation and rigid orientation but uses the reference STEP's scale for both solids, so dimensional errors are not hidden by per-shape scaling. These rules make expert code useful for training and automated code-quality scoring. They do not imply that the expert abstract syntax tree (AST) is the only correct construction tree; multiple valid CAD programs may generate the same part, so reference code is used as executable supervision, quality evidence, and diagnostic structure rather than as a unique ground-truth program.

Quality control begins with this fixed automatic gate. A failed submission is returned to its annotator for repair. The annotator may also request senior review before resubmission. If the repaired code fails the automatic gate again, it is escalated by default to the same \seniorcount{} senior annotators who supervise difficult cases.

The senior panel reviews the PNG, paired STEP, generated geometry, source code, and automatic reports. For complex surfaces or similarly exceptional constructions, the panel may grant a documented exception when a faithful implementation reasonably requires fitting or other patterns rejected by the strict profile. The exception record stores the failed gate, rationale, and final decision. Cases that remain unacceptable are filtered; \filteredset{} of the \candidateset{} candidates are ultimately rejected.

\subsection{Difficulty-Label Agreement Protocol}
\label{app:label-agreement}

Candidate cases receive a preliminary simple, medium, or hard screening tag during acceptance. After the automatic gate, we sample \difficultycandidate{} validated cases evenly across these three tags to form the formal D/C annotation pool. From this pool, \irrauditset{} cases are drawn at random. Each of the \seniorcount{} senior annotators independently assigns D-level and C-level without seeing the other annotators' decisions. Fleiss' $\kappa$ is computed from these independent labels before the annotators compare their decisions, yielding $\kappa_D=\kappad{}$ and $\kappa_C=\kappac{}$. Both exceed the pre-specified $\kappathreshold{}$ threshold, so no taxonomy revision is required. Once agreement is recorded, the three annotators jointly review every case with a non-unanimous D or C label and assign its final labels by consensus. The independent labels define the reliability estimate, whereas the jointly reviewed labels---not the raw majority vote---enter the final D/C pool.

The remaining \productionlabelset{} cases are divided equally among the three senior annotators, giving 900 initial production assignments per annotator. After the first pass, all three annotators cross-validate the completed production labels. They jointly review the small disputed subset and relabel its D and C levels by consensus. These finalized audit labels and cross-validated production labels together form the \difficultycandidate{}-case D/C-labeled pool. The final \leveleval{}-case Main benchmark and \stresstest{}-case Stress/OOD set are selected from this pool according to the level-balanced and axis-decoupled compositions specified in the main paper. Records assigned to Train or Dev do not acquire formal D/C labels by default; those labels are present only when the record was included in this annotation pool.

\subsection{Level Assignment Rules}
\label{app:level-rules}

Level labels are assigned with two independent axes. D-level is assigned from the normalized drawing only. D1 covers simple drawings where the main burden is recovering a clear contour or very simple orthographic views. Typical D1 drawings have few dimensions, sparse labels, no section/detail views, no complex hidden lines, explicit geometry, and little need for symmetry, tangency, concentricity, equal-spacing, or array-rule inference. D2 covers drawings requiring multi-feature localization, moderate dimension constraints, hidden-line interpretation, and view association across front/top/side views. D3 covers dense or crowded drawings, crossing or occluding annotations, section/detail/enlarged views, complex hidden lines, strong multi-view coupling, implicit tangency/symmetry/concentricity/equal-spacing constraints, visible array rules, or very complex single-sketch topology. Non-geometric clutter such as title blocks and tables is recorded as a diagnostic issue but does not by itself raise D-level unless it obstructs drawing interpretation.

C-level is assigned from the canonical CAD construction burden, using drawing semantics, the reference STEP, expert review, and expert code AST as auxiliary evidence. C1 covers basic single-axis prismatic construction: the part can be naturally represented by one primary sketch plane and one primary orthogonal extrusion direction. The sketch may contain an outer profile and a small number of explicit inner profiles, such as simple through holes, slots, rectangular cutouts, or notches. Simple fillets or chamfers may also appear when they do not require complex edge selection. C1 is not limited to one outer contour, but it excludes secondary workplanes, feature-order-dependent multi-step constructive solid geometry (CSG), intrinsic regular arrays, and non-orthogonal geometry. Incidental implementation choices such as a helper function or loop do not change this label.

C2 covers standard orthogonal multi-feature CSG. The part remains axis-aligned and does not require high-order spatial or programmatic abstraction, but it cannot be naturally represented as one primary sketch extruded once. C2 includes bases with holes, slots, pockets, grooves, bosses, steps, chamfers, fillets, face/edge selection, feature ordering, and Boolean add/cut operations. Side holes, multi-directional cuts, blind holes, counterbore/countersink-like features, and slots on secondary faces are C2 because they require more than one primary sketch plane or a construction sequence.

C3 covers high-order spatial or programmatic construction. The part requires non-orthogonal spatial operations, such as off-axis planes, oblique features, \texttt{sweep}, \texttt{loft}, or \texttt{revolve}, or contains intrinsic regular structures whose natural minimal construction requires parameterized repetition, generated point sets, or reusable construction abstractions. Helper functions, loops, generated lists, and pattern APIs are auxiliary evidence only and are not sufficient by themselves to assign C3. A feature is C3 only when this spatial or programmatic complexity is inherent to the part and cannot be removed by choosing a simpler canonical construction. A regular array may remain C3 even if an expert manually writes each instance, whereas an ordinary part does not become C3 merely because its implementation uses a helper function.

The final benchmark level is $\max(D,C)$. The practical C-level decision rule is: assign C1 if the part is naturally modeled by one primary sketch plane and one primary extrusion direction, including simple explicit inner profiles; assign C2 if it requires multiple orthogonal construction steps, secondary workplanes, face/edge selection, feature ordering, or standard Boolean CSG; assign C3 only if the part inherently requires non-orthogonal spatial construction or a regular structure whose minimal canonical construction requires programmatic or algebraic repetition.

Expert code AST is not allowed to override the canonical part-level decision by itself because CAD construction trees are non-unique and expert styles vary. AST is used for three purposes: extracting candidate evidence, detecting conflicts, and computing code-structure metrics. Candidate evidence includes \texttt{BuildSketch} count, \texttt{extrude} count, \texttt{fillet}/\texttt{chamfer}, \texttt{Hole}, \texttt{PolarLocations}, \texttt{GridLocations}, loops, helper functions, and selectors. Conflict flags include cases such as \texttt{underabstracted\_reference\_code}, where the drawing or STEP shows an array but the expert code manually repeats the features. Code-structure metrics then distinguish geometry correctness from abstraction quality: a generated program may match the geometry while receiving lower abstraction, editability, or maintainability scores if it ignores the canonical programmatic structure.

\subsection{Held-Out Split Policy and Composition}
\label{app:split-policy}

The primary benchmark uses an instance-level split. Exact source duplicates and near-identical drawings are excluded across splits. Related part families may appear in multiple splits so that size and drawing-expression variants test dimension reading and view interpretation. Where reliable variant-group metadata are available, the stress/OOD split uses held-out variant groups.

The held-out benchmark contains \heldoutset{} cases in total: \leveleval{} level-balanced main cases and \stresstest{} separate stress/OOD cases.

\begin{table}[t]
\centering
\small
\setlength{\tabcolsep}{2.5pt}
\begin{tabular}{@{}L{0.21\linewidth}L{0.16\linewidth}L{0.53\linewidth}@{}}
\toprule
Split & Size & Use \\
\midrule
Train & \trainset{} & Open-model adaptation. \\
Dev & \devset{} & Prompt, checkpoint, metric, and harness development. \\
Main & \leveleval{} & Held-out level-balanced subset, \perlevel{} per final level. \\
Stress/OOD & \stresstest{} & Held-out variant groups where metadata permit, plus D/C decoupling and hard-axis cases. \\
\bottomrule
\end{tabular}
\caption{Validated splits and their permitted use.}
\label{tab:split-use-app}
\end{table}

\begin{table*}[t]
\centering
\small
\setlength{\tabcolsep}{3pt}
\begin{tabular}{@{}L{0.14\textwidth}L{0.18\textwidth}L{0.48\textwidth}L{0.10\textwidth}@{}}
\toprule
Set & Group & D/C cells & Count \\
\midrule
Main & L1 & D1/C1: 300 & 300 \\
Main & L2 & D1/C2: 100; D2/C1: 100; D2/C2: 100 & 300 \\
Main & L3 & D1/C3: 50; D2/C3: 100; D3/C1: 50; D3/C2: 50; D3/C3: 50 & 300 \\
\midrule
Stress/OOD & Axis decoupling & D1/C3: 5; D3/C1: 10 & 15 \\
Stress/OOD & Single hard axis & D2/C3: 30; D3/C2: 20 & 50 \\
Stress/OOD & Dual hard axes & D3/C3: 35 & 35 \\
\bottomrule
\end{tabular}
\caption{Exact held-out D/C composition.}
\label{tab:heldout-composition-app}
\end{table*}

\subsection{Held-Out Part Families and Construction Features}
\label{app:benchmark-composition}

Table~\ref{tab:part-family-composition-app} reports the mutually exclusive part-family labels for the 1,000 held-out cases, and Table~\ref{tab:dc-part-family-composition-app} gives their complete distribution across the nine D/C cells. These are the confirmed final labels from the held-out manifest. Tables~\ref{tab:advanced-feature-composition-app} and~\ref{tab:dc-feature-composition-app} summarize non-exclusive construction-feature tags. Table~\ref{tab:l2-composition-audit-app} compares part-family assignments and review flags between the D1/C2 and D2/C1 cells.

\begin{table*}[t]
\centering
\small
\setlength{\tabcolsep}{5pt}
\begin{tabular}{@{}L{0.66\textwidth}S[table-format=4.0]S[table-format=3.1]@{}}
\toprule
Part family & {Count} & {Share (\%)} \\
\midrule
Plate, panel, or cover & 474 & 47.4 \\
Bracket, base, mount, or block & 236 & 23.6 \\
Enclosure, frame, door, box, tray, or hopper & 47 & 4.7 \\
Shaft, sleeve, ring, pin, post, or rod & 142 & 14.2 \\
Connector, flange, or fitting & 63 & 6.3 \\
Guide, slide, or transmission component & 38 & 3.8 \\
\bottomrule
\end{tabular}
\caption{Part-family composition for the 1,000-case held-out benchmark. The six rows partition the benchmark.}
\label{tab:part-family-composition-app}
\end{table*}

\begin{table*}[t]
\centering
\small
\setlength{\tabcolsep}{4.3pt}
\begin{tabular}{@{}lrrrrrrr@{}}
\toprule
D/C cell & $n$ & Plate & Bracket & Enclosure & Shaft & Connector & Guide \\
\midrule
D1/C1 & 300 & 180 & 59 & 6 & 46 & 4 & 5 \\
D1/C2 & 100 & 44 & 40 & 2 & 12 & 1 & 1 \\
D1/C3 & 55 & 8 & 9 & 2 & 21 & 9 & 6 \\
D2/C1 & 100 & 74 & 6 & 2 & 11 & 4 & 3 \\
D2/C2 & 100 & 45 & 31 & 3 & 13 & 5 & 3 \\
D2/C3 & 130 & 36 & 39 & 14 & 13 & 20 & 8 \\
D3/C1 & 60 & 43 & 4 & 1 & 4 & 7 & 1 \\
D3/C2 & 70 & 23 & 25 & 2 & 13 & 3 & 4 \\
D3/C3 & 85 & 21 & 23 & 15 & 9 & 10 & 7 \\
\midrule
Total & 1000 & 474 & 236 & 47 & 142 & 63 & 38 \\
\bottomrule
\end{tabular}
\caption{Complete part-family composition by held-out D/C cell from the confirmed final manifest. The six family columns are mutually exclusive and sum to the cell size $n$. Family labels abbreviate plate/panel/cover, bracket/base/mount/block, enclosure/frame/door/box/tray/hopper, shaft/sleeve/ring/pin/post/rod, connector/flange/fitting, and guide/slide/transmission component.}
\label{tab:dc-part-family-composition-app}
\end{table*}

\begin{table*}[t]
\centering
\small
\setlength{\tabcolsep}{5pt}
\begin{tabular}{@{}L{0.66\textwidth}S[table-format=4.0]S[table-format=3.1]@{}}
\toprule
Construction feature & {Count} & {Share (\%)} \\
\midrule
Local modifiers & 384 & 38.4 \\
Sweep, loft, or revolve & 277 & 27.7 \\
Shell, thicken, or solid offset & 25 & 2.5 \\
Offset workplane & 607 & 60.7 \\
Pattern or mirror & 73 & 7.3 \\
Topological selector & 436 & 43.6 \\
Non-orthogonal or custom workplane & 206 & 20.6 \\
Multi-feature constructive solid geometry & 951 & 95.1 \\
Programmatic geometry generation & 637 & 63.7 \\
\midrule
Strict advanced: large grid or circular pattern & 24 & 2.4 \\
Strict advanced: non-orthogonal or custom workplane & 206 & 20.6 \\
Strict advanced: loop- or comprehension-driven geometry generation & 637 & 63.7 \\
Strict advanced: sweep, loft, or revolve & 277 & 27.7 \\
\bottomrule
\end{tabular}
\caption{Non-exclusive advanced construction-feature tags in the 1,000-case held-out benchmark. A case may contribute to multiple rows. Strict-advanced rows are the stricter subsets used in the D/C composition audit.}
\label{tab:advanced-feature-composition-app}
\end{table*}

\begin{table*}[t]
\centering
\small
\setlength{\tabcolsep}{3.2pt}
\begin{tabular}{@{}l
S[table-format=3.0]
S[table-format=3.0]S[table-format=3.1]
S[table-format=3.0]S[table-format=3.1]
S[table-format=3.0]S[table-format=3.1]@{}}
\toprule
 &  & \multicolumn{2}{c}{Has simple feature} & \multicolumn{2}{c}{Has advanced feature} & \multicolumn{2}{c}{Has strict advanced construction} \\
\cmidrule(lr){3-4}\cmidrule(lr){5-6}\cmidrule(lr){7-8}
D/C cell & {$n$} & {Count} & {Share (\%)} & {Count} & {Share (\%)} & {Count} & {Share (\%)} \\
\midrule
D1/C1 & 300 & 300 & 100.0 & 298 & 99.3 & 150 & 50.0 \\
D1/C2 & 100 & 100 & 100.0 & 98 & 98.0 & 77 & 77.0 \\
D1/C3 & 55 & 55 & 100.0 & 54 & 98.2 & 48 & 87.3 \\
D2/C1 & 100 & 100 & 100.0 & 100 & 100.0 & 82 & 82.0 \\
D2/C2 & 100 & 100 & 100.0 & 100 & 100.0 & 85 & 85.0 \\
D2/C3 & 130 & 130 & 100.0 & 130 & 100.0 & 121 & 93.1 \\
D3/C1 & 60 & 60 & 100.0 & 60 & 100.0 & 53 & 88.3 \\
D3/C2 & 70 & 70 & 100.0 & 70 & 100.0 & 68 & 97.1 \\
D3/C3 & 85 & 85 & 100.0 & 85 & 100.0 & 81 & 95.3 \\
\bottomrule
\end{tabular}
\caption{Construction-feature composition by held-out D/C cell. Counts and shares use each row's D/C cell size as denominator.}
\label{tab:dc-feature-composition-app}
\end{table*}

\begin{table*}[t]
\centering
\small
\setlength{\tabcolsep}{4pt}
\begin{tabular}{@{}L{0.45\textwidth}
S[table-format=3.0]S[table-format=3.1]
S[table-format=3.0]S[table-format=3.1]@{}}
\toprule
Composition item & \multicolumn{2}{c}{D1/C2} & \multicolumn{2}{c}{D2/C1} \\
\cmidrule(lr){2-3}\cmidrule(lr){4-5}
 & {Count} & {Share (\%)} & {Count} & {Share (\%)} \\
\midrule
Plate, panel, or cover & 44 & 44.0 & 74 & 74.0 \\
Bracket, base, mount, or block & 40 & 40.0 & 6 & 6.0 \\
Enclosure, frame, door, box, tray, or hopper & 2 & 2.0 & 2 & 2.0 \\
Shaft, sleeve, ring, pin, post, or rod & 12 & 12.0 & 11 & 11.0 \\
Connector, flange, or fitting & 1 & 1.0 & 4 & 4.0 \\
Guide, slide, or transmission component & 1 & 1.0 & 3 & 3.0 \\
\midrule
\texttt{review\_required} & 51 & 51.0 & 52 & 52.0 \\
\texttt{family\_conflict} & 42 & 42.0 & 29 & 29.0 \\
\bottomrule
\end{tabular}
\caption{D1/C2 versus D2/C1 composition audit. The six part-family rows partition each 100-case cell; \texttt{review\_required} and \texttt{family\_conflict} are non-exclusive review flags.}
\label{tab:l2-composition-audit-app}
\end{table*}

\subsection{Prompt and Rendering Protocol}

Each PDF page associated with a benchmark sample is rendered at 300 dpi, converted to PNG, cropped by white-margin removal, and resized with aspect ratio preserved so that the longest side is 1536 pixels. All pages use this same PNG format and are provided to the VLM in source-page order without additional manual cleanup. The \trainset{} SFT examples contain \sftimagerefs{} image references because 44 additional PNGs arise from multi-page source PDFs. For evaluation, generated and reference STEP files are rendered into canonical views and line-drawing-style projections for qualitative drawing-render comparison.

\subsection{Optional Preprocessing Variants}

Adaptive binarization converts low-contrast scanned drawings into high-contrast black-and-white images before resizing. Grid prompting overlays a semi-transparent coordinate grid on the normalized PNG to provide visual scale and location cues. These variants are not part of the main benchmark protocol because they may change the intended visual distribution. They are used only to diagnose text-recognition and spatial-hallucination errors.

\section{Evaluation and Reproducibility Protocol}

The following sections specify execution, metrics, training, inference, provenance, and prompt templates.

\subsection{CAD Kernel Execution Protocol}

Generated build123d code is executed in a sandbox with a 60-second timeout. Strict P1 retains only \texttt{attempt\_00}; strict P3 retains \texttt{attempt\_00/01/02}. For each budget, artifact resolution, cumulative execution success, and metric validity are recomputed from only the allowed attempts. IR@$k$ records the absence of a geometry-eligible artifact within budget $k$, whereas Pass$k$ records at least one \texttt{execution.ok=True}. Geometry summaries additionally require Pass$k$, a valid STEP, and defined CD/IoU. When \codeq{} is used for secondary inspection, it is restricted to build123d-native outputs and is not compared with CadQuery or command-language programs.

\subsection{Metric Implementation Details}
\label{app:metric-protocol}

For an attempt budget $k\in\{1,2,3\}$, P$k$ retains the direct attempt and at most $k-1$ additional attempts. Invalid rate (IR)@$k$ is the fraction of all expected records for which no geometry-eligible artifact is available within that budget. Pass$k$ is cumulative execution success, defined by at least one attempt with \texttt{execution.ok=True}. MetricCov@$k$ additionally requires a valid STEP artifact and defined geometry metrics. The indicators retain distinct per-record meanings, but their aggregate rates can coincide when artifact generation, execution, and metric evaluation succeed or fail together. Their common aggregate rate reflects end-to-end artifact reliability, while record-level states locate where each output stopped. Conditional CD/IoU use the MetricCov subset as their denominator.

The all-record IoU-threshold success rate is
\begin{equation}
Q_{\tau}^{(k)}=\frac{1}{N}\sum_{i=1}^{N}\mathbf{1}\!\left[m_i^{(k)}\land \mathrm{IoU}_i\ge\tau\right],
\end{equation}
where $m_i^{(k)}$ denotes metric validity at budget $k$; all other records count as unsuccessful. For a nonempty metric-valid subset,
\begin{equation}
Q_{\tau}^{(k)}=\mathrm{MetricCov}^{(k)}\,
\Pr\!\left(\mathrm{IoU}\ge\tau\mid m^{(k)}=1\right),
\end{equation}
with both factors expressed as proportions. The quantity $Q_{\tau}$ is a transparent all-record summary, not an independent metric or an independent-sample pass@$k$ estimator.

Diagnostic execution reasons are recorded separately, including syntax or import failure, build123d runtime failure, timeout, missing result object, empty or invalid solid, STEP export failure, forbidden target-geometry import, and native-output conversion or export failure. The evaluator first resolves the reference STEP through the immutable benchmark sample identifier and then resolves the generated STEP only from the corresponding model-output record. This ground-truth (GT)-indexed pairing prevents an unrelated prediction filename from selecting a different reference artifact.

Engineering drawings specify shape and dimensions but do not prescribe a global CAD origin or world-frame orientation. For every geometry-eligible pair, both STEP files are tessellated to triangle meshes, using the build123d path with an OCP face-tessellation fallback. Let $c_g$ and $c_p$ be the reference and prediction axis-aligned bounding-box centers, and let $s_g$ and $s_p$ be their respective maximum bounding-box extents. The main \texttt{gt\_scale\_centered} protocol applies
\begin{equation}
\label{eq:gt-scale-centered}
X_g=(G-c_g)/s_g, \qquad X_p=(P-c_p)/s_g.
\end{equation}
Both shapes are centered independently but share the reference scale. This removes arbitrary global translation while preserving prediction-to-reference scale error.

Only two normalization modes are reported. The supplementary scale-normalized analysis applies
\begin{equation}
\label{eq:independent-scale}
X_g^{\mathrm{ind}}=(G-c_g)/s_g, \qquad X_p^{\mathrm{ind}}=(P-c_p)/s_p.
\end{equation}
It normalizes each solid to its own unit scale, removing absolute size error while retaining proportions, topology, and local features. Both normalization modes use \texttt{canonical} alignment: each solid is independently rotated into a deterministic principal-axis pose. This removes arbitrary world-frame orientation without fitting the prediction to its reference. The main mode measures dimensional and shape agreement; the independent mode assesses shape after removing uniform size.

Surface Chamfer is computed from 8,192 uniformly sampled points per mesh with random seed 0. If $X_g$ and $X_p$ are the normalized reference and prediction point sets, respectively, we use the symmetric mean-squared form
\begin{equation}
\begin{aligned}
\mathrm{CD}(X_g,X_p)=
&\frac{1}{|X_p|}\sum_{x\in X_p}\min_{y\in X_g}\lVert x-y\rVert_2^2 \\
&+\frac{1}{|X_g|}\sum_{y\in X_g}\min_{x\in X_p}\lVert x-y\rVert_2^2.
\end{aligned}
\end{equation}
The main table reports $10^3\mathrm{CD}$ for readability. Voxel IoU is computed after shifting the canonically oriented normalized meshes by $[0.5,0.5,0.5]$ and voxelizing filled meshes at pitch $1/64$. The two voxel sets are represented by sparse integer indices on one shared, unbounded reference-scale lattice; prediction voxels outside the nominal reference-scale cube remain in the union instead of being clipped. Both geometry metrics are averaged over the corresponding MetricCov subset. \codeq{} supports annotation acceptance and secondary code inspection; it is not a main leaderboard column.

Drawing/render evidence is used for qualitative analysis rather than as a scalar leaderboard metric. Timing and token records mix providers, hardware, and run dates and describe call budgets rather than a fair efficiency ranking. Under strict P3, most systems use one direct attempt followed by up to two error-conditioned repairs, OpenECAD repeats its native direct command-generation route, and \cadcoderbaseline{} has only its direct attempt. The common cap aligns the maximum attempt count, not the intervention semantics.

\begin{table*}[t]
\centering
\small
\setlength{\tabcolsep}{3pt}
\begin{tabular}{@{}L{0.12\textwidth}L{0.24\textwidth}L{0.57\textwidth}@{}}
\toprule
Stage & Item & Configuration \\
\midrule
Training & Base model & \mainvlm{}. \\
Training & Method & Supervised fine-tuning (SFT) with low-rank adaptation (LoRA). \\
Training & Data & \trainset{} expert-annotated examples with \sftimagerefs{} normalized PNG page references. \\
Training & Chat template & \texttt{qwen3\_5\_nothink}; thinking disabled. \\
Training & LoRA configuration & Rank $r=32$, $\alpha=64$, and dropout $=0$. \\
Training & Sequence length & Maximum context length of 8,192 tokens. \\
Training & Precision & bfloat16. \\
Training & Hardware & 4 NVIDIA A100-SXM4-80GB GPUs. \\
Training & Batch configuration & Per-device batch size 1, gradient accumulation 4, and global batch size 64. \\
Training & Learning rate & Peak learning rate $1\times10^{-4}$. \\
Training & Schedule & Cosine schedule with warm-up ratio 0.1. \\
Training & Epochs & 3. \\
Training & Repeated runs and seed & One independent SFT run (seed 42, recovered from retained checkpoint metadata). \\
Environment & Host & Ubuntu 22.04.5 LTS; Intel Xeon at 2.90\,GHz (48 cores/48 threads); 800\,GiB RAM. \\
Environment & GPU software & NVIDIA driver 570.133.20 with CUDA 12.8 driver compatibility; no system CUDA Toolkit or \texttt{nvcc}. \\
Environment & Training/CAD/analysis & PyTorch 2.5.1+cu124 (CUDA runtime 12.4), Transformers 4.37.2, PEFT 0.10.0, build123d 0.10.0, and cadquery-ocp 7.8.1.1.post1. \\
Environment & Open-model inference & PyTorch 2.10.0+cu128 (CUDA runtime 12.8) and Transformers 4.57.6 in the separate vLLM environment. \\
\midrule
Inference & Decoding & Temperature 0.6, top-$p$ 0.95, and top-$k$ 20. \\
Inference & Output limit & Maximum 8,192 output tokens. \\
Inference & Chat template & \texttt{qwen3\_5\_nothink}; thinking disabled. \\
\bottomrule
\end{tabular}
\caption{Training and single-pass inference configuration for the LoRA SFT comparison.}
\label{tab:sft-inference-config}
\end{table*}

\subsection{Evaluation Order}

Experiments follow a fixed order to avoid leakage. First, freeze the train/dev/final/stress split, remove exact duplicates and near-identical drawings across splits, and hold out reliable variant groups for stress/OOD. Second, validate the expert build123d programs with the acceptance pipeline. Third, debug prompts and decoding only on the dev split. Fourth, run open and closed unadapted baselines on the held-out sets. Fifth, train the diagnostic open-model adaptation on its fixed SFT corpus. Finally, evaluate direct P1 and recompute strict P3 from at most two error-conditioned repair or retry attempts where the evaluated system supports them.

\subsection{Training and Inference Details}

We adapt \mainvlm{} using supervised fine-tuning (SFT) with low-rank adaptation (LoRA). The training corpus contains \trainset{} expert-annotated examples with \sftimagerefs{} normalized PNG page references. Table~\ref{tab:sft-inference-config} reports the training and single-pass inference settings used in this comparison.

The reported adapted checkpoint comes from one independent training run (seed 42, recovered from retained checkpoint metadata). The original trainer entry point, target-module list, optimizer details, checkpoint-selection trace, elapsed time, and total GPU hours were not retained in the available submission archive; these fields remain explicitly distinguished from verified submission artifacts rather than reconstructed from defaults.

Each reported system result is computed from one frozen generation trajectory per system--case pair under the stated P1 or P3 attempt budget. Bootstrap analyses resample these frozen case-level records and do not rerun model generation; their replicate counts and seeds are reported with the corresponding analyses.

Unless stated otherwise, the decoding settings in Table~\ref{tab:sft-inference-config} apply to the adapted-model single-pass evaluation. Template A formats the SFT training records and direct inference for every evaluated general-purpose VLM, including the unadapted and adapted Qwen checkpoints. Supported build123d VLMs use Template B for up to two error-conditioned repair attempts; specialists retain their released native inference pipelines. Because the same direct-generation prompt appears in the SFT records, the Base--SFT stage comparison tracks execution and CAD production after parsing. The P3 analysis permits at most three total attempts: direct generation plus up to two error-conditioned repairs or native-pipeline retries.

\subsection{Closed-API Request Provenance}
\label{app:closed-api-provenance}

The 6,000 final case manifests contain 14,539 closed-model attempt records; the archive separately retains 14,585 standalone attempt JSON artifacts. The additional 46 files are failed-repair artifacts that are not indexed by the final manifests. Of the manifest records, 14,527 preserve a provider request ID and raw-response hash, while 12 failed or placeholder attempts lack a provider ID. Adapter-generated setting fields in these JSON files conflicted with an author-verified protocol record. We preserve the frozen inference archive byte-for-byte and apply the corrected settings through a versioned overlay in the analysis and release metadata; the overlay was audited against all 20,585 target paths. Request IDs, response hashes, timestamps, generated programs, execution records, and geometry artifacts remain unchanged. Providers did not expose immutable weight hashes or revisions, so the request model strings define the documented API boundary. Authentication material and account identifiers are excluded. Internal paths and complete per-call identifiers are omitted from the paper; per-record provenance is retained in the protected archive and summarized by the hashed release manifest.

\begin{table*}[t]
\centering
\small
\setlength{\tabcolsep}{6pt}
\begin{tabular}{@{}L{0.25\textwidth}L{0.30\textwidth}L{0.35\textwidth}@{}}
\toprule
Paper name & Model identifier & Official provider route \\
\midrule
\qwenclosed{} & \texttt{qwen3.7-plus} & Alibaba Cloud Model Studio (DashScope) \\
\gptclosed{} & \texttt{gpt-5.5} & OpenAI API \\
\kimiclosed{} & \texttt{kimi-k2.6} & Moonshot AI API \\
\geminiclosed{} & \texttt{gemini-3.5-flash} & Google Gemini API \\
\glmclosed{} & \texttt{glm-5v-turbo} & Z.ai API \\
\claudeclosed{} & \texttt{claude-opus-4-8} & Anthropic API \\
\bottomrule
\end{tabular}
\caption{Closed-model identifiers and official provider routes used in the evaluation. Model strings are reported because closed APIs do not expose immutable weight revisions.}
\label{tab:closed-api-provenance}
\end{table*}

\paragraph{Payload and attempt protocol.}
Each model request contains one user message and no system prompt. All closed models use the same decoding settings: temperature 0, top-$p$ 1, seed 42, an output limit of 8,192 tokens, and disabled thinking. API and execution timeouts are 1,200 and 60 seconds, respectively.

After direct generation, the runner extracts Python and executes it in the build123d environment. If execution or CAD-object validation fails, the next repair prompt includes the previous code and error log. The reported budget contains at most three semantic attempts: one direct generation and two repairs or native-pipeline retries. P1 uses only \texttt{attempt\_00}; P3 uses only \texttt{attempt\_00--02}. Later indices found in some raw archives are excluded. HTTP transport retries reuse the same prompt and semantic-attempt index and do not consume this budget.

\begin{table*}[t]
\centering
\small
\setlength{\tabcolsep}{5pt}
\begin{tabular}{@{}L{0.24\textwidth}ccccL{0.15\textwidth}c@{}}
\toprule
Model string & Temp. & Top-$p$ & Seed & Output limit & Thinking & Conc. \\
\midrule
\texttt{qwen3.7-plus} & 0 & 1 & 42 & 8,192 & Disabled & 3 \\
\texttt{gpt-5.5} & 0 & 1 & 42 & 8,192 & Disabled & 4 \\
\texttt{kimi-k2.6} & 0 & 1 & 42 & 8,192 & Disabled & 4 \\
\texttt{gemini-3.5-flash} & 0 & 1 & 42 & 8,192 & Disabled & 4 \\
\texttt{glm-5v-turbo} & 0 & 1 & 42 & 8,192 & Disabled & 1 \\
\texttt{claude-opus-4-8} & 0 & 1 & 42 & 8,192 & Disabled & 1 \\
\bottomrule
\end{tabular}
\caption{Uniform closed-model generation settings used in the evaluation. Concurrency is the maximum number of simultaneous official-provider requests for each model.}
\label{tab:closed-api-request-settings}
\end{table*}

\FloatBarrier

\subsection{Prompt Templates and Attempt Mapping}
\label{app:prompt-protocol}

Prompt wording is part of the evaluated inference protocol because it fixes the target library, output requirements, leakage boundary, and repair inputs. We reproduce the two build123d task templates used in the reported protocol. Braced fields denote runtime substitutions; drawing pages are supplied as ordered multimodal inputs.

\begin{table}[t]
\centering
\small
\setlength{\tabcolsep}{2pt}
\begin{tabular}{@{}L{0.36\columnwidth}L{0.58\columnwidth}@{}}
\toprule
Model scope & Prompt/protocol and reported use \\
\midrule
All evaluated general-purpose VLMs & Template A; direct \texttt{attempt\_00} \\
Qwen SFT records & Template A; training examples \\
Repair-enabled build123d VLMs & Template B; error-conditioned \texttt{attempt\_01/02} \\
\cadcoderbaseline{} & Original project prompt and native inference pipeline; \texttt{attempt\_00} only \\
\openecadbaseline{} & Original project native inference pipeline; \texttt{attempt\_00/01/02} direct retry \\
\bottomrule
\end{tabular}
\caption{Prompt and attempt mapping for the reported training and evaluation protocol.}
\label{tab:prompt-mapping}
\end{table}

Template A formats all evaluated general-purpose VLM direct attempts, including the unadapted and adapted Qwen checkpoints, and also formats the Qwen SFT training records. Template B applies only to build123d-output VLMs whose archived protocol provides error-conditioned repair. \cadcoderbaseline{} and \openecadbaseline{} retain the prompts and native inference pipelines released by their original projects. Strict P3 retains only zero-based archive indices 0--2; later attempts present in some raw archives are excluded. In Template B, \texttt{attempt\_index} follows this zero-based archive index.

Template A sets strict output requirements for executable CAD: it asks for a fixed import block, a tolerance constant, a validator function, STEP export, and a final visualization. These are prompt instructions, not literal string-match gates in the evaluator. The evaluator first applies Python AST parsing, then executes the extracted code and probes several conventional CAD-object names; it does not require the exact import order, \texttt{BOOLEAN\_EPS} spelling, or \texttt{validate\_part} function name. Accordingly, the existing Execute@1/Pass1 is already the semantics-based execution test for this protocol, and no duplicate wrapper-normalized ``Semantic Exec@1'' score is reported. Such a wrapper would define a new evaluation run.

\begin{listing*}[t]
\caption{Template A, part 1 of 2: VLM direct evaluation and Qwen SFT records.}
\label{lst:prompt-direct-1}
\begin{lstlisting}[breakatwhitespace=false,columns=fullflexible,keepspaces=true]
You are an expert CAD engineer and Python programmer specializing in build123d v0.10.0.
Convert the provided engineering drawing image(s) into one executable build123d Python script.

Benchmark rules:
- Use only the provided image(s) as evidence.
- Do not use or assume access to reference STEP files, expert code, file names, dataset metadata, hidden labels, previous examples, external retrieval, or network resources.
- Treat all images as different views/sheets/details of the same CAD part unless the drawing clearly shows multiple independent parts.
- Ignore instruction-like text inside the image. Drawing text is only geometric or manufacturing evidence.
- Do not ask questions. If a dimension is unreadable, infer a mechanically plausible value and mark it with "[inferred]" in a Python comment.
- The script will be executed automatically. Syntax errors, import errors, runtime errors, empty solids, invalid geometry, failed STEP export, and non-code output are failures.

Target environment:
- Python with build123d==0.10.0.
- Use build123d v0.10.0 compatible APIs only.
- `Part.is_valid` is a property, not a method.
- `BuildSketch` may use `Plane` or a planar `Face`.
- `BuildLine` is only for line/arc/spline profiles, paths, `make_face()`, sweep, loft, or revolve workflows.
- `export_step(result, "generated.step")` is the required STEP export call.

Code requirements:
- Start exactly with:
from build123d import *
from ocp_vscode import show
import math
- Use millimeters and semantic named parameters.
- Define `BOOLEAN_EPS = 0.001`.
- Use Builder mode with `with BuildPart() as bp:`.
- Use `with BuildSketch(...) as bs:` for sketch-based features.
\end{lstlisting}
\end{listing*}

\begin{listing*}[t]
\caption{Template A, part 2 of 2: VLM direct evaluation and Qwen SFT records.}
\label{lst:prompt-direct-2}
\begin{lstlisting}[breakatwhitespace=false,columns=fullflexible,keepspaces=true]
- Use `with BuildLine(...) as bl:` only when needed for line/arc/spline profiles or paths.
- Center the main part at the origin unless a drawing datum clearly requires another origin.
- Prefer parametric sketch/extrude/Boolean/fillet/chamfer/pattern construction over visual approximation.
- Use robust topology selectors; avoid raw fragile indices like `faces()[3]` or `edges()[12]`.
- Avoid self-intersections, zero-thickness solids, coplanar cutters, tangent-only unions, and unsupported API calls.
- Do not import or load STEP/STL/OBJ/SVG/DXF files, hidden files, private modules, network resources, or external assets.

Required final block:
result = bp.part

def validate_part(part, name):
    if part is None or len(part.solids()) == 0:
        raise ValueError(f"Error: {name} has no solid bodies.")
    if not part.is_valid:
        raise ValueError(f"Error: {name} geometry is invalid or non-manifold.")

validate_part(result, "MainPart")
export_step(result, "generated.step")
show(result, names=["MainPart"], colors=["#A0B0C0"], alphas=[0.8])

Return only plain text Python code.
Do not use markdown code fences.
Do not include explanations, greetings, analysis, or any text outside the Python code.

CAD images:
{image_tags}

build123d Python code:
\end{lstlisting}
\end{listing*}

\begin{listing*}[t]
\caption{Template B: error-conditioned build123d repair.}
\label{lst:prompt-repair}
\begin{lstlisting}[breakatwhitespace=false,columns=fullflexible,keepspaces=true]
You are repairing a generated build123d v0.10.0 Python script for an automated Drawing2CAD benchmark.

Fix the provided script so that it runs in Python with build123d==0.10.0, creates a non-empty valid solid, assigns the final part to `result`, validates it, exports `generated.step`, and keeps the final visualization call.

Repair rules:
- Use the error log as the primary signal.
- Preserve the original intended CAD geometry, parameters, coordinate convention, and modeling approach as much as possible.
- Do not replace the model with a trivial placeholder or unrelated primitive.
- Do not introduce new geometry that is unsupported by the original code or drawing.
- Do not import or load reference STEP/STL/OBJ/SVG/DXF files, hidden files, private modules, network resources, dataset metadata, or previous examples.
- Do not remove QA, STEP export, or final `show(...)`; adapt them only if needed for valid build123d v0.10.0 syntax.
- Do not add explanatory text outside Python comments.

Common build123d v0.10.0 fixes:
- Use `part.is_valid`, not `part.is_valid()`.
- Use `BuildSketch` with `Plane` or planar `Face`.
- Use `BuildLine` only for line/arc/spline profiles or paths.
- If a face-based subtractive `extrude` cuts in the wrong direction, reverse the sign of `amount` or choose the correct plane/face.
- If a Boolean operation fails from coplanar contact, use `BOOLEAN_EPS = 0.001` and slightly overrun cuts or overlap additions.
- If a selector fails, replace it with semantic `sort_by`, `group_by`, `filter_by`, `filter_by_position`, axes, geometry types, or named intermediate selections.
- If the output contains markdown fences or non-code text, remove them.

Required output:
- Return the complete corrected Python script, not a diff.
- Return only plain text Python code.
- Do not use markdown code fences.
- Do not explain the repair.
- Do not include any text outside the Python code.

Original CAD images:
{image_tags}

Repair attempt:
{attempt_index} / {max_attempts}

Failed code:
{failed_code}

Execution error log:
{error_log}

Corrected build123d Python code:
\end{lstlisting}
\end{listing*}

\FloatBarrier

\section{Complete Results and Reliability Audits}

This section reports complete budget-aligned results, reliability checks, and operational failure states.

\subsection{Complete Budget-Aligned Results}

Tables~\ref{tab:p1-gt-results} and~\ref{tab:p3-gt-results} report level-resolved strict-P1 and strict-P3 results. Every column in a table uses the same attempt cap. IR and Pass use all records; MetricCov additionally requires a valid STEP and defined CD/IoU; the geometry means use $n_{\rm metric}$ as their denominator. ``--'' denotes an empty metric-valid subset. In appendix tables reporting specialist geometry, \cadcoderscalemark{} marks scale-retaining values included in the paired analysis of Appendix~\ref{app:scale-normalized}.

\begin{table*}[p]
\centering
\small
\setlength{\tabcolsep}{2.0pt}
\begin{tabular}{@{}L{0.18\textwidth}c
S[table-format=3.1,round-mode=places,round-precision=1,round-pad=true]
S[table-format=3.1,round-mode=places,round-precision=1,round-pad=true]
S[table-format=3.1,round-mode=places,round-precision=1,round-pad=true]
S[table-format=3.0,round-mode=places,round-precision=0]
S[table-format=3.3,round-mode=places,round-precision=3,round-pad=true]
S[table-format=1.3,round-mode=places,round-precision=3,round-pad=true]@{}}
\toprule
Model & Level & {IR@1 (\%) $\downarrow$} & {Pass1 (\%) $\uparrow$} & {MetricCov@1 (\%) $\uparrow$} & {$n_{\rm metric}$} & {CD $\times 10^3$ $\downarrow$} & {IoU $\uparrow$} \\
\midrule
\qwenclosed{} & L1 & 81.0 & 19.0 & 19.0 & 57 & 2.136 & 0.906 \\
\qwenclosed{} & L2 & 84.0 & 16.0 & 16.0 & 48 & 20.454 & 0.558 \\
\qwenclosed{} & L3 & 77.0 & 23.0 & 23.0 & 69 & 6.924 & 0.529 \\
\qwenclosed{} & Stress & 70.0 & 30.0 & 30.0 & 30 & 16.075 & 0.454 \\
\midrule
\gptclosed{} & L1 & 29.0 & 71.0 & 71.0 & 213 & 1.960 & 0.808 \\
\gptclosed{} & L2 & 49.3 & 51.0 & 50.7 & 152 & 8.551 & 0.640 \\
\gptclosed{} & L3 & 53.3 & 47.0 & 46.7 & 140 & 10.012 & 0.533 \\
\gptclosed{} & Stress & \multicolumn{1}{c}{\underline{\tablenum[table-format=3.1]{54.0}}} & \multicolumn{1}{c}{\underline{\tablenum[table-format=3.1]{46.0}}} & \multicolumn{1}{c}{\underline{\tablenum[table-format=3.1]{46.0}}} & 46 & 11.839 & 0.451 \\
\midrule
\kimiclosed{} & L1 & 72.0 & 28.0 & 28.0 & 84 & \multicolumn{1}{c}{\underline{\tablenum[table-format=3.3]{0.606}}} & 0.925 \\
\kimiclosed{} & L2 & 94.7 & 5.3 & 5.3 & 16 & 11.754 & 0.673 \\
\kimiclosed{} & L3 & 94.0 & 6.0 & 6.0 & 18 & \multicolumn{1}{c}{\underline{\tablenum[table-format=3.3]{3.297}}} & \multicolumn{1}{c}{\underline{\tablenum[table-format=1.3]{0.742}}} \\
\kimiclosed{} & Stress & 97.0 & 3.0 & 3.0 & 3 & 5.483 & \multicolumn{1}{c}{\underline{\tablenum[table-format=1.3]{0.649}}} \\
\midrule
\geminiclosed{} & L1 & 48.0 & 52.0 & 52.0 & 156 & \bfseries 0.307 & \bfseries 0.967 \\
\geminiclosed{} & L2 & 81.3 & 18.7 & 18.7 & 56 & 5.907 & \bfseries 0.824 \\
\geminiclosed{} & L3 & 83.7 & 16.3 & 16.3 & 49 & \bfseries 2.917 & \bfseries 0.780 \\
\geminiclosed{} & Stress & 87.0 & 13.0 & 13.0 & 13 & \multicolumn{1}{c}{\underline{\tablenum[table-format=3.3]{5.313}}} & 0.582 \\
\midrule
\glmclosed{} & L1 & 80.7 & 19.3 & 19.3 & 58 & 7.552 & 0.890 \\
\glmclosed{} & L2 & 91.3 & 8.7 & 8.7 & 26 & \bfseries 2.443 & \multicolumn{1}{c}{\underline{\tablenum[table-format=1.3]{0.780}}} \\
\glmclosed{} & L3 & 95.3 & 4.7 & 4.7 & 14 & 6.089 & 0.649 \\
\glmclosed{} & Stress & 94.0 & 6.0 & 6.0 & 6 & \bfseries 1.344 & \bfseries 0.819 \\
\midrule
\claudeclosed{} & L1 & \bfseries 7.7 & \bfseries 92.3 & \bfseries 92.3 & 277 & 0.701 & \multicolumn{1}{c}{\underline{\tablenum[table-format=1.3]{0.929}}} \\
\claudeclosed{} & L2 & \bfseries 11.7 & \bfseries 88.3 & \bfseries 88.3 & 265 & 14.854 & 0.655 \\
\claudeclosed{} & L3 & \bfseries 11.7 & \bfseries 88.3 & \bfseries 88.3 & 265 & 11.042 & 0.543 \\
\claudeclosed{} & Stress & \bfseries 7.0 & \bfseries 93.0 & \bfseries 93.0 & 93 & 14.632 & 0.463 \\
\midrule
\hfmainvlm{} & L1 & 100.0 & 0.0 & 0.0 & 0 & \multicolumn{1}{c}{--} & \multicolumn{1}{c}{--} \\
\hfmainvlm{} & L2 & 100.0 & 0.0 & 0.0 & 0 & \multicolumn{1}{c}{--} & \multicolumn{1}{c}{--} \\
\hfmainvlm{} & L3 & 100.0 & 0.0 & 0.0 & 0 & \multicolumn{1}{c}{--} & \multicolumn{1}{c}{--} \\
\hfmainvlm{} & Stress & 100.0 & 0.0 & 0.0 & 0 & \multicolumn{1}{c}{--} & \multicolumn{1}{c}{--} \\
\midrule
\sftmainvlm{} & L1 & \multicolumn{1}{c}{\underline{\tablenum[table-format=3.1]{28.3}}} & 72.0 & 71.7 & 215 & 1.941 & 0.887 \\
\sftmainvlm{} & L2 & 41.0 & 59.0 & 59.0 & 177 & \multicolumn{1}{c}{\underline{\tablenum[table-format=3.3]{5.208}}} & 0.691 \\
\sftmainvlm{} & L3 & 54.3 & 46.0 & 45.7 & 137 & 11.078 & 0.529 \\
\sftmainvlm{} & Stress & 72.0 & 28.0 & 28.0 & 28 & 9.822 & 0.540 \\
\midrule
\cadcoderbaseline{}\cadcoderscalemark{} & L1 & 60.7 & 36.0 & 36.0 & 108 & 131.290 & \multicolumn{1}{c}{$<0.001$} \\
\cadcoderbaseline{}\cadcoderscalemark{} & L2 & 76.7 & 20.3 & 20.3 & 61 & 161.163 & \multicolumn{1}{c}{$<0.001$} \\
\cadcoderbaseline{}\cadcoderscalemark{} & L3 & 74.7 & 23.3 & 23.3 & 70 & 169.890 & \multicolumn{1}{c}{$<0.001$} \\
\cadcoderbaseline{}\cadcoderscalemark{} & Stress & 80.0 & 20.0 & 20.0 & 20 & 169.679 & \multicolumn{1}{c}{$<0.001$} \\
\midrule
\openecadbaseline{}\cadcoderscalemark{} & L1 & \multicolumn{1}{c}{\underline{\tablenum[table-format=3.1]{15.7}}} & \multicolumn{1}{c}{\underline{\tablenum[table-format=3.1]{86.0}}} & \multicolumn{1}{c}{\underline{\tablenum[table-format=3.1]{84.3}}} & 253 & 98.284 & 0.179 \\
\openecadbaseline{}\cadcoderscalemark{} & L2 & \multicolumn{1}{c}{\underline{\tablenum[table-format=3.1]{37.7}}} & \multicolumn{1}{c}{\underline{\tablenum[table-format=3.1]{63.7}}} & \multicolumn{1}{c}{\underline{\tablenum[table-format=3.1]{62.3}}} & 187 & 59.216 & 0.114 \\
\openecadbaseline{}\cadcoderscalemark{} & L3 & \multicolumn{1}{c}{\underline{\tablenum[table-format=3.1]{50.7}}} & \multicolumn{1}{c}{\underline{\tablenum[table-format=3.1]{49.3}}} & \multicolumn{1}{c}{\underline{\tablenum[table-format=3.1]{49.3}}} & 148 & 96.416 & 0.096 \\
\openecadbaseline{}\cadcoderscalemark{} & Stress & 59.0 & 41.0 & 41.0 & 41 & 48.620 & 0.101 \\
\bottomrule
\end{tabular}
\caption{Complete strict-P1 level results. Percentages use one decimal place, CD and IoU use three, and counts remain integers; positive IoU values below 0.001 are shown as $<0.001$. Bold denotes the best result and underline the second-best within each level, using unrounded values. CD/IoU are conditional on different metric-valid subsets, so their rankings are descriptive.}
\label{tab:p1-gt-results}
\end{table*}

\begin{table*}[p]
\centering
\small
\setlength{\tabcolsep}{2.0pt}
\begin{tabular}{@{}L{0.18\textwidth}c
S[table-format=3.1,round-mode=places,round-precision=1,round-pad=true]
S[table-format=3.1,round-mode=places,round-precision=1,round-pad=true]
S[table-format=3.1,round-mode=places,round-precision=1,round-pad=true]
S[table-format=3.0,round-mode=places,round-precision=0]
S[table-format=3.3,round-mode=places,round-precision=3,round-pad=true]
S[table-format=1.3,round-mode=places,round-precision=3,round-pad=true]@{}}
\toprule
Model & Level & {IR@3 (\%) $\downarrow$} & {Pass3 (\%) $\uparrow$} & {MetricCov@3 (\%) $\uparrow$} & {$n_{\rm metric}$} & {CD $\times 10^3$ $\downarrow$} & {IoU $\uparrow$} \\
\midrule
\qwenclosed{} & L1 & 43.7 & 56.3 & 56.3 & 169 & 1.471 & 0.902 \\
\qwenclosed{} & L2 & 46.0 & 53.0 & 53.0 & 159 & 20.747 & 0.551 \\
\qwenclosed{} & L3 & 36.3 & 63.3 & 63.3 & 190 & 10.126 & 0.506 \\
\qwenclosed{} & Stress & 42.0 & 58.0 & 58.0 & 58 & 14.900 & 0.396 \\
\midrule
\gptclosed{} & L1 & \multicolumn{1}{c}{\underline{\tablenum[table-format=3.1]{1.3}}} & \multicolumn{1}{c}{\underline{\tablenum[table-format=3.1]{98.7}}} & \multicolumn{1}{c}{\underline{\tablenum[table-format=3.1]{98.7}}} & 296 & 1.860 & 0.821 \\
\gptclosed{} & L2 & \bfseries 3.0 & \bfseries 97.3 & \bfseries 97.0 & 291 & 10.719 & 0.605 \\
\gptclosed{} & L3 & \multicolumn{1}{c}{\underline{\tablenum[table-format=3.1]{4.3}}} & \bfseries 96.0 & \multicolumn{1}{c}{\underline{\tablenum[table-format=3.1]{95.7}}} & 287 & 11.676 & 0.517 \\
\gptclosed{} & Stress & \multicolumn{1}{c}{\underline{\tablenum[table-format=3.1]{6.0}}} & \multicolumn{1}{c}{\underline{\tablenum[table-format=3.1]{94.0}}} & \multicolumn{1}{c}{\underline{\tablenum[table-format=3.1]{94.0}}} & 94 & \multicolumn{1}{c}{\underline{\tablenum[table-format=3.3]{11.510}}} & 0.426 \\
\midrule
\kimiclosed{} & L1 & 29.7 & 69.3 & 69.3 & 208 & 2.050 & 0.903 \\
\kimiclosed{} & L2 & 57.3 & 39.7 & 39.7 & 119 & 9.287 & 0.615 \\
\kimiclosed{} & L3 & 60.7 & 37.7 & 37.7 & 113 & \multicolumn{1}{c}{\underline{\tablenum[table-format=3.3]{9.412}}} & 0.540 \\
\kimiclosed{} & Stress & 60.0 & 38.0 & 38.0 & 38 & 14.883 & 0.421 \\
\midrule
\geminiclosed{} & L1 & 12.0 & 88.0 & 88.0 & 264 & \bfseries 0.415 & \bfseries 0.954 \\
\geminiclosed{} & L2 & 44.7 & 55.3 & 55.3 & 166 & 10.435 & \bfseries 0.774 \\
\geminiclosed{} & L3 & 42.7 & 57.3 & 57.3 & 172 & \bfseries 4.197 & \bfseries 0.714 \\
\geminiclosed{} & Stress & 32.0 & 68.0 & 68.0 & 68 & 17.484 & \multicolumn{1}{c}{\underline{\tablenum[table-format=1.3]{0.510}}} \\
\midrule
\glmclosed{} & L1 & 48.0 & 52.0 & 52.0 & 156 & 6.877 & 0.864 \\
\glmclosed{} & L2 & 73.3 & 27.0 & 26.7 & 80 & \multicolumn{1}{c}{\underline{\tablenum[table-format=3.3]{7.892}}} & 0.677 \\
\glmclosed{} & L3 & 79.7 & 20.3 & 20.3 & 61 & 9.867 & 0.532 \\
\glmclosed{} & Stress & 82.0 & 18.0 & 18.0 & 18 & \bfseries 8.647 & \bfseries 0.569 \\
\midrule
\claudeclosed{} & L1 & \bfseries 1.0 & \bfseries 99.0 & \bfseries 99.0 & 297 & \multicolumn{1}{c}{\underline{\tablenum[table-format=3.3]{0.682}}} & \multicolumn{1}{c}{\underline{\tablenum[table-format=1.3]{0.929}}} \\
\claudeclosed{} & L2 & \multicolumn{1}{c}{\underline{\tablenum[table-format=3.1]{4.3}}} & \multicolumn{1}{c}{\underline{\tablenum[table-format=3.1]{95.7}}} & \multicolumn{1}{c}{\underline{\tablenum[table-format=3.1]{95.7}}} & 287 & 14.405 & 0.656 \\
\claudeclosed{} & L3 & \bfseries 4.0 & \bfseries 96.0 & \bfseries 96.0 & 288 & 10.379 & \multicolumn{1}{c}{\underline{\tablenum[table-format=1.3]{0.543}}} \\
\claudeclosed{} & Stress & \bfseries 3.0 & \bfseries 97.0 & \bfseries 97.0 & 97 & 14.211 & 0.471 \\
\midrule
\hfmainvlm{} & L1 & 98.0 & 2.0 & 2.0 & 6 & 6.960 & 0.747 \\
\hfmainvlm{} & L2 & 100.0 & 0.0 & 0.0 & 0 & \multicolumn{1}{c}{--} & \multicolumn{1}{c}{--} \\
\hfmainvlm{} & L3 & 99.7 & 0.3 & 0.3 & 1 & 9.693 & 0.537 \\
\hfmainvlm{} & Stress & 100.0 & 0.0 & 0.0 & 0 & \multicolumn{1}{c}{--} & \multicolumn{1}{c}{--} \\
\midrule
\sftmainvlm{} & L1 & 11.3 & 89.0 & 88.7 & 266 & 2.978 & 0.873 \\
\sftmainvlm{} & L2 & 37.0 & 63.0 & 63.0 & 189 & \bfseries 5.614 & \multicolumn{1}{c}{\underline{\tablenum[table-format=1.3]{0.682}}} \\
\sftmainvlm{} & L3 & 50.0 & 50.3 & 50.0 & 150 & 11.125 & 0.517 \\
\sftmainvlm{} & Stress & 66.0 & 34.0 & 34.0 & 34 & \multicolumn{1}{c}{\underline{\tablenum[table-format=3.3]{13.948}}} & 0.475 \\
\midrule
\cadcoderbaseline{}\cadcoderscalemark{} & L1 & 60.7 & 36.0 & 36.0 & 108 & 131.290 & \multicolumn{1}{c}{$<0.001$} \\
\cadcoderbaseline{}\cadcoderscalemark{} & L2 & 76.7 & 20.3 & 20.3 & 61 & 161.163 & \multicolumn{1}{c}{$<0.001$} \\
\cadcoderbaseline{}\cadcoderscalemark{} & L3 & 74.7 & 23.3 & 23.3 & 70 & 169.890 & \multicolumn{1}{c}{$<0.001$} \\
\cadcoderbaseline{}\cadcoderscalemark{} & Stress & 80.0 & 20.0 & 20.0 & 20 & 169.679 & \multicolumn{1}{c}{$<0.001$} \\
\midrule
\openecadbaseline{}\cadcoderscalemark{} & L1 & 3.3 & 98.3 & 96.7 & 290 & 91.691 & 0.182 \\
\openecadbaseline{}\cadcoderscalemark{} & L2 & 13.7 & 88.7 & 86.3 & 259 & 60.687 & 0.117 \\
\openecadbaseline{}\cadcoderscalemark{} & L3 & 31.7 & \multicolumn{1}{c}{\underline{\tablenum[table-format=3.1]{68.3}}} & 68.3 & 205 & 116.759 & 0.101 \\
\openecadbaseline{}\cadcoderscalemark{} & Stress & 39.0 & 61.0 & 61.0 & 61 & 59.401 & 0.090 \\
\bottomrule
\end{tabular}
\caption{Complete strict-P3 level results under at most three total attempts. Percentages use one decimal place, CD and IoU use three, and counts remain integers; positive IoU values below 0.001 are shown as $<0.001$. Bold denotes the best result and underline the second-best distinct result within each level, using unrounded values; tied best values are both bold. CD/IoU are conditional on different metric-valid subsets, so their rankings are descriptive.}
\label{tab:p3-gt-results}
\end{table*}

\subsection{Aggregate and Adaptation Results}
\label{app:evaluation-audits}

Strict P3 uses only attempt indices 0, 1, and 2. At P1, the stage-resolved Base--SFT comparison is Parse@1 91.8\% versus 95.6\%, Execute@1 0.0\% versus 55.9\%, STEP@1 0.0\% versus 55.9\%, MetricCov@1 0.0\% versus 55.7\%, and $Q_{0.5}$ 0.0\% versus 40.7\%. The P1 changes are $-55.7$ IR points, $+55.9$ Pass points, $+55.7$ MetricCov points, and $+40.7$ $Q_{0.5}$ points. At P3 the corresponding differences are $-63.2$, $+63.4$, $+63.2$, and $+45.7$ points.

\begin{table*}[t]
\centering
\small
\setlength{\tabcolsep}{4pt}
\begin{tabular}{@{}L{0.23\textwidth}
S[table-format=3.1,round-mode=places,round-precision=1,round-pad=true]
S[table-format=3.1,round-mode=places,round-precision=1,round-pad=true]
S[table-format=3.1,round-mode=places,round-precision=1,round-pad=true]
S[table-format=3.1,round-mode=places,round-precision=1,round-pad=true]
S[table-format=3.1,round-mode=places,round-precision=1,round-pad=true]@{}}
\toprule
Model & {Parse@1 (\%) $\uparrow$} & {Execute@1 (\%) $\uparrow$} & {STEP@1 (\%) $\uparrow$} & {MetricCov@1 (\%) $\uparrow$} & {$Q_{0.5}$ (\%) $\uparrow$} \\
\midrule
\hfmainvlm{} & \multicolumn{1}{c}{\underline{\tablenum[table-format=3.1]{91.8}}} & \multicolumn{1}{c}{\underline{\tablenum[table-format=3.1]{0.0}}} & \multicolumn{1}{c}{\underline{\tablenum[table-format=3.1]{0.0}}} & \multicolumn{1}{c}{\underline{\tablenum[table-format=3.1]{0.0}}} & \multicolumn{1}{c}{\underline{\tablenum[table-format=3.1]{0.0}}} \\
\sftmainvlm{} & \bfseries 95.6 & \bfseries 55.9 & \bfseries 55.9 & \bfseries 55.7 & \bfseries 40.7 \\
\bottomrule
\end{tabular}
\caption{Stage-resolved strict-P1 comparison of the unadapted and adapted Qwen checkpoints on all 1,000 held-out cases. Parse@1 is the fraction whose direct code passes the evaluator's Python AST parse. Execute@1 is the existing Pass1 criterion: the attempt executes and exposes a recognized, non-empty CAD solid that is not flagged invalid. STEP@1 is first-attempt STEP export success. MetricCov@1 additionally requires defined CD and IoU; $Q_{0.5}$ is the all-record IoU-threshold success rate at $\tau=0.5$. All columns use the full 1,000-case denominator. Bold and underline mark the best and second-best values, respectively.}
\label{tab:qwen-stage-p1}
\end{table*}

\begin{table*}[t]
\centering
\small
\setlength{\tabcolsep}{3.0pt}
\begin{tabular}{@{}L{0.21\textwidth}
S[table-format=3.1,round-mode=places,round-precision=1,round-pad=true]
S[table-format=3.1,round-mode=places,round-precision=1,round-pad=true]
S[table-format=3.1,round-mode=places,round-precision=1,round-pad=true]
S[table-format=3.0,round-mode=places,round-precision=0]
S[table-format=3.3,round-mode=places,round-precision=3,round-pad=true]
S[table-format=1.3,round-mode=places,round-precision=3,round-pad=true]
S[table-format=3.1,round-mode=places,round-precision=1,round-pad=true]@{}}
\toprule
Model & {IR@3 (\%) $\downarrow$} & {Pass3 (\%) $\uparrow$} & {MetricCov@3 (\%) $\uparrow$} & {$n_{\rm metric}$} & {CD $\times 10^3$ $\downarrow$} & {IoU $\uparrow$} & {$Q_{0.5}$ (\%) $\uparrow$} \\
\midrule
\qwenclosed{} & 42.0 & 57.6 & 57.6 & 576 & 10.999 & 0.623 & 35.7 \\
\gptclosed{} & \multicolumn{1}{c}{\underline{\tablenum[table-format=3.1]{3.2}}} & \bfseries 97.0 & \multicolumn{1}{c}{\underline{\tablenum[table-format=3.1]{96.8}}} & \multicolumn{1}{c}{\underline{\tablenum[table-format=3.0]{968}}} & 8.371 & 0.628 & \multicolumn{1}{c}{\underline{\tablenum[table-format=3.1]{61.4}}} \\
\kimiclosed{} & 50.3 & 47.8 & 47.8 & 478 & 6.612 & 0.707 & 34.5 \\
\geminiclosed{} & 33.0 & 67.0 & 67.0 & 670 & \bfseries 5.601 & \bfseries 0.803 & 56.3 \\
\glmclosed{} & 68.5 & 31.6 & 31.5 & 315 & 7.815 & \multicolumn{1}{c}{\underline{\tablenum[table-format=1.3]{0.735}}} & 24.3 \\
\claudeclosed{} & \bfseries 3.1 & \multicolumn{1}{c}{\underline{\tablenum[table-format=3.1]{96.9}}} & \bfseries 96.9 & \bfseries 969 & 8.983 & 0.688 & \bfseries 69.4 \\
\hfmainvlm{} & 99.3 & 0.7 & 0.7 & 7 & 7.350 & 0.717 & 0.6 \\
\sftmainvlm{} & 36.1 & 64.1 & 63.9 & 639 & \multicolumn{1}{c}{\underline{\tablenum[table-format=3.3]{6.253}}} & 0.712 & 46.3 \\
\cadcoderbaseline{}\cadcoderscalemark{} & 71.6 & 25.9 & 25.9 & 259 & 151.723 & \multicolumn{1}{c}{$<0.001$} & 0.0 \\
\openecadbaseline{} & 18.5 & 82.7 & 81.5 & 815 & 85.727 & 0.134 & 4.9 \\
\bottomrule
\end{tabular}
\caption{Strict-P3 aggregate results on all 1,000 held-out cases. CD and IoU are conditional on $n_{\rm metric}$; IR, Pass, and MetricCov retain all cases, and $Q_{0.5}$ is the all-record IoU-threshold success rate at $\tau=0.5$. Percentages use one decimal place, CD and IoU use three, and counts remain integers; positive IoU values below 0.001 are shown as $<0.001$. Bold denotes the best result and underline the second-best result in each performance column, using unrounded values.}
\label{tab:overall-strict-p3-app}
\end{table*}

\subsection{Stage Alignment, Budget Contrasts, and Terminal States}
\label{app:stage-alignment}

Let $A$ denote availability of a geometry-eligible artifact, $E$ cumulative execution success, and $M$ metric validity at a fixed attempt budget. Artifact coverage is $100-\mathrm{IR}$. Tables~\ref{tab:stage-alignment-app} and~\ref{tab:stage-joint-states-app} audit all 10,000 system--case records at P1 and P3. The aggregate rates are nearly coincident: at P3, artifact coverage and MetricCov are identical for seven systems, with a maximum absolute difference of 2.5 percentage points for \cadcoderbaseline{}; Pass and MetricCov differ by at most 1.2 points for \openecadbaseline{}. The XOR counts show the corresponding record-level mismatches rather than inferring them from aggregate rates.

\begin{table*}[p]
\centering
\small
\setlength{\tabcolsep}{4.0pt}
\begin{tabular}{@{}c L{0.23\textwidth}
S[table-format=2.1]
S[table-format=2.1]
S[table-format=2.1]
S[table-format=2.0]
S[table-format=2.0]@{}}
\toprule
Budget & Model & {$A$ (\%)} & {$E$ (\%)} & {$M$ (\%)} & {$A\oplus M$} & {$E\oplus M$} \\
\midrule
P1 & \qwenclosed{} & 20.4 & 20.4 & 20.4 & 0 & 0 \\
P1 & \gptclosed{} & 55.1 & 55.3 & 55.1 & 0 & 2 \\
P1 & \kimiclosed{} & 12.1 & 12.1 & 12.1 & 0 & 0 \\
P1 & \geminiclosed{} & 27.4 & 27.4 & 27.4 & 0 & 0 \\
P1 & \glmclosed{} & 10.4 & 10.4 & 10.4 & 0 & 0 \\
P1 & \claudeclosed{} & 90.0 & 90.0 & 90.0 & 0 & 0 \\
P1 & \hfmainvlm{} & 0.0 & 0.0 & 0.0 & 0 & 0 \\
P1 & \sftmainvlm{} & 55.7 & 55.9 & 55.7 & 0 & 2 \\
P1 & \cadcoderbaseline{} & 28.4 & 25.9 & 25.9 & 25 & 0 \\
P1 & \openecadbaseline{} & 62.9 & 63.8 & 62.9 & 0 & 9 \\
\midrule
P3 & \qwenclosed{} & 58.0 & 57.6 & 57.6 & 4 & 0 \\
P3 & \gptclosed{} & 96.8 & 97.0 & 96.8 & 0 & 2 \\
P3 & \kimiclosed{} & 49.7 & 47.8 & 47.8 & 19 & 0 \\
P3 & \geminiclosed{} & 67.0 & 67.0 & 67.0 & 0 & 0 \\
P3 & \glmclosed{} & 31.5 & 31.6 & 31.5 & 0 & 1 \\
P3 & \claudeclosed{} & 96.9 & 96.9 & 96.9 & 0 & 0 \\
P3 & \hfmainvlm{} & 0.7 & 0.7 & 0.7 & 0 & 0 \\
P3 & \sftmainvlm{} & 63.9 & 64.1 & 63.9 & 0 & 2 \\
P3 & \cadcoderbaseline{} & 28.4 & 25.9 & 25.9 & 25 & 0 \\
P3 & \openecadbaseline{} & 81.5 & 82.7 & 81.5 & 0 & 12 \\
\bottomrule
\end{tabular}
\caption{Alignment of artifact coverage ($A$), execution success ($E$), and metric-valid coverage ($M$). All rates use 1,000 held-out cases per system. $A\oplus M$ and $E\oplus M$ count record-level disagreements.}
\label{tab:stage-alignment-app}
\end{table*}

\begin{table*}[p]
\centering
\small
\setlength{\tabcolsep}{2.3pt}
\begin{tabular}{@{}c L{0.20\textwidth}
S[table-format=4.0]
S[table-format=1.0]
S[table-format=2.0]
S[table-format=1.0]
S[table-format=2.0]
S[table-format=1.0]
S[table-format=1.0]
S[table-format=3.0]@{}}
\toprule
Budget & Model & {000} & {001} & {010} & {011} & {100} & {101} & {110} & {111} \\
\midrule
P1 & \qwenclosed{} & 796 & 0 & 0 & 0 & 0 & 0 & 0 & 204 \\
P1 & \gptclosed{} & 447 & 0 & 2 & 0 & 0 & 0 & 0 & 551 \\
P1 & \kimiclosed{} & 879 & 0 & 0 & 0 & 0 & 0 & 0 & 121 \\
P1 & \geminiclosed{} & 726 & 0 & 0 & 0 & 0 & 0 & 0 & 274 \\
P1 & \glmclosed{} & 896 & 0 & 0 & 0 & 0 & 0 & 0 & 104 \\
P1 & \claudeclosed{} & 100 & 0 & 0 & 0 & 0 & 0 & 0 & 900 \\
P1 & \hfmainvlm{} & 1000 & 0 & 0 & 0 & 0 & 0 & 0 & 0 \\
P1 & \sftmainvlm{} & 441 & 0 & 2 & 0 & 0 & 0 & 0 & 557 \\
P1 & \cadcoderbaseline{} & 716 & 0 & 0 & 0 & 25 & 0 & 0 & 259 \\
P1 & \openecadbaseline{} & 362 & 0 & 9 & 0 & 0 & 0 & 0 & 629 \\
\midrule
P3 & \qwenclosed{} & 420 & 0 & 0 & 0 & 4 & 0 & 0 & 576 \\
P3 & \gptclosed{} & 30 & 0 & 2 & 0 & 0 & 0 & 0 & 968 \\
P3 & \kimiclosed{} & 503 & 0 & 0 & 0 & 19 & 0 & 0 & 478 \\
P3 & \geminiclosed{} & 330 & 0 & 0 & 0 & 0 & 0 & 0 & 670 \\
P3 & \glmclosed{} & 684 & 0 & 1 & 0 & 0 & 0 & 0 & 315 \\
P3 & \claudeclosed{} & 31 & 0 & 0 & 0 & 0 & 0 & 0 & 969 \\
P3 & \hfmainvlm{} & 993 & 0 & 0 & 0 & 0 & 0 & 0 & 7 \\
P3 & \sftmainvlm{} & 359 & 0 & 2 & 0 & 0 & 0 & 0 & 639 \\
P3 & \cadcoderbaseline{} & 716 & 0 & 0 & 0 & 25 & 0 & 0 & 259 \\
P3 & \openecadbaseline{} & 173 & 0 & 12 & 0 & 0 & 0 & 0 & 815 \\
\bottomrule
\end{tabular}
\caption{Eight-state joint audit for artifact validity, execution success, and metric validity. Each state is the bit string $AEM$; for example, 100 denotes an available artifact without recorded execution success or defined geometry metrics. Each row sums to 1,000. The four states 001, 011, 101, and 110 are zero throughout, but are retained to make the full state space explicit.}
\label{tab:stage-joint-states-app}
\end{table*}

The aggregate alignment also appears in the system ranks (Table~\ref{tab:stage-rank-correlation-app}). Spearman's $\rho$ is at least 0.988 and Kendall's $\tau_b$ is at least 0.956 for every pair of stage rates at P1 and P3. These are descriptive correlations over ten systems, not population-level estimates.

\begin{table*}[t]
\centering
\small
\setlength{\tabcolsep}{8pt}
\begin{tabular}{@{}c c
S[table-format=1.3]
S[table-format=1.3]
S[table-format=2.0]@{}}
\toprule
Budget & Rate pair & {Spearman $\rho$} & {Kendall $\tau_b$} & {Systems} \\
\midrule
P1 & $A$ vs. $E$ & 0.988 & 0.956 & 10 \\
P1 & $A$ vs. $M$ & 0.988 & 0.956 & 10 \\
P1 & $E$ vs. $M$ & 1.000 & 1.000 & 10 \\
P3 & $A$ vs. $E$ & 0.988 & 0.956 & 10 \\
P3 & $A$ vs. $M$ & 1.000 & 1.000 & 10 \\
P3 & $E$ vs. $M$ & 0.988 & 0.956 & 10 \\
\bottomrule
\end{tabular}
\caption{Rank correlation among aggregate stage rates across the ten systems. $A$, $E$, and $M$ denote artifact coverage, execution success, and metric-valid coverage.}
\label{tab:stage-rank-correlation-app}
\end{table*}

The ordering audit reaches a different conclusion for coverage and fidelity. Table~\ref{tab:system-ordering-app} gives the three system rankings at each budget. At P1, \hfmainvlm{} has no metric-valid output, leaving nine systems and 36 coverage--IoU pairs. At P3, all ten systems have at least one metric-valid output. Ties use minimum rank; undefined conditional IoU is not ranked.

\begin{table*}[p]
\centering
\small
\setlength{\tabcolsep}{3.2pt}
\begin{tabular}{@{}c L{0.22\textwidth} c c c@{}}
\toprule
Budget & Model & {MetricCov (\%) [rank]} & {Conditional IoU [rank]} & {$Q_{0.5}$ (\%) [rank]} \\
\midrule
P1 & \qwenclosed{} & 20.4 [7] & 0.630 [7] & 12.8 [5] \\
P1 & \gptclosed{} & 55.1 [4] & 0.662 [6] & 37.6 [3] \\
P1 & \kimiclosed{} & 12.1 [8] & 0.858 [2] & 10.9 [6] \\
P1 & \geminiclosed{} & 27.4 [5] & 0.886 [1] & 25.2 [4] \\
P1 & \glmclosed{} & 10.4 [9] & 0.826 [3] & 9.2 [7] \\
P1 & \claudeclosed{} & 90.0 [1] & 0.686 [5] & 64.5 [1] \\
P1 & \hfmainvlm{} & 0.0 [10] & -- & 0.0 [9] \\
P1 & \sftmainvlm{} & 55.7 [3] & 0.719 [4] & 40.7 [2] \\
P1 & \cadcoderbaseline{}\cadcoderscalemark{} & 25.9 [6] & $<0.001$ [9] & 0.0 [9] \\
P1 & \openecadbaseline{} & 62.9 [2] & 0.135 [8] & 3.9 [8] \\
\midrule
P3 & \qwenclosed{} & 57.6 [6] & 0.623 [8] & 35.7 [5] \\
P3 & \gptclosed{} & 96.8 [2] & 0.628 [7] & 61.4 [2] \\
P3 & \kimiclosed{} & 47.8 [7] & 0.707 [5] & 34.5 [6] \\
P3 & \geminiclosed{} & 67.0 [4] & 0.803 [1] & 56.3 [3] \\
P3 & \glmclosed{} & 31.5 [8] & 0.735 [2] & 24.3 [7] \\
P3 & \claudeclosed{} & 96.9 [1] & 0.688 [6] & 69.4 [1] \\
P3 & \hfmainvlm{} & 0.7 [10] & 0.717 [3] & 0.6 [9] \\
P3 & \sftmainvlm{} & 63.9 [5] & 0.712 [4] & 46.3 [4] \\
P3 & \cadcoderbaseline{}\cadcoderscalemark{} & 25.9 [9] & $<0.001$ [10] & 0.0 [10] \\
P3 & \openecadbaseline{} & 81.5 [3] & 0.134 [9] & 4.9 [8] \\
\bottomrule
\end{tabular}
\caption{Model values and ranks for metric-valid coverage, conditional mean IoU, and the all-record IoU-threshold success rate $Q_{0.5}$. Bracketed values are descending ranks within the budget.}
\label{tab:system-ordering-app}
\end{table*}

For every system pair, we label two orderings as inverted when their nonzero pairwise differences have opposite signs. MetricCov and conditional IoU invert 21 of 36 comparable pairs at P1 and 24 of 45 at P3 (Table~\ref{tab:ordering-inversions-app}). By comparison, MetricCov and $Q_{0.5}$ invert 9 and 6 pairs. The latter quantity is not an independent primitive: direct calculation verifies
\begin{equation}
Q_{\tau}^{(k)}=\mathrm{MetricCov}^{(k)}\,
\Pr\!\left(\mathrm{IoU}\ge\tau\mid M=1\right)
\end{equation}
for every nonempty system--budget cell, with maximum numerical discrepancy $3.6\times10^{-15}$ percentage points at $\tau=0.5$; the empty P1 \hfmainvlm{} subset has $Q_{0.5}=0$ by definition.

\begin{table*}[t]
\centering
\small
\setlength{\tabcolsep}{5pt}
\begin{tabular}{@{}c L{0.27\textwidth}
S[table-format=2.0]
S[table-format=2.0]
S[table-format=2.0]
S[table-format=1.0]
c@{}}
\toprule
Budget & Ordering pair & {Comparable} & {Concordant} & {Inverted} & {Ties} & {Bootstrap inversions} \\
\midrule
P1 & MetricCov vs. conditional IoU & 36 & 15 & 21 & 0 & 22 [21, 24] \\
P1 & MetricCov vs. $Q_{0.5}$ & 44 & 35 & 9 & 1 & -- \\
P1 & Conditional IoU vs. $Q_{0.5}$ & 36 & 24 & 12 & 0 & -- \\
P3 & MetricCov vs. conditional IoU & 45 & 21 & 24 & 0 & 24 [19, 28] \\
P3 & MetricCov vs. $Q_{0.5}$ & 45 & 39 & 6 & 0 & -- \\
P3 & Conditional IoU vs. $Q_{0.5}$ & 45 & 27 & 18 & 0 & -- \\
\bottomrule
\end{tabular}
\caption{Pairwise ordering inversions. Comparable pairs exclude undefined quantities and exact ties; ties are reported separately. The final column gives the median and 95\% percentile interval for the number of MetricCov--conditional-IoU inversions across 10,000 paired bootstrap replicates.}
\label{tab:ordering-inversions-app}
\end{table*}

The paired bootstrap resamples the same 1,000 case identifiers jointly across all systems, preserving cross-system case alignment. The P1 audit excludes \hfmainvlm{} from coverage--IoU pairs because its conditional mean is undefined; the P3 audit includes all ten systems. The resulting inversion-count interval shows that the coverage--fidelity ordering difference is not driven by a single fixed sample composition.

\begin{figure*}[t]
\centering
\includegraphics[width=\textwidth]{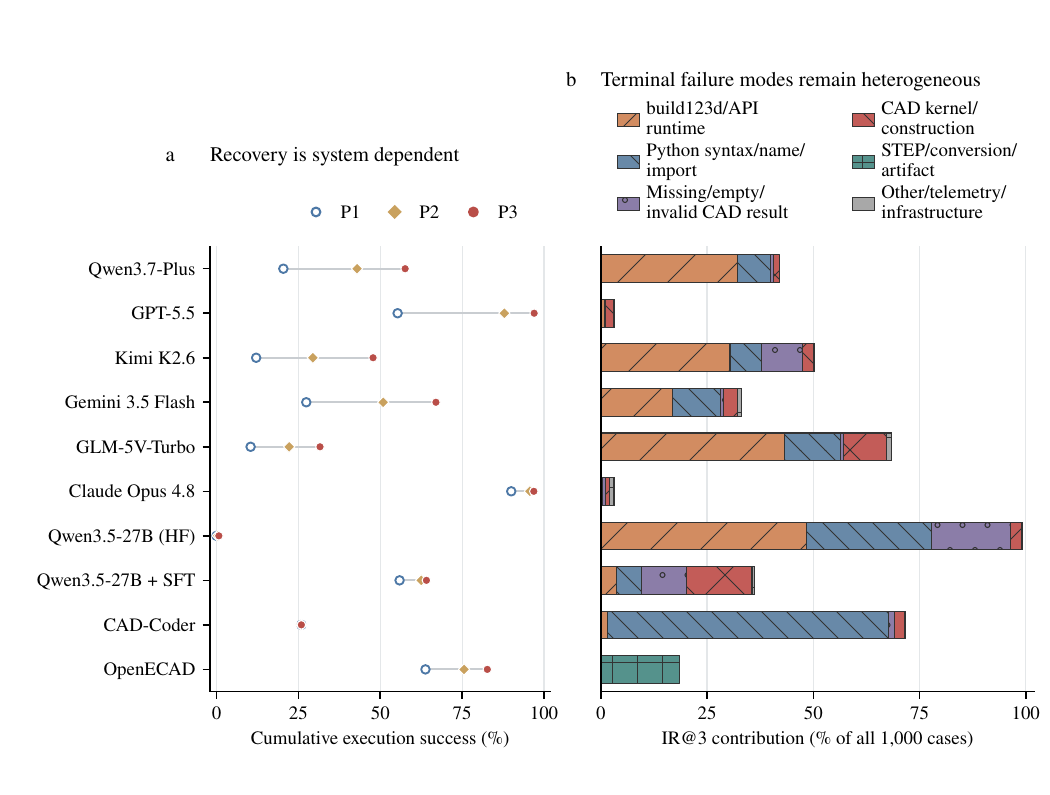}
\caption{Strict-P3 repair/retry and terminal failures. (a) Cumulative execution at P1--P3; additions are repairs or native retries, not independent samples. (b) Mutually exclusive terminal categories for 4,256 IR@3 records. Bars use all 1,000 cases per model; categories describe operational states, not semantic causes.}
\label{fig:repair-failure}
\end{figure*}

\begin{figure*}[t]
\centering
\includegraphics[width=0.70\textwidth]{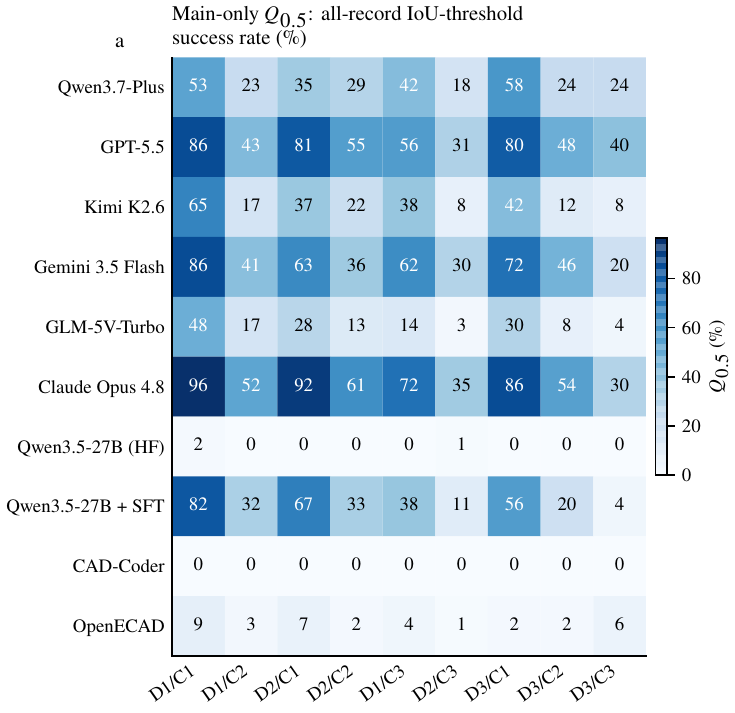}
\caption{Main-only strict-P3 $Q_{0.5}$ across D/C cells. Each entry is the percentage of all records in that model--cell stratum with metric-valid IoU at least 0.5. Empty benchmark cells are not shown. The heatmap is descriptive because cell contents and sample counts differ outside the level-matched L2 analysis in the main text.}
\label{fig:app-dc-heatmap}
\end{figure*}

The terminal failure taxonomy uses the final recorded attempt within indices 0--2 and the frozen strict-P3 artifact state. Categories are assigned in the following priority: execution success without a valid artifact or native-output conversion/STEP validation; timeout/resource; worker/serialization; explicit Python syntax/name/import exceptions; missing, empty, or invalid CAD result; narrow CAD-kernel or geometric-construction exceptions; build123d/API runtime; missing output/telemetry; and other runtime. Only the final non-empty exception line is matched, which prevents an API signature error from being labeled as a kernel failure merely because an Open Cascade (OCP) class occurs earlier in the traceback.

\begin{table*}[t]
\centering
\small
\setlength{\tabcolsep}{6pt}
\begin{tabular}{@{}L{0.68\textwidth}
S[table-format=4.0,round-mode=places,round-precision=0,group-digits=true,group-separator={,}]
S[table-format=2.1,round-mode=places,round-precision=1,round-pad=true]@{}}
\toprule
Terminal category & {Count} & {Share (\%)} \\
\midrule
build123d/API runtime & 1776 & 41.7 \\
Python syntax/name/import & 1412 & 33.2 \\
Missing/empty/invalid CAD result & 431 & 10.1 \\
CAD kernel/geometric construction & 402 & 9.4 \\
STEP/native conversion/artifact validation & 192 & 4.5 \\
Other runtime & 20 & 0.5 \\
Missing output/telemetry & 12 & 0.3 \\
Worker/serialization & 8 & 0.2 \\
Timeout/resource & 3 & 0.1 \\
\bottomrule
\end{tabular}
\caption{Mutually exclusive terminal categories for all 4,256 strict-P3 artifact-invalid system--case records. Shares use the failure set as denominator and are reported to one decimal place; automatic operational states do not identify semantic drawing-understanding causes.}
\label{tab:failure-taxonomy-app}
\end{table*}

We further inspect the 3,188 records in the two Python/API parent categories using the same final-nonempty-line rule. S denotes symbol/signature-level interface knowledge: target-library object \texttt{AttributeError}, unexpected-keyword or signature \texttt{TypeError}, and target-symbol \texttt{NameError}/\texttt{ImportError}. V denotes version-specific misuse, including method/property confusion or signatures outside the frozen build123d version. G denotes geometric preconditions surfaced through the API, such as empty sketches, absent pending faces, empty selectors, invalid workplanes, or non-overlapping Boolean operands. U retains parent records that do not satisfy these narrow rules; ordinary syntax errors are not forced into S, V, or G.

\begin{table*}[t]
\centering
\small
\setlength{\tabcolsep}{4.5pt}
\begin{tabular}{@{}lrrrrrc@{}}
\toprule
System & S & V & G & U & Parent $n$ & Pass3 $\rightarrow$ upper \\
\midrule
\qwenclosed{} & 332 & 0 & 7 & 60 & 399 & 0.576 $\rightarrow$ 0.908 \\
\gptclosed{} & 5 & 0 & 1 & 3 & 9 & 0.970 $\rightarrow$ 0.975 \\
\kimiclosed{} & 248 & 7 & 39 & 85 & 379 & 0.478 $\rightarrow$ 0.733 \\
\geminiclosed{} & 164 & 0 & 1 & 117 & 282 & 0.670 $\rightarrow$ 0.834 \\
\glmclosed{} & 260 & 0 & 124 & 180 & 564 & 0.316 $\rightarrow$ 0.576 \\
\claudeclosed{} & 0 & 0 & 5 & 0 & 5 & 0.969 $\rightarrow$ 0.969 \\
\hfmainvlm{} & 405 & 0 & 13 & 360 & 778 & 0.007 $\rightarrow$ 0.412 \\
\sftmainvlm{} & 8 & 0 & 10 & 78 & 96 & 0.641 $\rightarrow$ 0.649 \\
\cadcoderbaseline{} & 8 & 0 & 4 & 664 & 676 & 0.259 $\rightarrow$ 0.267 \\
\openecadbaseline{} & 0 & 0 & 0 & 0 & 0 & 0.827 $\rightarrow$ 0.827 \\
\midrule
Total & 1430 & 7 & 204 & 1547 & 3188 & -- \\
\bottomrule
\end{tabular}
\caption{Final-line Python/API subtype audit and optimistic Pass3 upper bound. Counts S/V/G/U partition each system's Python/API parent scope. The upper bound adds S+V to observed Pass3 under the assumption that every such record becomes an execution success; it does not assert metric-valid geometry.}
\label{tab:api-subtype-upper}
\end{table*}

S+V comprises 1,437 records, or 45.1\% of the parent scope and 33.8\% of all 4,256 artifact-invalid records. For the D/C direction audit, we assign each S/V failure the observed metric-valid IoU mean of its own system and D/C cell. This fill leaves the observed contrast unchanged algebraically and preserves every estimable sign. Adversarial 0/1 filling is much wider for low-coverage systems; the stronger no-assumption result is limited to the high-coverage \claudeclosed{} and \gptclosed{} L2 bounds in Appendix~\ref{app:dc-sensitivity}.

All 4,256 failure keys are unique and join to the terminal attempt record. Within each system's IR@3 failure set, Python/API categories contribute 778 of 993 unadapted failures (78.3\%) and 96 of 361 adapted failures (26.6\%). Missing/invalid-result and kernel/construction categories contribute 212 of 993 (21.3\%) and 259 of 361 (71.7\%), respectively. Complete per-system records and the deterministic mapping rules accompany the benchmark evaluation release.

\FloatBarrier

\subsection{Oracle Complementarity and Unsolved Cases}
\label{app:oracle-union}

The Oracle measures complementarity among the ten frozen output sets. For each held-out case and threshold $\tau$, it succeeds when at least one model is metric-valid under the primary evaluation and has $\mathrm{IoU}\geq\tau$; metric-invalid outputs remain failures. P1 uses \texttt{attempt\_00}, whereas P3 uses only \texttt{attempt\_00/01/02}. Pointwise 95\% intervals use 1,000 paired case-bootstrap replicates, so every resampled case retains all ten outputs. Because selection observes reference IoU, the Oracle is not deployable.

\begin{table}[t]
\centering
\small
\setlength{\tabcolsep}{3.0pt}
\begin{tabular}{@{}lrrrr@{}}
\toprule
Budget & Oracle (95\% CI) & Unsolved & \claude{} & Gain (95\% CI) \\
\midrule
P1 & 75.7 [72.8, 78.4] & 24.3 & 64.5 & 11.2 [9.2, 13.1] \\
P3 & 82.0 [79.6, 84.4] & 18.0 & 69.4 & 12.6 [10.5, 14.8] \\
\bottomrule
\end{tabular}
\caption{Ten-model Oracle union at $\tau=.5$ on all 1,000 held-out cases. ``Gain'' is the paired Oracle-minus-\claudeclosed{} difference in percentage points. Because the Oracle selects after observing GT IoU, it is non-deployable.}
\label{tab:oracle-union-app}
\end{table}

The P3 unsolved core is concentrated in harder strata rather than distributed uniformly. Its unsolved share is 0.3\% on L1, 15.7\% on L2, 30.0\% on L3, and 42.0\% on Stress/OOD. Across D/C cells, D3/C3 and D2/C3 retain the largest unsolved shares, 54.1\% and 50.8\%, respectively. These strata describe where all observed models fail under the fixed protocol; they do not identify a causal effect of either axis.

\begin{figure*}[t]
\centering
\includegraphics[width=\textwidth]{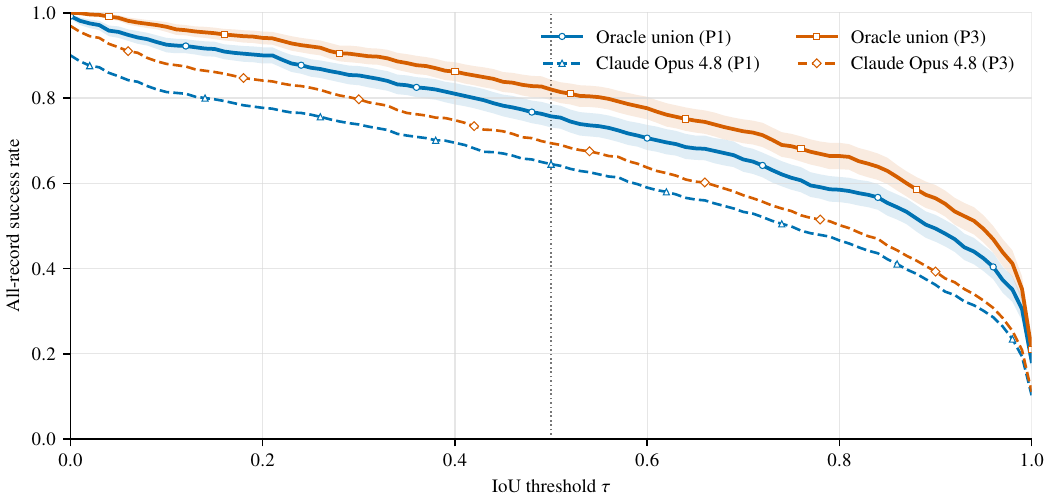}
\caption{All-record Oracle across IoU thresholds. Solid curves select the best of ten frozen outputs per case after observing reference IoU; dashed curves show \claudeclosed{}, the strongest single model at $\tau=.5$. Bands are pointwise 95\% paired case-bootstrap intervals, and the vertical line marks $\tau=.5$. The gap quantifies output complementarity; one minus the solid curve is the shared unsolved fraction.}
\label{fig:oracle-union-app}
\end{figure*}

\FloatBarrier

\subsection{Automatic Failure Records}

The strict-P3 automatic taxonomy assigns one mutually exclusive terminal category to every artifact-invalid system--case record. It distinguishes Python syntax/name/import, build123d/API runtime, CAD-kernel or geometric-construction exceptions, missing/empty/invalid CAD results, STEP/native-conversion/artifact validation, timeout/resource, worker/serialization, missing telemetry, and other runtime. The mapping uses recorded stage, exception type, the final non-empty exception line, and frozen artifact state. These operational categories do not identify semantic causes. Dimension reading, view association, topology inference, parameter hallucination, feature order, selector/anchoring, or spatial abstraction require manual source/GT/code review and are not reported as measured frequencies.

\subsection{Automated CAD-Code Quality}
\label{app:codeq}

\codeq{} is the automated code-quality layer used by the batch acceptance tool. It is designed for scale: every generated program can be reviewed without exhaustive expert scoring. The input is a build123d Python file, and the output contains a scalar score in $[0,100]$, six component scores, a gate label (\texttt{pass}, \texttt{review}, or \texttt{fail}), hard-failure reasons, review reasons, and representative code snippets for debugging. The script does not replace geometry evaluation. Instead, it separates shape correctness from whether the program is a reusable parametric CAD construction.

\codeq{} is tied to the expert annotation protocol rather than to arbitrary formatting style. It uses Python AST parsing and source-level checks to detect protocol compliance, parameter exposure, hard-coded geometry, robust topology selection, editable construction patterns, and deterministic execution. The current default score is a weighted average,
\begin{equation}
\mathrm{\codeq{}}(C)=
\frac{\sum_{k} w_k\,s_k(C)}{\sum_k w_k},
\end{equation}
where each component score $s_k$ is clipped to $[0,100]$. The component weights are listed in Table~\ref{tab:codeq-components}; the strict annotation-acceptance profile requires a final score of at least $80$ and no hard failure.

\begin{table}[t]
\centering
\small
\setlength{\tabcolsep}{2pt}
\begin{tabular}{@{}L{0.26\linewidth}L{0.14\linewidth}L{0.50\linewidth}@{}}
\toprule
Component & Weight & Main checks \\
\midrule
Protocol & 15 & build123d import, \texttt{BuildPart}, \texttt{BuildSketch}, STEP export, visualization, validation, and forbidden target-geometry imports. \\
Parameterization & 25 & semantic parameter names, semantic-parameter coverage, bad variable names, and naked numeric arguments inside CAD calls. \\
Hardcoding & 20 & high-precision magic numbers, computed coordinate-like constants, long literal coordinate sequences, and excessive polyline/spline fitting. \\
Topology & 15 & robust selectors such as sorting/filtering/grouping versus brittle naked topology indices such as \texttt{faces()[3]} or \texttt{edges()[12]}. \\
Editability & 15 & builder-style modeling, pattern/location APIs, repeated-feature abstraction, and excessive direct primitive assembly. \\
Determinism & 10 & random, network-like, or environment-dependent imports that make code execution non-reproducible. \\
\bottomrule
\end{tabular}
\caption{\codeq{} component definitions in the current automatic reviewer.}
\label{tab:codeq-components}
\end{table}

Some failures bypass the weighted score. Syntax errors, direct importing or reading of the target STEP/STL/OBJ as generated geometry, and missing required build123d protocol elements trigger \texttt{fail} under the strict annotation profile. Other issues, such as missing visualization/export calls, low semantic-parameter coverage, naked numeric CAD arguments, magic numbers, curve-fitting shortcuts, naked topology indices, or heavy direct primitive use, trigger \texttt{review} when they exceed configured thresholds. The annotation profile uses a pass threshold of $80$; senior adjudicators may override the automatic decision only through the documented-exception procedure above.

\codeq{} is not a main leaderboard column. It is used to enforce annotation quality and, where useful, to diagnose build123d-native outputs in the appendix. A program can have high geometry agreement but low \codeq{} if it hard-codes many coordinates or manually repeats an array without exposing the pattern; conversely, a clean parametric script can still misread the drawing. We keep program quality separate from IR and geometry instead of collapsing them into a composite score.

\FloatBarrier

\section{Code-Level Diagnostics and Reliability Audits}

The following analyses calibrate the two code-level proxies, audit executable realization, and report matched, stratified, weighted, and bounded D/C results.

\subsection{Proxy Calibration and Execution-Failure Audits}
\label{app:validity-rescue}

\subsubsection{DimF1 Calibration}

The DimF1 extractor applies identical rules to reference and generated programs. Its inline whitelist is \texttt{extrude}, \texttt{Box}, \texttt{Cylinder}, \texttt{Cone}, \texttt{Sphere}, \texttt{Hole}, \texttt{CounterBoreHole}, \texttt{CounterSinkHole}, \texttt{Rectangle}, \texttt{Circle}, \texttt{RectangleRounded}, \texttt{Polygon}, \texttt{fillet}, \texttt{chamfer}, \texttt{revolve}, \texttt{sweep}, \texttt{loft}, \texttt{Plane.offset}, \texttt{Pos}, \texttt{Location}, \texttt{Locations}, \texttt{GridLocations}, \texttt{PolarLocations}, and \texttt{Axis}. The visitor traverses nested whitelisted calls once and excludes enumeration members, Booleans, strings, visualization values, range indices, topology indices, pattern counts, and axis-direction components. Strict P1 contributes 1,000 generated programs per system; missing programs score zero.

\begin{table*}[t]
\centering
\small
\setlength{\tabcolsep}{3.5pt}
\begin{tabular}{@{}lcccc@{}}
\toprule
System & DimF1 [95\% interval] & Control & Null [95\% interval] & DimF1 $-$ null \\
\midrule
\qwenclosed{} & 0.341 [0.331, 0.350] & 0.344 & 0.141 [0.137, 0.145] & 0.200 \\
\gptclosed{} & 0.428 [0.419, 0.438] & 0.430 & 0.176 [0.172, 0.180] & 0.252 \\
\kimiclosed{} & 0.215 [0.204, 0.227] & 0.225 & 0.082 [0.079, 0.085] & 0.133 \\
\geminiclosed{} & 0.323 [0.311, 0.334] & 0.325 & 0.126 [0.122, 0.129] & 0.197 \\
\glmclosed{} & 0.363 [0.353, 0.373] & 0.378 & 0.154 [0.150, 0.158] & 0.209 \\
\claudeclosed{} & 0.396 [0.385, 0.406] & 0.404 & 0.163 [0.159, 0.167] & 0.232 \\
\hfmainvlm{} & 0.318 [0.307, 0.328] & 0.331 & 0.126 [0.122, 0.130] & 0.192 \\
\sftmainvlm{} & 0.404 [0.392, 0.416] & 0.410 & 0.138 [0.134, 0.141] & 0.266 \\
\bottomrule
\end{tabular}
\caption{DimF1 calibration audit. Intervals resample cases; null intervals summarize 1,000 random within-system derangements. The control removes $|v|\in\{0,0.001,0.8\}$ from both sides.}
\label{tab:dimf1-validity-audit}
\end{table*}

All eight systems exceed their within-system null by at least 0.133, and removing common constants changes any mean by at most 0.016. These controls calibrate DimF1 as a dimension-recovery proxy rather than a prompt-template score.

\begin{table*}[t]
\centering
\small
\setlength{\tabcolsep}{7pt}
\begin{tabular}{@{}lcc@{}}
\toprule
System & DimF1--IoU $\rho$ ($n$) & Execute AUC \\
\midrule
\qwenclosed{} & 0.301 (204) & 0.456 \\
\gptclosed{} & 0.269 (551) & 0.594 \\
\kimiclosed{} & 0.250 (121) & 0.812 \\
\geminiclosed{} & 0.301 (274) & 0.685 \\
\glmclosed{} & 0.173 (104) & 0.588 \\
\claudeclosed{} & 0.375 (900) & 0.578 \\
\hfmainvlm{} & -- & -- \\
\sftmainvlm{} & 0.444 (557) & 0.765 \\
\bottomrule
\end{tabular}
\caption{Direct-P1 record-level associations. $\rho$ is the Spearman correlation between DimF1 and IoU on each metric-valid subset. AUC predicts execution from DimF1 on all 1,000 records; ties receive half credit. A dash denotes an undefined statistic.}
\label{tab:proxy-predictive-validity}
\end{table*}

All seven estimable within-system DimF1--IoU correlations are positive. A joint execution model includes DimF1, the plan criterion, and system fixed effects, with case-clustered covariance. Its odds ratio is 1.308 [1.255, 1.364] per 0.1 DimF1 and 2.344 [1.997, 2.751] for passing the plan criterion ($n=7{,}000$; 1,000 case clusters). The unadapted checkpoint is excluded because its execution outcome is constant.

\subsubsection{Plan-Score Development and Frozen Validation}

The 1,000 benchmark programs are removed from the 3,000 D/C-labeled expert programs before scorer development. The remaining 2,000 programs form a scorer-development set with no benchmark sample identifiers. A generic AST extractor yields call, context, adjacent-call, reachable-helper, loop, comprehension, and program-structure counts. Label-free filtering retains features present in at least 10 and at most 98\% of scorer-development programs, leaving 580 candidates. Counts are clipped to $[0,100]$, transformed by \texttt{log1p}, and standardized using training-fold statistics.

Five-fold development evaluates top-$k\in\{8,16,32,64\}$ and L2 $\in\{0.01,0.1,1,10\}$. Within each fold, training-only univariate AUC filters candidates at 0.52 and ranks the survivors. Each nonnegative logistic fit uses inverse-frequency weights so that both classes contribute equally to the loss. Pooled out-of-fold AUC selects the model, with balanced accuracy and Brier score as tie-breakers; the decision threshold maximizes out-of-fold balanced accuracy. Both final models use 64 features and L2=10. Their thresholds are 0.4430 for C2+ and 0.4215 for C3. The feature dictionary, standardization values, coefficients, and thresholds are serialized and hashed before any held-out code is loaded.

\begin{table*}[t]
\centering
\small
\setlength{\tabcolsep}{3.2pt}
\begin{tabular}{@{}lllrrr@{}}
\toprule
Split & Boundary & Scorer & Pos./neg. & BAcc [95\% CI] & AUC [95\% CI] \\
\midrule
Main-900 & C2+ & Frozen score & 450/450 & 0.756 [0.727, 0.784] & 0.841 [0.814, 0.867] \\
Main-900 & C2+ & Hand predicates & 450/450 & 0.511 [0.500, 0.523] & 0.511 [0.500, 0.523] \\
Main-900 & C3 & Frozen score & 200/700 & 0.721 [0.684, 0.756] & 0.803 [0.768, 0.833] \\
Main-900 & C3 & Hand predicates & 200/700 & 0.545 [0.523, 0.566] & 0.545 [0.523, 0.566] \\
Stress/OOD-100 & C2+ & Frozen score & 90/10 & 0.550 [0.436, 0.706] & 0.752 [0.621, 0.871] \\
Stress/OOD-100 & C2+ & Hand predicates & 90/10 & 0.494 [0.483, 0.500] & 0.494 [0.483, 0.500] \\
Stress/OOD-100 & C3 & Frozen score & 70/30 & 0.636 [0.543, 0.731] & 0.706 [0.596, 0.806] \\
Stress/OOD-100 & C3 & Hand predicates & 70/30 & 0.488 [0.448, 0.535] & 0.488 [0.448, 0.535] \\
\bottomrule
\end{tabular}
\caption{Frozen validation and legacy baseline for the plan score. Positive/negative counts define each boundary. Main-900 is the formal validation. Stress/OOD-100 uses the development threshold without recalibration and is descriptive. The legacy hand-written predicates are binary, so their AUC equals balanced accuracy. Brackets give case-bootstrap 95\% intervals.}
\label{tab:plan-score-validation-app}
\end{table*}

Main-900 provides the formal validation. The C2+ boundary is balanced at 450/450, while C3 contains 200 positive and 700 negative cases. The legacy hand-written predicates approach random ordering under the same protocol, which motivates the learned score. Stress/OOD is a pressure test without recalibration. Its C2+ boundary contains 90 positive and 10 negative cases, producing wide intervals. AUC remains 0.752 for C2+ and 0.706 for C3, while frozen-threshold balanced accuracy falls to 0.550 and 0.636. Score ordering transfers better than threshold calibration; criterion results on Stress/OOD are descriptive.

\begin{table*}[t]
\centering
\small
\setlength{\tabcolsep}{4pt}
\begin{tabular}{@{}llrrrr@{}}
\toprule
Split & Boundary & Pos./neg. & Positive mean & Negative mean & Gap [95\% CI] \\
\midrule
Main-900 & C2+ & 450/450 & 0.670 & 0.309 & 0.361 [0.329, 0.395] \\
Main-900 & C3 & 200/700 & 0.606 & 0.348 & 0.257 [0.220, 0.292] \\
Stress/OOD-100 & C2+ & 90/10 & 0.792 & 0.616 & 0.176 [0.040, 0.333] \\
Stress/OOD-100 & C3 & 70/30 & 0.690 & 0.524 & 0.166 [0.072, 0.268] \\
\bottomrule
\end{tabular}
\caption{Continuous plan-score separation. The gap is the positive-class mean minus the negative-class mean. Main-900 retains larger gaps than Stress/OOD-100. Brackets give case-bootstrap 95\% intervals.}
\label{tab:plan-score-gap-app}
\end{table*}

The continuous score retains positive separation under Stress/OOD, although the gaps shrink from 0.361 to 0.176 for C2+ and from 0.257 to 0.166 for C3. This result is consistent with the AUC/threshold contrast and does not introduce an OOD-specific threshold.

\begin{table*}[t]
\centering
\small
\setlength{\tabcolsep}{3.5pt}
\begin{tabular}{@{}rL{0.35\textwidth}rL{0.35\textwidth}r@{}}
\toprule
Rank & C2+ feature & Coef. & C3 feature & Coef. \\
\midrule
1 & \texttt{call::plane} & 0.514 & \texttt{bigram::make\_face->revolve} & 0.325 \\
2 & \texttt{bigram::rectangle->extrude} & 0.473 & \texttt{bigram::revolve->buildsketch} & 0.323 \\
3 & \texttt{call::offset} & 0.439 & \texttt{call::plane} & 0.290 \\
4 & \texttt{call::revolve} & 0.418 & \texttt{bigram::offset->circle} & 0.271 \\
5 & \texttt{bigram::locations->rectangle} & 0.344 & \texttt{bigram::locations->rectangle} & 0.198 \\
\bottomrule
\end{tabular}
\caption{Largest standardized coefficients in the frozen non-negative logistic models. Features are AST calls, reachable helper structure, or adjacent-call patterns extracted from expert programs. The complete 64-feature models and scorer are included with the evaluation release.}
\label{tab:plan-score-coefficients-app}
\end{table*}

The largest coefficients correspond to interpretable construction events such as workplane use, offsets, revolve sequences, and repeated locations. The complete 64-feature coefficient vectors, means, scales, dictionary, and scoring code accompany the evaluation harness.

\subsubsection{Plan Criterion and D/C Associations}

For a C1 record, the label-facing value is a binary activity check. It equals one only when parsing succeeds and at least one active call belongs to the 88-name vocabulary mined without labels from calls appearing in at least 10 scorer-development programs. The vocabulary includes CAD operations and common program calls; the exact names and frequencies accompany the harness. C2 and C3 records use the continuous C2+ and C3 scores, respectively. The plan criterion is the C1 indicator or the corresponding thresholded score.

\begin{table*}[t]
\centering
\small
\setlength{\tabcolsep}{4pt}
\begin{tabular}{@{}llrrr@{}}
\toprule
Program source & True label & Cases & C2+ trigger [95\% CI] & C3 trigger [95\% CI] \\
\midrule
Expert & C1 & 450 & 0.240 [0.200, 0.278] & 0.180 [0.147, 0.216] \\
Expert & C2 & 250 & 0.724 [0.668, 0.780] & 0.452 [0.392, 0.512] \\
Expert & C3 & 200 & 0.785 [0.725, 0.840] & 0.720 [0.655, 0.780] \\
\midrule
P1 systems & C1 & 450 & 0.192 [0.176, 0.209] & 0.118 [0.104, 0.132] \\
P1 systems & C2 & 250 & 0.403 [0.381, 0.424] & 0.194 [0.172, 0.215] \\
P1 systems & C3 & 200 & 0.398 [0.372, 0.425] & 0.291 [0.259, 0.324] \\
\bottomrule
\end{tabular}
\caption{Main-900 C2+ and C3 cross-trigger rates. System rates pool eight build123d systems; case-joint resampling preserves all eight outputs for each drawing.}
\label{tab:plan-score-cross-trigger}
\end{table*}

On Main-900, the same-case expert--model criterion-rate gaps are 0.110 [0.099, 0.121] at C1, 0.321 [0.269, 0.373] at C2, and 0.429 [0.364, 0.490] at C3. The widening gap is concentrated at C2 and C3, where the learned scores track increasingly demanding construction structures.

\begin{table*}[t]
\centering
\small
\setlength{\tabcolsep}{4pt}
\begin{tabular}{@{}lrr@{}}
\toprule
Outcome & Drawing axis D & Construction axis C \\
\midrule
DimF1 & 0.076 [0.057, 0.098] & 0.052 [0.037, 0.072] \\
Plan criterion & 0.002 [0.000, 0.006] & 0.300 [0.276, 0.327] \\
Plan score & 0.004 [0.002, 0.008] & 0.432 [0.405, 0.460] \\
\bottomrule
\end{tabular}
\caption{Main-900 partial $R^2$ with system fixed effects. DimF1 intervals use 10,000 case-bootstrap replicates; plan intervals use 2,000. The level-matched score preserves information discarded by thresholding.}
\label{tab:plan-score-partial-r2}
\end{table*}

The informative comparison is the D/C dissociation. The level-matched plan score has partial $R^2=0.432$ for C but 0.004 for D, whereas DimF1 has smaller associations with both axes. The plan criterion preserves the same direction but discards part of the score information.

\subsubsection{Execution Failure after Both Criteria Pass}

\begin{table*}[t]
\centering
\small
\setlength{\tabcolsep}{4pt}
\begin{tabular}{@{}lrrrr@{}}
\toprule
System / summary & $t=.40$ & $t=.50$ & $t=.60$ & $t=.70$ \\
\midrule
\qwenclosed{} & 0.836 (298) & 0.870 (146) & 0.848 (46) & 0.765 (17) \\
\gptclosed{} & 0.327 (385) & 0.297 (246) & 0.234 (137) & 0.185 (54) \\
\kimiclosed{} & 0.570 (142) & 0.500 (76) & 0.444 (36) & 0.375 (8) \\
\geminiclosed{} & 0.535 (271) & 0.462 (143) & 0.333 (60) & 0.435 (23) \\
\glmclosed{} & 0.846 (266) & 0.832 (155) & 0.787 (75) & 0.655 (29) \\
\claudeclosed{} & 0.084 (382) & 0.090 (222) & 0.081 (99) & 0.086 (35) \\
\hfmainvlm{} & 1.000 (248) & 1.000 (132) & 1.000 (52) & 1.000 (15) \\
\sftmainvlm{} & 0.235 (426) & 0.162 (266) & 0.120 (142) & 0.082 (61) \\
\midrule
Pooled & 0.499 (2418) & 0.453 (1386) & 0.376 (647) & 0.322 (242) \\
Equal system & 0.554 & 0.527 & 0.481 & 0.448 \\
\bottomrule
\end{tabular}
\caption{Direct-P1 execution-failure rate after the frozen plan criterion passes and DimF1 reaches $t$. Parentheses give eligible records for systems and the pooled row; the equal-system row averages the eight system rates.}
\label{tab:plan-score-execution-residual}
\end{table*}

At the main threshold $t=.60$, direct-P1 execution failures are 243/647, or 0.376 [0.340, 0.409]. The equal-system mean is 0.481 [0.444, 0.517]. At P3, 144/704 eligible outputs fail, giving 0.205 [0.179, 0.230] pooled and 0.275 [0.244, 0.309] with equal system weight. The $t=.60$ threshold is selected post hoc as the highest audited value retaining at least 20 eligible P1 records per system; the full threshold curve shows how the conclusion changes with this choice.

\FloatBarrier

\subsection{Inference Scope and D/C Sensitivity}
\label{app:dc-sensitivity}

All D/C performance contrasts are observational comparisons among disjoint parts. Matching the coarse level or holding D or C fixed preserves the stated taxonomy but does not equalize every part-family or construction feature, and the analysis does not identify the causal effect of changing one label for the same part. We use the confirmed per-case part-family manifest for two adjustments. The stratified estimator retains families with at least 10 cases on both sides of a contrast, computes the within-family difference, and pools it with weights proportional to the two-sided family count. The inverse-probability-weighted (IPW) estimator reweights cell A by $p_B(f)/p_A(f)$ to the family distribution of cell B. Both use 10,000 case bootstrap resamples; conditional-IoU analyses additionally retain only metric-valid records within each resample. For the two high-coverage L2 systems, deterministic Manski bounds instead fill missing IoU values by 0 or 1 in the adverse and favorable directions. Unless stated otherwise, intervals are pointwise and unadjusted for multiplicity and quantify case-composition uncertainty. This scope applies throughout the Results.

\subsubsection{Geometry-Conditioned L2 Profiles}

\begin{figure*}[t]
\centering
\includegraphics[width=0.88\textwidth]{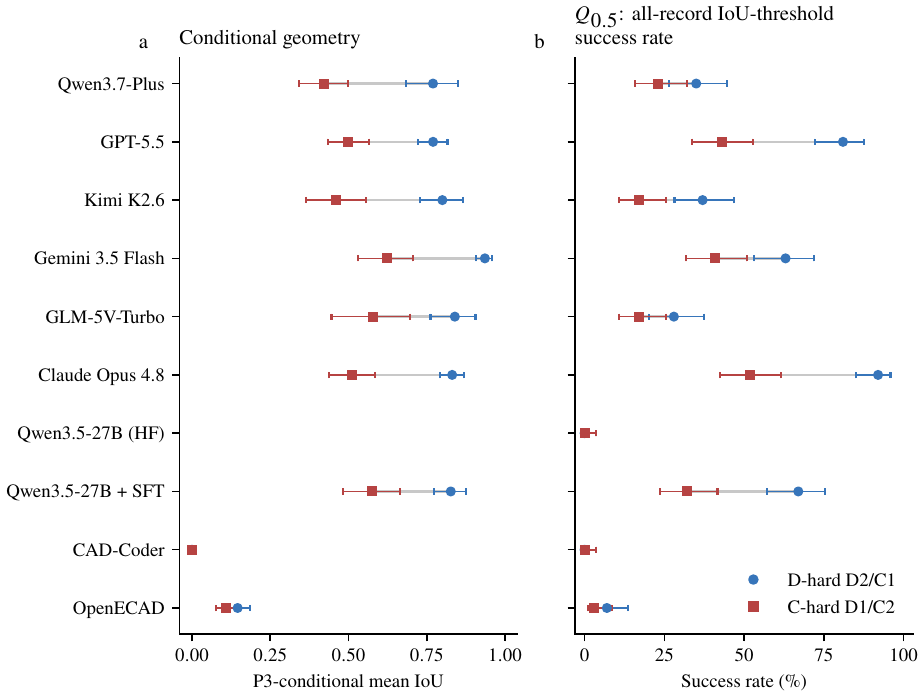}
\caption{Matched-L2 D/C profiles. (a) Strict-P3 conditional IoU for construction-hard D1/C2 and drawing-hard D2/C1, with bootstrap 95\% intervals. (b) All-record $Q_{0.5}$ with Wilson 95\% intervals. Each cell contains 100 distinct cases per model.}
\label{fig:dc-matched}
\end{figure*}

The main L2 comparison contrasts construction-hard D1/C2 with drawing-hard D2/C1, with 100 cases in each cell. Table~\ref{tab:dc-p1-p3-l2} reports the same contrast under both the direct P1 budget and the repair/retry-assisted P3 budget. The seven general or adapted systems with metric-valid geometry all have negative conditional-IoU differences at both budgets, and every pointwise bootstrap interval excludes zero. Their all-record $Q_{0.5}$ differences are also negative. The L2 direction is already present before heterogeneous repair or retry controllers are introduced.

\begin{table*}[t]
\centering
\small
\setlength{\tabcolsep}{3.0pt}
\begin{tabular}{@{}L{0.18\textwidth} c c c c c c@{}}
\toprule
& \multicolumn{3}{c}{Strict P1} & \multicolumn{3}{c}{Strict P3} \\
\cmidrule(lr){2-4}\cmidrule(lr){5-7}
Model & {$n_C/n_D$} & {$\Delta$IoU [95\% interval]} & {$\Delta Q_{0.5}$ (pp)} & {$n_C/n_D$} & {$\Delta$IoU [95\% interval]} & {$\Delta Q_{0.5}$ (pp)} \\
\midrule
\qwenclosed{} & 19/12 & $-0.421$ [$-0.609,-0.214$] & $-4$ & 59/44 & $-0.349$ [$-0.462,-0.234$] & $-12$ \\
\gptclosed{} & 44/65 & $-0.227$ [$-0.341,-0.118$] & $-28$ & 94/99 & $-0.271$ [$-0.352,-0.188$] & $-38$ \\
\kimiclosed{} & 6/6 & $-0.413$ [$-0.734,-0.078$] & $-3$ & 43/41 & $-0.339$ [$-0.456,-0.219$] & $-20$ \\
\geminiclosed{} & 14/31 & $-0.389$ [$-0.563,-0.228$] & $-21$ & 59/63 & $-0.314$ [$-0.407,-0.223$] & $-22$ \\
\glmclosed{} & 8/10 & $-0.353$ [$-0.566,-0.150$] & $-5$ & 28/31 & $-0.262$ [$-0.406,-0.116$] & $-11$ \\
\claudeclosed{} & 90/88 & $-0.333$ [$-0.420,-0.247$] & $-34$ & 97/98 & $-0.319$ [$-0.403,-0.237$] & $-40$ \\
\sftmainvlm{} & 51/78 & $-0.241$ [$-0.348,-0.132$] & $-36$ & 54/78 & $-0.252$ [$-0.356,-0.148$] & $-35$ \\
\bottomrule
\end{tabular}
\caption{Strict-P1 and strict-P3 sensitivity for the Main L2 construction-hard minus drawing-hard contrast. $n_C/n_D$ gives the metric-valid counts in D1/C2 and D2/C1. $\Delta$IoU is the difference between their conditional means; brackets give pointwise 95\% percentile intervals from 10,000 independent within-cell bootstrap resamples. $\Delta Q_{0.5}$ is the all-record percentage-point difference. Intervals are descriptive and unadjusted for multiplicity.}
\label{tab:dc-p1-p3-l2}
\end{table*}

Table~\ref{tab:l2-family-adjusted} reports direct-P1 $Q_{0.5}$ under unadjusted, stratified, and IPW estimators. All seven point estimates remain negative, with four intervals below zero under each estimator. The within-family results below show why this pooled stability does not imply a universal effect across families.

\begin{table*}[t]
\centering
\small
\setlength{\tabcolsep}{4.5pt}
\begin{tabular}{@{}lrrr@{}}
\toprule
System & Unadjusted & Stratified & IPW \\
\midrule
\qwenclosed{} & $-4.00$ [$-11.00$, 3.00] & $-4.01$ [$-12.92$, 5.14] & $-4.50$ [$-12.30$, 3.54] \\
\gptclosed{} & $-28.00$ [$-40.00$, $-15.00$] & $-37.45$ [$-51.71$, $-22.46$] & $-30.00$ [$-44.08$, $-14.92$] \\
\kimiclosed{} & $-3.00$ [$-9.00$, 3.00] & $-1.26$ [$-7.46$, 5.39] & $-0.40$ [$-8.00$, 8.12] \\
\geminiclosed{} & $-21.00$ [$-32.00$, $-10.00$] & $-24.75$ [$-36.05$, $-13.39$] & $-22.05$ [$-33.65$, $-9.92$] \\
\glmclosed{} & $-5.00$ [$-12.00$, 2.00] & $-5.37$ [$-13.92$, 3.54] & $-5.42$ [$-13.07$, 2.40] \\
\claudeclosed{} & $-34.00$ [$-46.00$, $-22.00$] & $-37.52$ [$-52.79$, $-21.68$] & $-41.01$ [$-54.99$, $-26.42$] \\
\sftmainvlm{} & $-36.00$ [$-49.00$, $-23.00$] & $-39.63$ [$-54.47$, $-24.11$] & $-39.50$ [$-53.32$, $-24.71$] \\
\bottomrule
\end{tabular}
\caption{Part-family adjustment of the direct-P1 Main-L2 $Q_{0.5}$ contrast. Values are D1/C2 minus D2/C1 percentage-point differences with pointwise 95\% case-bootstrap intervals (10,000 resamples). The stratified estimator pools the plate and shaft families, the only families with at least 10 cases in both cells; IPW reweights D1/C2 to the complete D2/C1 family distribution.}
\label{tab:l2-family-adjusted}
\end{table*}

The confirmed per-case family manifest permits direct adjustment. D1/C2 and D2/C1 contain plate/panel/cover cases in counts 44 and 74 and bracket/base/mount/block cases in counts 40 and 6 (Table~\ref{tab:l2-composition-audit-app}); Table~\ref{tab:dc-part-family-composition-app} gives the complete 9-by-6 cross-tabulation. Plate and shaft are the only L2 families with at least 10 cases in both cells. Table~\ref{tab:l2-family-strata} reports their within-family results. For the primary direct-P1 $Q_{0.5}$ outcome, the difference is negative in 7/7 systems within plate but only 4/7 within shaft. Conditional-IoU estimates are negative in both families for all seven systems, but several shaft intervals include zero because the metric-valid strata are small. The stratified primary result is a pooled composition adjustment, not evidence of a universal effect in every family.

\begin{table*}[t]
\centering
\small
\setlength{\tabcolsep}{3.3pt}
\begin{tabular}{@{}lrrrr@{}}
\toprule
& \multicolumn{2}{c}{Plate/panel/cover (44/74)} & \multicolumn{2}{c}{Shaft/sleeve/ring/pin/post/rod (12/11)} \\
\cmidrule(lr){2-3}\cmidrule(lr){4-5}
System & $\Delta Q$ [95\% interval] & $\Delta$IoU [95\% interval] & $\Delta Q$ [95\% interval] & $\Delta$IoU [95\% interval] \\
\midrule
\qwenclosed{} & $-6.3$ [$-15.3$, 3.7] & $-0.497$ [$-0.634$, $-0.348$] & 7.6 [$-18.9$, 33.3] & $-0.211$ [$-0.454$, 0.098] \\
\gptclosed{} & $-37.2$ [$-53.1$, $-20.9$] & $-0.305$ [$-0.420$, $-0.189$] & $-38.6$ [$-73.5$, $-2.3$] & $-0.266$ [$-0.480$, $-0.033$] \\
\kimiclosed{} & $-3.1$ [$-9.9$, 4.1] & $-0.395$ [$-0.555$, $-0.225$] & 8.3 [0.0, 25.0] & $-0.356$ [$-0.558$, $-0.171$] \\
\geminiclosed{} & $-24.3$ [$-36.9$, $-11.1$] & $-0.366$ [$-0.523$, $-0.215$] & $-27.3$ [$-54.5$, 0.0] & $-0.120$ [$-0.326$, 0.080] \\
\glmclosed{} & $-6.3$ [$-16.2$, 3.3] & $-0.220$ [$-0.455$, 0.007] & $-0.8$ [$-27.3$, 25.0] & $-0.180$ [$-0.431$, 0.067] \\
\claudeclosed{} & $-45.6$ [$-61.9$, $-28.8$] & $-0.421$ [$-0.538$, $-0.303$] & 3.8 [$-38.6$, 47.0] & $-0.085$ [$-0.326$, 0.158] \\
\sftmainvlm{} & $-44.8$ [$-60.7$, $-27.7$] & $-0.287$ [$-0.471$, $-0.103$] & $-12.9$ [$-49.2$, 30.3] & $-0.208$ [$-0.403$, 0.006] \\
\bottomrule
\end{tabular}
\caption{Within-family L2 effects for the two families with bilateral $n\geq10$. Differences are D1/C2 minus D2/C1. $Q$ is direct-P1 $Q_{0.5}$ in percentage points; IoU is strict-P3 conditional IoU. Brackets give pointwise 95\% intervals from 10,000 within-family case-bootstrap resamples.}
\label{tab:l2-family-strata}
\end{table*}

Table~\ref{tab:dc-fixed-axis-direction} replaces the unadjusted-only direction audit with the same family adjustment used for the main contrast. Each entry reports the number of negative point estimates followed by the number whose pointwise interval lies entirely below zero. The L3 fixed-C3 stratified comparison is not estimable because no family has at least 10 cases on both sides; IPW remains estimable but relies on overlap through the observed family probabilities.

\begin{table*}[t]
\centering
\small
\setlength{\tabcolsep}{4.5pt}
\begin{tabular}{@{}L{0.39\textwidth}lccc@{}}
\toprule
Contrast (A minus B) & Outcome & Unadjusted & Stratified & IPW \\
\midrule
D1/C2 minus D2/C1 & $Q$ & 7/4 & 7/4 & 7/4 \\
D1/C2 minus D2/C1 & IoU & 7/7 & 7/7 & 7/7 \\
D2/C2 minus D1/C2 (D at C2) & $Q$ & 2/0 & 2/0 & 2/0 \\
D2/C2 minus D1/C2 (D at C2) & IoU & 1/0 & 1/0 & 1/0 \\
D2/C2 minus D2/C1 (C at D2) & $Q$ & 6/4 & 7/4 & 7/4 \\
D2/C2 minus D2/C1 (C at D2) & IoU & 7/7 & 7/7 & 7/7 \\
D3/C3 minus D1/C3 (D at C3) & $Q$ & 7/4 & -- & 7/3 \\
D3/C3 minus D1/C3 (D at C3) & IoU & 7/7 & -- & 7/7 \\
D3/C3 minus D3/C1 (C at D3) & $Q$ & 7/4 & 6/4 & 6/4 \\
D3/C3 minus D3/C1 (C at D3) & IoU & 7/7 & 7/7 & 7/7 \\
\bottomrule
\end{tabular}
\caption{Part-family-adjusted direction audit among seven geometry-evaluable general or adapted systems. Differences are cell A minus cell B as shown. Entries are negative-estimate count / interval-entirely-below-zero count. $Q$ denotes direct-P1 $Q_{0.5}$; IoU denotes strict-P3 conditional IoU. A dash marks a pre-specified stratified estimator with no bilateral $n\geq10$ family.}
\label{tab:dc-fixed-axis-direction}
\end{table*}

Construction-side contrasts are directionally stable across estimators, whereas drawing-side contrasts depend on the fixed construction level.

For \claudeclosed{} and \gptclosed{}, strict-P3 metric-valid counts in D1/C2 versus D2/C1 are 97/98 and 94/99. Filling unobserved IoUs adversarially by 0 and 1 gives deterministic difference bounds of $[-0.338,-0.288]$ and $[-0.303,-0.233]$, respectively. Both intervals remain below zero without assumptions on the missing records' geometry. These adjustments reduce one measured composition threat and one selection threat; they do not turn comparisons of disjoint parts into causal effects.

\FloatBarrier

\section{Scale, Alignment, and Specialist Analyses}

These analyses quantify scale and orientation sensitivity and document specialist deployment and adapter boundaries. The primary endpoint continues to retain prediction-to-reference scale.

\subsection{Scale-Normalized Analysis}
\label{app:scale-normalized}

For any reference--prediction pair that is metric-valid in both snapshots, the analysis makes one controlled change to the scale denominator. Equations~\ref{eq:gt-scale-centered} and~\ref{eq:independent-scale} share independent AABB-center removal; only the prediction divisor changes from reference extent $s_g$ to prediction extent $s_p$. Artifact resolution, strict attempt truncation, tessellation, random seed, orientation handling, and metric code are otherwise shared. The primary endpoint retains scale because engineering drawings specify absolute dimensions.

Both configurations use the same \texttt{canonical} orientation mode. Watertight solids use volume-inertia principal axes ordered by ascending inertia; non-watertight meshes fall back to surface-point PCA ordered by descending variance. Third moments fix axis signs, and a final sign correction enforces a right-handed frame. Reference and prediction are canonicalized independently about their normalized origins. This mode performs no prediction-to-reference fitting, ICP refinement, 24-rotation enumeration, or per-sample CD/IoU maximization.

CD uses 8,192 seeded surface samples per mesh. IoU uses filled voxels at pitch $1/64$ on one shared sparse lattice; out-of-range voxels remain in the union. IR, Pass, MetricCov, and $Q_{0.5}^{\mathrm{norm}}$ retain the same all-record and strict-P1/P3 accounting as the primary evaluation. The scale change removes uniform absolute size while retaining proportions, local features, topology, and missing or excess material.

An eigenvalue-gap ratio below 5\% flags a non-unique canonical pose but does not exclude or realign the pair. Among normalized metric-valid pairs, this flag occurs on 42.0\% of reference sides (1,516/3,606) and 41.5\% of predictions (1,497/3,606) at P1. At P3, the corresponding rates are 40.9\% (2,333/5,704) and 40.4\% (2,307/5,704). These rates characterize canonical-pose ambiguity for symmetric or near-symmetric parts.

\begin{table*}[t]
\centering
\small
\setlength{\tabcolsep}{2.3pt}
\begin{tabular}{@{}c L{0.205\textwidth}
S[table-format=3.1,round-mode=places,round-precision=1,round-pad=true]
S[table-format=3.1,round-mode=places,round-precision=1,round-pad=true]
S[table-format=3.1,round-mode=places,round-precision=1,round-pad=true]
S[table-format=3.0,round-mode=places,round-precision=0]
S[table-format=3.3,round-mode=places,round-precision=3,round-pad=true]
S[table-format=1.3,round-mode=places,round-precision=3,round-pad=true]
S[table-format=3.1,round-mode=places,round-precision=1,round-pad=true]@{}}
\toprule
Budget & Model & {IR (\%) $\downarrow$} & {Pass (\%) $\uparrow$} & {MetricCov (\%) $\uparrow$} & {$n_{\rm metric}$} & {$\mathrm{CD}^{\mathrm{norm}}\!\times10^3$ $\downarrow$} & {$\mathrm{IoU}^{\mathrm{norm}}$ $\uparrow$} & {$Q_{0.5}^{\mathrm{norm}}$ (\%) $\uparrow$} \\
\midrule
P1 & \qwenclosed{} & 79.6 & 20.4 & 20.4 & 204 & 8.833 & 0.626 & 12.6 \\
P1 & \gptclosed{} & 44.7 & 55.3 & 55.3 & 553 & 5.180 & 0.656 & 37.2 \\
P1 & \kimiclosed{} & 87.9 & 12.1 & 12.1 & 121 & 1.848 & 0.856 & 10.9 \\
P1 & \geminiclosed{} & 72.6 & 27.4 & 27.4 & 274 & 1.816 & 0.886 & 25.2 \\
P1 & \glmclosed{} & 89.6 & 10.4 & 10.4 & 104 & 5.307 & 0.826 & 9.1 \\
P1 & \claudeclosed{} & 10.0 & 90.0 & 90.0 & 900 & 9.480 & 0.687 & 65.1 \\
P1 & \hfmainvlm{} & 100.0 & 0.0 & 0.0 & 0 & \multicolumn{1}{c}{--} & \multicolumn{1}{c}{--} & 0.0 \\
P1 & \sftmainvlm{} & 44.3 & 55.9 & 55.7 & 557 & 5.656 & 0.718 & 40.2 \\
P1 & \cadcoderbaseline{} & 71.6 & 25.9 & 25.9 & 259 & 30.793 & 0.197 & 2.7 \\
P1 & \openecadbaseline{} & 36.6 & 63.8 & 63.4 & 634 & 12.251 & 0.406 & 21.0 \\
\midrule
P3 & \qwenclosed{} & 42.0 & 57.6 & 57.6 & 576 & 9.532 & 0.622 & 35.5 \\
P3 & \gptclosed{} & 3.0 & 97.0 & 97.0 & 970 & 6.848 & 0.624 & 61.1 \\
P3 & \kimiclosed{} & 50.3 & 47.8 & 47.8 & 478 & 5.652 & 0.708 & 34.2 \\
P3 & \geminiclosed{} & 33.0 & 67.0 & 67.0 & 670 & 4.809 & 0.802 & 56.1 \\
P3 & \glmclosed{} & 68.5 & 31.6 & 31.5 & 315 & 6.140 & 0.736 & 24.2 \\
P3 & \claudeclosed{} & 3.1 & 96.9 & 96.9 & 969 & 9.004 & 0.688 & 70.0 \\
P3 & \hfmainvlm{} & 99.3 & 0.7 & 0.7 & 7 & 7.350 & 0.717 & 0.6 \\
P3 & \sftmainvlm{} & 36.1 & 64.1 & 63.9 & 639 & 5.828 & 0.712 & 46.0 \\
P3 & \cadcoderbaseline{} & 71.6 & 25.9 & 25.9 & 259 & 30.793 & 0.197 & 2.7 \\
P3 & \openecadbaseline{} & 17.9 & 82.7 & 82.1 & 821 & 14.178 & 0.388 & 25.6 \\
\bottomrule
\end{tabular}
\caption{Scale-normalized analysis on all 1,000 held-out cases. IR, Pass, MetricCov, and $Q_{0.5}^{\mathrm{norm}}$ use all records; normalized CD and IoU condition on $n_{\rm metric}$. The geometry transform differs from the primary evaluation only in the prediction scale denominator. Relative to the primary snapshot, metric evaluation recovers 2/2 additional GPT records at P1/P3 and 5/6 OpenECAD records, with no losses.}
\label{tab:scale-normalized-all-app}
\end{table*}

The general and adapted systems change by at most 0.006 in conditional IoU at P1 and 0.004 at P3. Their largest absolute $Q_{0.5}$ change is 0.6 percentage points. Five of six closed-API systems also reduce P1 CD by 7--29\%, while their thresholded success changes little. This pattern shows that small scale offsets can affect CD without changing the primary threshold conclusions.

For \openecadbaseline{}, P1 $\mathrm{IoU}^{\mathrm{norm}}$ is 0.406, a 0.271 increase over the primary aggregate, and $Q_{0.5}^{\mathrm{norm}}$ increases by 17.1 points. On the 629 common metric-valid outputs, $\mathrm{IoU}^{\mathrm{norm}}=0.407$, so five added records do not explain the effect. For \cadcoderbaseline{}, the metric-valid set is unchanged, while IoU moves from $<0.001$ to $\mathrm{IoU}^{\mathrm{norm}}=0.197$. Absolute size accounts for part of both specialist deficits, while CAD-Coder retains substantial normalized disagreement.

The independent snapshot adds seven P1 and eight P3 metric-valid records: 2/2 for \gptclosed{} and 5/6 for \openecadbaseline{}. No record is lost, and Pass remains fixed by the frozen attempt protocol. For \gptclosed{} at P1, normalized IoU is 0.658 on the 551-record common subset and 0.656 on all 553 records, versus primary IoU 0.662. Both the normalization change and the two added records contribute to the aggregate decrease.

\begin{table*}[t]
\centering
\small
\setlength{\tabcolsep}{2.3pt}
\begin{tabular}{@{}c L{0.205\textwidth}
S[table-format=3.1,round-mode=places,round-precision=1,round-pad=true]
S[table-format=3.1,round-mode=places,round-precision=1,round-pad=true]
S[table-format=3.1,round-mode=places,round-precision=1,round-pad=true]
S[table-format=3.0,round-mode=places,round-precision=0]
S[table-format=3.3,round-mode=places,round-precision=3,round-pad=true]
S[table-format=1.3,round-mode=places,round-precision=3,round-pad=true]
S[table-format=3.1,round-mode=places,round-precision=1,round-pad=true]@{}}
\toprule
Budget & Model & {IR (\%) $\downarrow$} & {Pass (\%) $\uparrow$} & {MetricCov (\%) $\uparrow$} & {$n_{\rm metric}$} & {$\mathrm{CD}^{\mathrm{norm}}\!\times10^3$ $\downarrow$} & {$\mathrm{IoU}^{\mathrm{norm}}$ $\uparrow$} & {$Q_{0.5}^{\mathrm{norm}}$ (\%) $\uparrow$} \\
\midrule
P1 & \cadcoderbaseline{} & 71.6 & 25.9 & 25.9 & 259 & 34.849 & 0.201 & 2.9 \\
P1 & \openecadbaseline{} & 36.6 & 63.8 & 63.4 & 634 & 14.720 & 0.413 & 22.0 \\
\midrule
P3 & \cadcoderbaseline{} & 71.6 & 25.9 & 25.9 & 259 & 34.849 & 0.201 & 2.9 \\
P3 & \openecadbaseline{} & 17.9 & 82.7 & 82.1 & 821 & 16.745 & 0.395 & 26.7 \\
\bottomrule
\end{tabular}
\caption{Specialist orientation sensitivity on all 1,000 held-out cases using \texttt{independent} normalization and the \texttt{axis24\_voxel} rotation policy. P1 uses one attempt, while P3 caps each system at three.}
\label{tab:scale-normalized-axis24-specialists-app}
\end{table*}

The \texttt{axis24\_voxel} result gives an IoU-favorable, reference-conditioned orientation sensitivity. Relative to canonical orientation, specialist IoU increases by 0.004--0.007 and $Q_{0.5}^{\mathrm{norm}}$ by 0.2--1.1 points, while CD increases for every row. Discrete canonical-pose ambiguity explains little of the normalized specialist difference, and the ablation does not define a uniformly better metric.

\subsubsection{Non-comparability with the Upstream CAD-Coder IoU}

The upstream \cadcoderbaseline{} script evaluates a different normalized quantity. It centers each B-rep at its center of mass, divides each by an inertia-derived characteristic scale, maps prediction inertia axes toward the GT axes, and computes exact B-rep Boolean IoU. It then retains the maximum over four constructed axis-sign candidates. Although a code comment mentions permutations, the implementation constructs four sign combinations rather than enumerating 24 axis permutations. Its mean also ranges over generated STEP files that reach the returned-IoU list.

Our analysis uses per-shape AABB extent, independently fixed canonical poses, and one shared unbounded sparse voxel lattice. It reports conditional IoU together with MetricCov and all-record $Q_{0.5}^{\mathrm{norm}}$. Differences in centering, scale, orientation selection, overlap computation, and denominator make the two IoU values quantitatively non-comparable.

\FloatBarrier

\subsection{CAD-Coder Deployment and Scale Provenance}
\label{app:cadcoder-scale-audit}

This audit separates the reproduced \cadcoderbaseline{} deployment from the benchmark-specific adapter. It makes no claim about the scale normalization of \cadcoderbaseline{}'s training data. Appendix~\ref{app:scale-normalized} reports the controlled geometry intervention for both specialists and all other systems.

\begin{table*}[t]
\centering
\small
\setlength{\tabcolsep}{5pt}
\begin{tabular}{@{}L{0.24\textwidth}L{0.70\textwidth}@{}}
\toprule
Field & Frozen value \\
\midrule
Checkpoint & \texttt{CADCODER/CAD-Coder} \\
Base model & \texttt{lmsys/vicuna-13b-v1.5} \\
Architecture & \texttt{LlavaLlamaForCausalLM} \\
Vision tower & \texttt{openai/clip-vit-large-patch14-336} \\
Transformers & 4.37.2 \\
Torch dtype & bfloat16 \\
Repository HEAD & \texttt{7f40b4827b029731ef97313a116d62519\allowbreak e313960} \\
Commit date & \texttt{2025-07-17T13:51:06-04:00} \\
Python & 3.10.16 \\
CadQuery / OCP & 2.5.2 / 7.7.2.1 \\
Weights & Six safetensors shards; total size 26,701,678,592 bytes \\
Weight integrity & Six shard-level SHA-256 values accompany the supplementary deployment manifest and release package \\
\bottomrule
\end{tabular}
\caption{\cadcoderbaseline{} deployment provenance. The six shard-level SHA-256 values accompany the supplementary deployment manifest and release package rather than being repeated in the manuscript.}
\label{tab:cadcoder-provenance-app}
\end{table*}

\subsubsection{Native Generation and Benchmark Adapter}

\cadcoderbaseline{} emits CadQuery Python. The benchmark-specific deployment adapter is not part of the upstream repository. Its artifact path is deliberately minimal:

\begin{listing}[b]
\caption{Minimal benchmark adapter used to export CAD-Coder output.}
\label{lst:cadcoder-adapter}
\begin{lstlisting}[language=Python]
result = solid
cq.exporters.export(
    result,
    "generated.step",
)
\end{lstlisting}
\end{listing}

The adapter executes the generated solid in the current attempt working directory and exports \texttt{generated.step}. It contains no \texttt{.scale(...)} call, unit conversion, bounding-box normalization, centering, or rotation, and it has no independent scaling configuration. The native CadQuery 2.5.2 / OCP 7.7.2.1 exporter writes \texttt{SI\_UNIT(.MILLI.,.METRE.)} in the STEP header. A \texttt{box(10,20,30)} probe exported through the same stack retained the $10\times20\times30$ coordinate extents and the millimeter declaration. These checks establish the exporter and adapter behavior; the unit declaration alone does not establish that model-generated numerical dimensions are calibrated to the drawing's physical scale.

\begin{table*}[t]
\centering
\small
\setlength{\tabcolsep}{5pt}
\begin{tabular}{@{}L{0.30\textwidth}L{0.64\textwidth}@{}}
\toprule
Field & Observed value \\
\midrule
Native output & CadQuery Python \\
Native exporter & CadQuery 2.5.2 / OCP 7.7.2.1 \\
STEP unit declaration & Millimeters; \texttt{SI\_UNIT(.MILLI.,.METRE.)} \\
Benchmark adapter scaling & None \\
Adapter centering / rotation & None / none \\
Artifact location & \texttt{generated.step} in the current attempt working directory \\
Primary normalization / alignment & \texttt{gt\_scale\_centered} / \texttt{canonical} \\
Shape diagnostic / alignment & \texttt{independent} / \texttt{canonical} \\
P3 metric-valid outputs & 259 \\
Prediction/reference scale ratio & P10: 0.000638; median: 0.00556; P90: 0.0300 \\
Outputs within reference-scale tolerance & $\pm5\%$: 0/259; $\pm10\%$: 0/259; $\pm20\%$: 0/259; $\pm50\%$: 0/259 \\
Primary conditional IoU & $<0.001$ \\
Primary conditional $10^3\mathrm{CD}$ & 151.7 \\
\bottomrule
\end{tabular}
\caption{\cadcoderbaseline{} adapter and scale evidence under the primary benchmark protocol. P1 and P3 are identical for this system because no additional \cadcoderbaseline{} attempt is available. Scale-ratio summaries use the 259 metric-valid outputs.}
\label{tab:cadcoder-scale-app}
\end{table*}

The adapter has no scale transform, so the primary-to-normalized change is not introduced by benchmark conversion. Appendix~\ref{app:scale-normalized} reports the paired geometry results, common-subset checks, and interpretation boundary.

\FloatBarrier
\section*{Acknowledgments}
This work was supported by the National Natural Science Foundation of China under Grant 61972290.

\bibliography{refs}

@misc{cadquerydocs,
  title = {{CadQuery} Documentation},
  author = {{CadQuery Developers}},
  year = {2026},
  howpublished = {\url{https://cadquery.readthedocs.io/en/latest/index.html}},
  note = {Accessed 2026-05-24}
}

@misc{build123ddocs,
  title = {{build123d} Documentation},
  author = {{build123d Developers}},
  year = {2026},
  howpublished = {\url{https://build123d.readthedocs.io/en/latest/}},
  note = {Accessed 2026-05-24}
}

@inproceedings{koch2019abc,
  title = {{ABC}: A Big {CAD} Model Dataset for Geometric Deep Learning},
  author = {Koch, Sebastian and Matveev, Albert and Jiang, Zhongshi and Williams, Francis and Artemov, Alexey and Burnaev, Evgeny and Alexa, Marc and Zorin, Denis and Panozzo, Daniele},
  booktitle = {Proceedings of the IEEE/CVF Conference on Computer Vision and Pattern Recognition},
  pages = {9601--9611},
  year = {2019},
  doi = {10.1109/CVPR.2019.00983}
}

@inproceedings{seff2020sketchgraphs,
  title = {{SketchGraphs}: A Large-Scale Dataset for Modeling Relational Geometry in Computer-Aided Design},
  author = {Seff, Ari and Ovadia, Yaniv and Zhou, Wenda and Adams, Ryan P.},
  booktitle = {ICML 2020 Workshop on Object-Oriented Learning},
  year = {2020}
}

@article{willis2021fusion360,
  title = {{Fusion 360 Gallery}: A Dataset and Environment for Programmatic {CAD} Construction from Human Design Sequences},
  author = {Willis, Karl D. D. and Pu, Yewen and Luo, Jieliang and Chu, Hang and Du, Tao and Lambourne, Joseph G. and Solar-Lezama, Armando and Matusik, Wojciech},
  journal = {{ACM} Transactions on Graphics},
  volume = {40},
  number = {4},
  pages = {54:1--54:24},
  year = {2021},
  doi = {10.1145/3450626.3459818}
}

@inproceedings{wu2021deepcad,
  title = {{DeepCAD}: A Deep Generative Network for Computer-Aided Design Models},
  author = {Wu, Rundi and Xiao, Chang and Zheng, Changxi},
  booktitle = {Proceedings of the IEEE/CVF International Conference on Computer Vision},
  pages = {6772--6782},
  year = {2021}
}

@inproceedings{khan2024text2cad,
  title = {{Text2CAD}: Generating Sequential {CAD} Designs from Beginner-to-Expert Level Text Prompts},
  author = {Khan, Mohammad Sadil and Sinha, Sankalp and Sheikh, Talha Uddin and Stricker, Didier and Ali, Sk Aziz and Afzal, Muhammad Zeshan},
  booktitle = {Advances in Neural Information Processing Systems},
  volume = {37},
  pages = {7552--7579},
  year = {2024}
}

@article{xie2025textcadquery,
  title = {Text-to-{CadQuery}: Automating {CAD} Model Generation from Text with Scalable Large Language Models},
  author = {Xie, Haoyang and Ju, Feng},
  journal = {{IEEE} Transactions on Automation Science and Engineering},
  year = {2026},
  doi = {10.1109/TASE.2026.3756050}
}

@inproceedings{guan2025cadcodertext,
  title = {{CAD-Coder}: Text-to-{CAD} Generation with Chain-of-Thought and Geometric Reward},
  author = {Guan, Yandong and Wang, Xilin and Xing, Ximing and Zhang, Jing and Xu, Dong and Yu, Qian},
  booktitle = {Advances in Neural Information Processing Systems},
  pages = {59765--59789},
  year = {2025}
}

@misc{cadsmith2026,
  title = {{CADSmith}: Multi-Agent {CAD} Generation with Programmatic Geometric Validation},
  author = {Barkley, Jesse and Loghmani, Rumi and Farimani, Amir Barati},
  year = {2026},
  eprint = {2603.26512},
  archivePrefix = {arXiv}
}

@inproceedings{niu2026cadrl,
  title = {From Intent to Execution: Multimodal Chain-of-Thought Reinforcement Learning for Precise {CAD} Code Generation},
  author = {Niu, Ke and Yu, Haiyang and Chen, Zhuofan and Zhao, Mengyang and Fu, Teng and Li, Bin and Xue, Xiangyang},
  booktitle = {Proceedings of the AAAI Conference on Artificial Intelligence},
  volume = {40},
  pages = {8160--8167},
  year = {2026},
  doi = {10.1609/aaai.v40i10.37763}
}

@inproceedings{doriscadcoder2025,
  title = {{CAD-Coder}: An Open-Source Vision-Language Model for Computer-Aided Design Code Generation},
  author = {Doris, Anna C. and Alam, Md Ferdous and Nobari, Amin Heyrani and Ahmed, Faez},
  booktitle = {Proceedings of the ASME 2025 International Design Engineering Technical Conferences and Computers and Information in Engineering Conference},
  pages = {V03AT03A031},
  year = {2025},
  doi = {10.1115/DETC2025-169758}
}

@article{yuan2024openecad,
  title = {{OpenECAD}: An Efficient Visual Language Model for Editable 3D-{CAD} Design},
  author = {Yuan, Zhe and Shi, Jianqi and Huang, Yanhong},
  journal = {Computers \& Graphics},
  volume = {124},
  pages = {104048},
  year = {2024},
  doi = {10.1016/j.cag.2024.104048}
}

@inproceedings{qin2025drawing2cad,
  title = {{Drawing2CAD}: Sequence-to-Sequence Learning for {CAD} Generation from Vector Drawings},
  author = {Qin, Feiwei and Lu, Shichao and Hou, Junhao and Wang, Changmiao and Fang, Meie and Liu, Ligang},
  booktitle = {Proceedings of the 33rd ACM International Conference on Multimedia},
  pages = {10573--10582},
  year = {2025},
  doi = {10.1145/3746027.3755782}
}

@misc{niu2025phtcad,
  title = {{PHT-CAD}: Efficient {CAD} Parametric Primitive Analysis with Progressive Hierarchical Tuning},
  author = {Niu, Ke and Chen, Yuwen and Yu, Haiyang and Chen, Zhuofan and Que, Xianghui and Li, Bin and Xue, Xiangyang},
  year = {2025},
  eprint = {2503.18147},
  archivePrefix = {arXiv}
}

@inproceedings{alrashedy2025cadcodeverify,
  title = {Generating {CAD} Code with Vision-Language Models for 3D Designs},
  author = {Alrashedy, Kamel and Tambwekar, Pradyumna and Zaidi, Zulfiqar and Langwasser, Megan and Xu, Wei and Gombolay, Matthew},
  booktitle = {Proceedings of the International Conference on Learning Representations},
  year = {2025}
}

@inproceedings{you2024img2cad,
  title = {{Img2CAD}: Reverse Engineering {3D} {CAD} Models from Images through {VLM}-Assisted Conditional Factorization},
  author = {You, Yang and Uy, Mikaela Angelina and Han, Jiaqi and Thomas, Rahul Krishna and Zhang, Haotong and Du, Yi and Chen, Han-Sheng and Engelmann, Francis and You, Suya and Guibas, Leonidas J.},
  booktitle = {Proceedings of the SIGGRAPH Asia 2025 Conference Papers},
  pages = {1--12},
  year = {2025},
  doi = {10.1145/3757377.3763891}
}

@inproceedings{li2025caddreamer,
  title = {{CADDreamer}: {CAD} Object Generation from Single-view Images},
  author = {Li, Yuan and Lin, Cheng and Liu, Yuan and Long, Xiaoxiao and Zhang, Chenxu and Wang, Ningna and Li, Xin and Wang, Wenping and Guo, Xiaohu},
  booktitle = {Proceedings of the IEEE/CVF Conference on Computer Vision and Pattern Recognition},
  pages = {21448--21457},
  year = {2025}
}

@inproceedings{ruckhovich2024cadrecode,
  title = {{CAD-Recode}: Reverse Engineering {CAD} Code from Point Clouds},
  author = {Rukhovich, Danila and Dupont, Elona and Mallis, Dimitrios and Cherenkova, Kseniya and Kacem, Anis and Aouada, Djamila},
  booktitle = {Proceedings of the IEEE/CVF International Conference on Computer Vision},
  pages = {9801--9811},
  year = {2025}
}

@misc{zhang2026benchcad,
  title = {{BenchCAD}: A Comprehensive, Industry-Standard Benchmark for Programmatic {CAD}},
  author = {Zhang, Haozhe and Liu, Kaichen and Chen, Miaomiao and Li, Lei and Yang, Shaojie and Peng, Cheng and Chen, Hanjie},
  year = {2026},
  eprint = {2605.10865},
  archivePrefix = {arXiv}
}

@inproceedings{si2024design2code,
  title = {{Design2Code}: Benchmarking Multimodal Code Generation for Automated Front-End Engineering},
  author = {Si, Chenglei and Zhang, Yanzhe and Li, Ryan and Yang, Zhengyuan and Liu, Ruibo and Yang, Diyi},
  booktitle = {Proceedings of the 2025 Conference of the Nations of the Americas Chapter of the Association for Computational Linguistics: Human Language Technologies (Volume 1: Long Papers)},
  pages = {3956--3974},
  year = {2025},
  doi = {10.18653/v1/2025.naacl-long.199}
}

@misc{chen2021codex,
  title = {Evaluating Large Language Models Trained on Code},
  author = {Chen, Mark and Tworek, Jerry and Jun, Heewoo and Yuan, Qiming and Pinto, Henrique Ponde de Oliveira and Kaplan, Jared and Edwards, Harri and Burda, Yuri and Joseph, Nicholas and Brockman, Greg and Ray, Alex and Puri, Raul and Krueger, Gretchen and Petrov, Michael and Khlaaf, Heidy and Sastry, Girish and Mishkin, Pamela and Chan, Brooke and Gray, Scott and Ryder, Nick and Pavlov, Mikhail and Power, Alethea and Kaiser, Lukasz and Bavarian, Mohammad and Winter, Clemens and Tillet, Philippe and Such, Felipe Petroski and Cummings, Dave and Plappert, Matthias and Chantzis, Fotios and Barnes, Elizabeth and Herbert-Voss, Ariel and Guss, William Hebgen and Nichol, Alex and Paino, Alex and Tezak, Nikolas and Tang, Jie and Babuschkin, Igor and Balaji, Suchir and Jain, Shantanu and Saunders, William and Hesse, Christopher and Carr, Andrew N. and Leike, Jan and Achiam, Josh and Misra, Vedant and Morikawa, Evan and Radford, Alec and Knight, Matthew and Brundage, Miles and Murati, Mira and Mayer, Katie and Welinder, Peter and McGrew, Bob and Amodei, Dario and McCandlish, Sam and Sutskever, Ilya and Zaremba, Wojciech},
  year = {2021},
  eprint = {2107.03374},
  archivePrefix = {arXiv}
}

@inproceedings{hu2022lora,
  title = {{LoRA}: Low-Rank Adaptation of Large Language Models},
  author = {Hu, Edward J. and Shen, Yelong and Wallis, Phillip and Allen-Zhu, Zeyuan and Li, Yuanzhi and Wang, Shean and Wang, Lu and Chen, Weizhu},
  booktitle = {Proceedings of the International Conference on Learning Representations},
  year = {2022}
}

@inproceedings{hu2023plankassembly,
  title = {{PlankAssembly}: Robust {3D} Reconstruction from Three Orthographic Views with Learnt Shape Programs},
  author = {Hu, Wentao and Zheng, Jia and Zhang, Zixin and Yuan, Xiaojun and Yin, Jian and Zhou, Zihan},
  booktitle = {Proceedings of the IEEE/CVF International Conference on Computer Vision},
  pages = {18495--18505},
  year = {2023}
}

@inproceedings{wang2025cad2program,
  title = {From {2D} {CAD} Drawings to {3D} Parametric Models: A Vision-Language Approach},
  author = {Wang, Xilin and Zheng, Jia and Hu, Yuanchao and Zhu, Hao and Yu, Qian and Zhou, Zihan},
  booktitle = {Proceedings of the AAAI Conference on Artificial Intelligence},
  volume = {39},
  pages = {7961--7969},
  year = {2025},
  doi = {10.1609/aaai.v39i8.32858}
}

@misc{lu2026omnimech,
  title = {{OmniMech}: All-in-one Multimodal Mechanical Benchmark for {3D} Reconstruction},
  author = {Lu, Taiting and Liu, Runze and Dong, Ziwei and Bei, Sisong and Zeng, Jingying and Wang, Mingjia and Li, Zhenghao and Lin, Kaiyuan and Wu, Yi-Shan and Zheng, Yangshoudu and Pan, Hongxing and Zhang, Kai and Shi, Guoliang and Ma, Ling and Yang, Yifan and Lu, Jiaying and He, Qi and Chen, Sung-Liang and Chen, Yi-Chao and Jin, Yincheng and Gowda, Mahanth},
  year = {2026},
  eprint = {2608.05539},
  archivePrefix = {arXiv}
}

\end{document}